\pdfoutput=1
\documentclass{article} %
\usepackage{iclr2025_conference,times}

\usepackage{amsmath,amsfonts,bm}

\def\eqref#1{equation~\ref{#1}}

\def\1{\bm{1}}

\DeclareMathAlphabet{\mathsfit}{\encodingdefault}{\sfdefault}{m}{sl}
\SetMathAlphabet{\mathsfit}{bold}{\encodingdefault}{\sfdefault}{bx}{n}

\usepackage{xr-hyper}\usepackage{hyperref}
\usepackage{url}
\usepackage{booktabs}
\usepackage{graphicx}
\usepackage{xcolor}
\usepackage{multirow}
\usepackage{longtable}
\usepackage{amssymb}
\usepackage{microtype}
\usepackage{tikz}
\usetikzlibrary{positioning}

\title{Count What Repeats, Spell What Is Rare:\\Memories Filled by Counting\\Mostly Recall Seen Text}

\iclrfinalcopy
\author{Jinhua Wang, Leo Brunswic, Biswa Sengupta\\
LLM Suite, JP Morgan Chase \& Co\\
\texttt{jinhua.wang@jpmorgan.com}, \texttt{leo.brunswic@jpmorgan.com},\\
\texttt{biswa.sengupta@jpmorgan.com}}

\makeatletter
\newcommand{\disclaimerfootnote}[1]{\begingroup\renewcommand\thefootnote{}%
  \long\def\@makefntext##1{\noindent##1}\footnotetext{#1}\endgroup}
\makeatother

\providecommand{\noopsort}[1]{}
\begin{document}

\maketitle
\lhead{Preprint. December 2026}
\disclaimerfootnote{\scriptsize\textbf{Disclaimer:} This paper was prepared for informational purposes by the LLM Suite group of JP Morgan Chase and its affiliates (``JPMC'') and is not a product of the Research Department of JP Morgan. JP Morgan makes no representation, warranty or undertaking whatsoever and disclaims all liability for the completeness, accuracy or reliability of the information contained herein. This document is not intended as investment research or investment advice, or a recommendation, offer or solicitation for the purchase or sale of any security, financial instrument, financial product or service, or to be used in any way for evaluating the merits of participating in any transaction, and shall not constitute a solicitation under any jurisdiction or to any person, if such solicitation under such jurisdiction or to such person would be unlawful. \copyright\ 2026 JP Morgan Chase \& Co. All rights reserved.\\[2pt]
Preprint. December 2026.}

\begin{abstract}
Small language models gain from memories filled by counting, which record during training which tokens followed short and long contexts; the network reads them as recent work reads offline n-gram counts.
We built them because a counter, unlike gradient descent with small steps, learns a rare continuation from one occurrence; a concurrent public run read tables of each context's last successor.
Here we show that memories filled by counting during training lower perplexity far more on seen text than on new text.
In every model with both memories that we measured, they cut perplexity by 39--84\% on text seen verbatim in training and by at most 4.4\% on the rest.
Controls that store shuffled or random tokens in the same tables gain nothing.
Mixed into ten pretrained models, such tables also cut perplexity on seen text and leave it almost unchanged on new text.
How much such memories are worth therefore depends on how much the evaluation text repeats the training text.
Spelling embeddings, our variant of recent work, add features of each token's spelling to its embedding; they help on new text instead, most on rare tokens.
\end{abstract}

\section{Introduction}
\label{sec:intro}

A small language model spends most of its loss on tokens that the context alone cannot predict.
In our runs, tokens that occur about 3 to 300 times per million training tokens are under half of the targets but carry 61\% of the loss (Appendix~\ref{sec:why}).
Predicting them takes stored knowledge.
Gradient descent with small steps needs many occurrences to learn a rare continuation, whereas a counter learns it from one.

We therefore give small language models memories filled by counting during training.
The \emph{tally memory} counts which tokens followed each context of up to five tokens.
The \emph{long-context tables} (long tables, for short) keep the token that last followed each context of 7, 15 or 31 tokens.
The network reads both through its own token embeddings, as COUNT reads counts computed offline~\citep{magnusson2026count}.
No gradient fills them, and every read sees earlier micro-batches only.
In a concurrent public run, an agent's model independently read tables of each context's last successor~\citep{harris2026neonautoresearch}.

\begin{figure}[t]
\centering
\includegraphics[width=\textwidth]{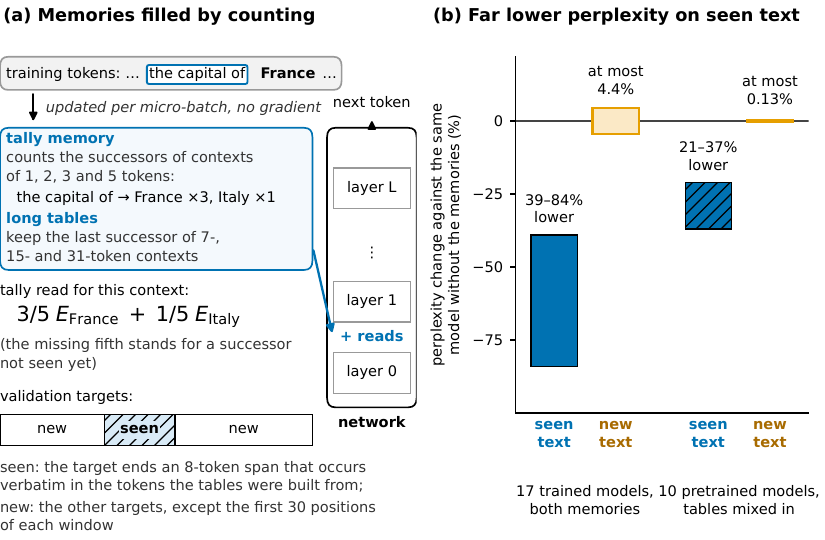}
\caption{Memories filled by counting during training lower perplexity far more on seen text than on new text. (a)~How they are filled and read. (b)~Bars span the models (one run each) and boxes bound the change, each against the model without memories; hatched: tables mixed into pretrained models.}
\label{fig:synopsis}
\end{figure}

Memories filled by counting during training lower perplexity far more on seen text than on new text (Figure~\ref{fig:synopsis}).
We call a validation target \emph{seen} if it ends a span of eight tokens that occurs verbatim in the training tokens, and \emph{new} otherwise; this is an n-gram overlap test as used in contamination studies~\citep{brown2020gpt3}.
Within 2B training tokens, one target in nine is seen.
In all the models with both memories that we measured, the memories cut perplexity by 39--84\% on seen text and by at most 4.4\% on new text.
Controls that store shuffled or random tokens in the same tables gain nothing.

Tables mixed into ten pretrained models show the same split.
How much such memories are worth therefore depends on how much the evaluation text repeats the training text.
Large overlaps with the training data were known to matter for nearest-neighbour language models~\citep{drozdov2022knnlm}.
This paper is about recall of the training text; a companion paper of ours studies exact recall from a document's own context~\citep{wang2026exactrecall}.

The memories came out of a broader search.
We gave an autonomous research agent one node of eight A100 GPUs and asked which parts of recent hybrid models pay at a given budget~\citep{kimik3,qwen38next,cheng2026engram}.
In about 400 finished training runs, not counting two side studies, it screened about twenty published components, combined the best into a hybrid it called GLEAN, and built mechanisms of its own (Appendix~\ref{sec:protocol}).
GLEAN has lower perplexity per training token than a standard Transformer, but with our implementation it loses per GPU-hour at 0.5B tokens (Section~\ref{sec:cost}).

A human chose the two model reports whose components the search screened and a blog post on reading and writing network weights~\citep{kimik3,qwen38next,sparkswsp}.
The human also asked for the Lean specifications and, late in the search, for a stronger baseline, several seeds, cost comparisons and a contamination check; the agent planned, ran and scored the rounds.
Before every round, the agent posted numeric predictions: of the 353 that could be scored, 125 failed (Appendix~\ref{app:predictions}).

Every comparison uses the same training data in the same order.
A model with a new part starts with all the weights of the model without it, so both start as the same function~\citep{chen2016net2net}.
Every memory has a control with the same tables and parameters that stores useless information.
After the search, we re-scored the main comparisons on two sets of fresh text, and all 41 that we checked kept their sign, with somewhat smaller gains (Appendix~\ref{app:fresh}).
Machine-learning systems and neural networks have been written and proved correct in the Lean proof assistant before~\citep{selsam2017certigrad,torchlean}.
We also write every layer of GLEAN and its memories, and the whole model, as an executable Lean specification~\citep{moura2021lean4}, from which we prove the properties we rely on and generate test cases that the training code reproduces.
Appendix~\ref{app:record} maps each claim to its evidence and to the Lean theorems behind it.

\paragraph{Contributions.}
\begin{itemize}
\item \emph{Counting memories.} A tally memory and long-context tables, read through the network's own embeddings as in COUNT, each lower the perplexity of every model we added them to (Section~\ref{sec:counting}).
\item \emph{The gain is recall.} Most of the memories' gain falls on seen text; as a product-key memory let a Transformer beat one twice as deep~\citep{lample2019pkm}, they let six layers match twelve at 0.5B tokens, but not on new text (Section~\ref{sec:seen}, Figure~\ref{fig:synopsis}).
\item \emph{An occupancy model.} Registered in advance, the classical occupancy model of caches, built from stack distances~\citep{mattson1970evaluation} and set-associative mapping~\citep{smith1978comparative}, predicted the 2B-token gains of two new table sizes, but at 0.5B a backup predictor fitted better (Section~\ref{sec:cachemodel}, Figure~\ref{fig:cache}).
\item \emph{Spelling embeddings.} Our variant of Spelling Bee embeddings~\citep{rabe2026spellingbee} adds features of each token's spelling to its embedding and helps on new text, most on rare tokens (Section~\ref{sec:spelling}, Figure~\ref{fig:spelling}).
\end{itemize}

\section{Memories filled by counting}
\label{sec:model}

Our memories are filled by counting instead of gradient descent.
The \emph{tally memory} hashes every context of one, two, three and five tokens into one of 16.8M buckets per context length.
Each bucket has four slots, which hold a 16-bit fingerprint of a context, a successor and how often it followed.
After the forward and backward pass of every training micro-batch, the memory counts the micro-batch's tokens with the Space-Saving algorithm \citep{metwally2005spacesaving}, which keeps the frequent pairs when a bucket is full.

At position $t$ the network reads, for each context length, the stored successors $y_k$ of the current context with their guaranteed counts $g_k$ and mixes their current embeddings:
\begin{equation}
u_t=\sum_k \frac{g_k}{G+1}\,E_{y_k},\qquad G=\sum_k g_k .
\label{eq:readsimple}
\end{equation}
If ``the capital of'' was followed by ``France'' three times and by ``Italy'' once, the read is $\tfrac35E_{\text{France}}+\tfrac15E_{\text{Italy}}$; the missing fifth stands for a successor not seen yet, and it shrinks as the evidence grows.
These weights are the predictive rule of a Chinese restaurant process, and a positive weight means that the pair occurred (Appendix~\ref{app:lean}).
COUNT reads the same mixture with counts computed offline over the whole corpus~\citep{magnusson2026count}, and NN-grams gave a network n-gram counts as inputs~\citep{damavandi2016nngrams}; ours are counted online, so the network trains with the counts of the text it has seen. Streaming n-gram language models already counted over a stream~\citep{goyal2009streaming,levenberg2009stream}.

A counter learns a rare continuation from one occurrence, and gradient descent with small steps does not.
After $n$ occurrences of a context with a single successor, the read of Equation~\eqref{eq:readsimple} gives that successor the weight $n/(n+1)$.
This holds as long as no other pair has taken its slot and no other context in its bucket has its fingerprint.
A softmax over $V$ tokens whose logits start equal and move by at most $\eta$ per occurrence gives every token $t$ less weight than the counter does:
\begin{equation}
\frac{e^{z_t}}{\sum_j e^{z_j}}\;\le\;\frac{e^{2n\eta}}{V}\;<\;\frac{n}{n+1}\qquad\text{whenever}\quad (n+1)\,e^{2n\eta}<nV .
\label{eq:drift}
\end{equation}
For one occurrence and GPT-2's 50{,}257 tokens, this holds whenever the logits move by at most 5.

The \emph{long-context tables} keep, for every context of 7, 15 and 31 tokens, only the token that followed its last occurrence.
Each bucket holds one 32-bit word, as in the match model of data compressors~\citep{mahoney2007lpaq1}.
In a public run of research agents, one agent built the same kind of table at the same time, independently~\citep{harris2026neonautoresearch}.
Both reads enter the network through a projection that starts at zero, so a model with the memories starts as the model without them.
The tables are buffers of 4 to 30\,GB next to the model.

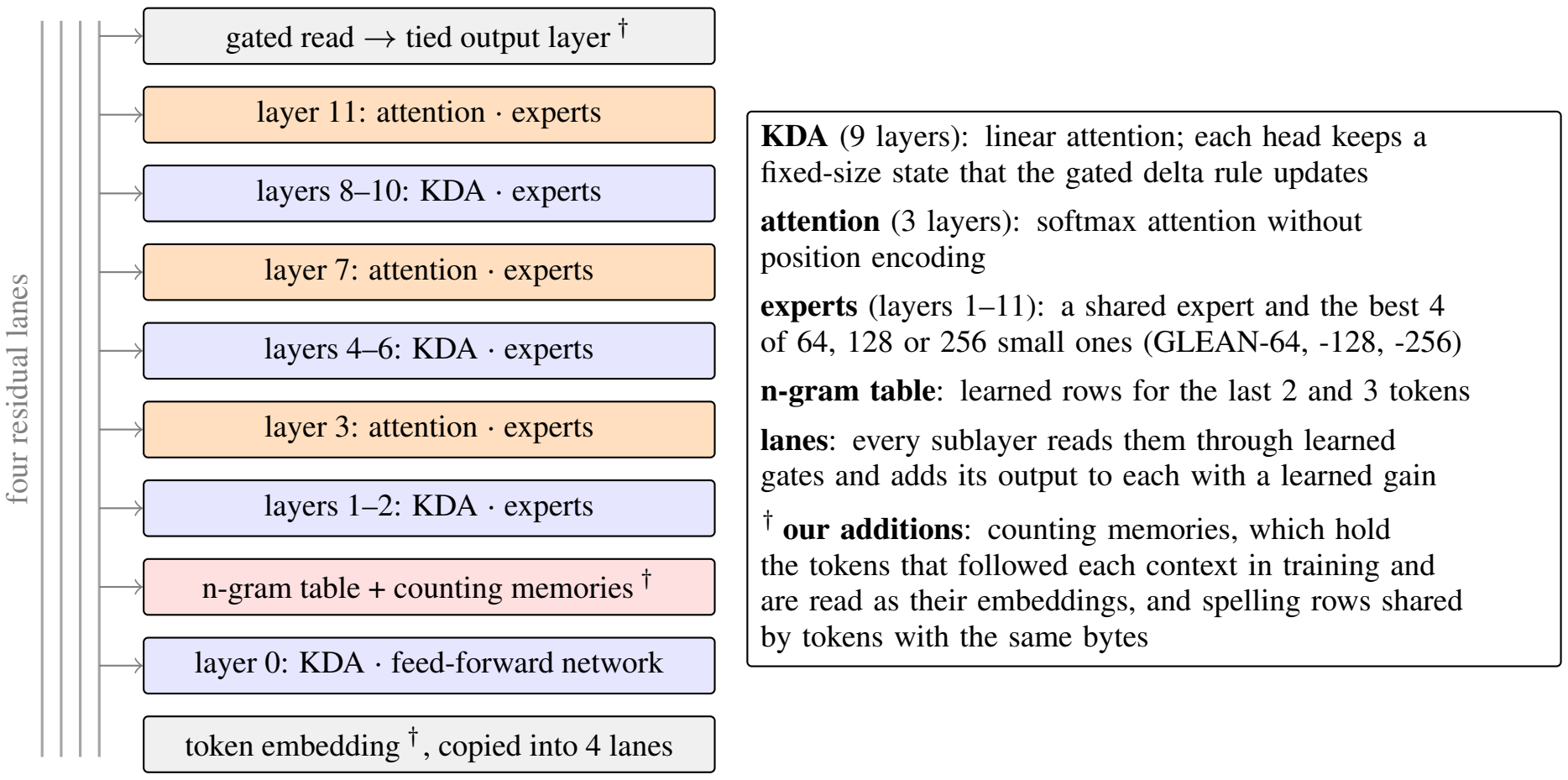
\begin{figure}[t]
\centering
\begin{tikzpicture}[font=\scriptsize,
  blk/.style={draw, rounded corners=1pt, minimum width=4.5cm, minimum height=4.4mm, align=center, inner sep=1pt},
  kda/.style={blk, fill=blue!10}, att/.style={blk, fill=orange!25}, ngm/.style={blk, fill=red!12}, io/.style={blk, fill=gray!12}]
\node[io] (emb) at (0,0) {token embedding\,$^\dagger$, copied into 4 lanes};
\node[kda] (l0) at (0,0.62) {layer 0: KDA $\cdot$ feed-forward network};
\node[ngm] (ng) at (0,1.24) {n-gram table + counting memories\,$^\dagger$};
\node[kda] (l12) at (0,1.86) {layers 1--2: KDA $\cdot$ experts};
\node[att] (l3) at (0,2.48) {layer 3: attention $\cdot$ experts};
\node[kda] (l46) at (0,3.10) {layers 4--6: KDA $\cdot$ experts};
\node[att] (l7) at (0,3.72) {layer 7: attention $\cdot$ experts};
\node[kda] (l810) at (0,4.34) {layers 8--10: KDA $\cdot$ experts};
\node[att] (l11) at (0,4.96) {layer 11: attention $\cdot$ experts};
\node[io] (head) at (0,5.58) {gated read $\rightarrow$ tied output layer\,$^\dagger$};
\foreach \x in {-2.6,-2.75,-2.9,-3.05} { \draw[gray!70, line width=0.6pt] (\x,-0.1) -- (\x,5.7); }
\node[gray, rotate=90, font=\scriptsize] at (-3.25,2.8) {four residual lanes};
\foreach \n in {l0,ng,l12,l3,l46,l7,l810,l11,head} { \draw[->, gray] (-2.6,0 |- \n.west) -- (\n.west); }
\node[draw, rounded corners=1pt, align=left, text width=6.2cm, inner sep=3pt, anchor=west] at (2.5,2.8) {%
\textbf{KDA} (9 layers): linear attention; each head keeps a\\fixed-size state that the gated delta rule updates\\[3pt]
\textbf{attention} (3 layers): softmax attention without\\position encoding\\[3pt]
\textbf{experts} (layers 1--11): a shared expert and the best 4\\of 64, 128 or 256 small ones (GLEAN-64, -128, -256)\\[3pt]
\textbf{n-gram table}: learned rows for the last 2 and 3 tokens\\[3pt]
\textbf{lanes}: every sublayer reads them through learned\\gates and adds its output to each with a learned gain\\[3pt]
$^\dagger$\,\textbf{our additions}: counting memories, which hold\\the tokens that followed each context in training and\\are read as their embeddings, and spelling rows shared\\by tokens with the same bytes};
\end{tikzpicture}
\caption{GLEAN and our additions ($^\dagger$). Nine Kimi Delta Attention (KDA) layers and three softmax-attention layers read from and write to four residual lanes, and experts are the feed-forward networks of all layers but the first. The counting memories are read next to the hashed n-gram table.}
\label{fig:glean}
\end{figure}

Most of our runs use GLEAN, the hybrid that the agent's search assembled from published parts (Figure~\ref{fig:glean}; Appendix~\ref{sec:glean}).
It is a 12-layer decoder with GPT-2's vocabulary~\citep{radford2019gpt2}, in which nine linear-attention layers and three softmax-attention layers mix the tokens~\citep{kimilinear,kazemnejad2023nope}.
Mixtures of experts~\citep{shazeer2017outrageously,dai2024deepseekmoe,kimik3}, four residual lanes~\citep{qwen38next} and a hashed n-gram table~\citep{cheng2026engram} give it storage that each token reads sparsely.
GLEAN-$E$ has $E$ small experts per layer, with $E$ = 64, 128 or 256.
With the tally memory we call it GLEAN-T; the long tables and the spelling embeddings of Section~\ref{sec:spelling} are added to it, and to a Transformer baseline, one at a time.

\section{The counting gain falls on seen text}
\label{sec:recall}

\subsection{Each memory helps every model}
\label{sec:counting}

Each memory lowered the perplexity of every model we added it to, and its controls gained nothing (Table~\ref{tab:memories}).
The tally memory lowered GLEAN-64's perplexity by 4.1\%, 3.2\% and 4.7\% on three seeds, about as much as doubling the experts and quadrupling the n-gram table together.
Larger tables gain more: each doubling of the buckets lowered GLEAN-64's perplexity by another 1.4--2\% on average, with no sign of saturation within one GPU's memory.

The long tables lowered perplexity by another 3--3.5\% on GLEAN-64-T, and storing random successors, or only whether the context had been seen, gained nothing.
Such a table forgets, because every training token overwrites one bucket per context length.
At 2B tokens, four times the buckets accordingly gained 9.4\% instead of 2.6\% on GLEAN-256-T.

The trained network relies on the counts: mixing GLEAN-64's predictions with the same counts after training gains a sixth as much as training with the memory.
As the comparison with gradient descent suggests, half of the tally's gain falls on the 3\% of positions whose top stored successor occurred exactly once in training and is the target (Appendix~\ref{sec:tally}).

\begin{table}[t]
\caption{Each memory lowers the perplexity of every model it is added to, and its controls gain nothing. Perplexity change against the same model without the memory (for GLEAN, against the mean of its seeds); two or three values: seeds 0, 1 and 2; indented rows change one setting.}
\label{tab:memories}
\centering
\small
\begin{tabular}{lrr}
\toprule
model and memory & 0.5B tokens & 2B tokens \\
\midrule
GLEAN-64 + tally memory & $-4.1\%$, $-3.2\%$, $-4.7\%$ & \\
\quad control: shuffled successors & $-0.6\%$, $+0.8\%$ & \\
\quad 67M buckets & $-7.0\%$, $-6.1\%$ & \\
GLEAN-128 + tally memory & $-2.7\%$, $-2.9\%$ & $-2.9\%$, $-3.2\%$ \\
GLEAN-256 + tally memory & $-3.3\%$ & $-3.0\%$, $-2.3\%$ \\
Transformer + tally memory & $-5.3\%$, $-5.5\%$ & $-7.0\%$, $-7.2\%$ \\
\quad 67M buckets & & $-9.5\%$ \\
\midrule
GLEAN-64-T + long tables & $-3.0\%$, $-3.5\%$ & \\
\quad control: random successors & $+0.3\%$ & \\
\quad control: hit flag only, no successor & $+0.5\%$ & \\
GLEAN-128-T + long tables & $-2.9\%$ & \\
GLEAN-256-T + long tables & & $-2.6\%$ \\
\quad 1.07B buckets & & $-9.4\%$, $-9.4\%$ \\
Transformer + tally + long tables & $-3.9\%$ & \\
\quad tally with 67M, long tables with 1.07B buckets & & $-9.4\%$ \\
\bottomrule
\end{tabular}
\end{table}

\subsection{The gain falls on seen text}
\label{sec:seen}

\begin{figure}[t]
\centering
\includegraphics[width=\textwidth]{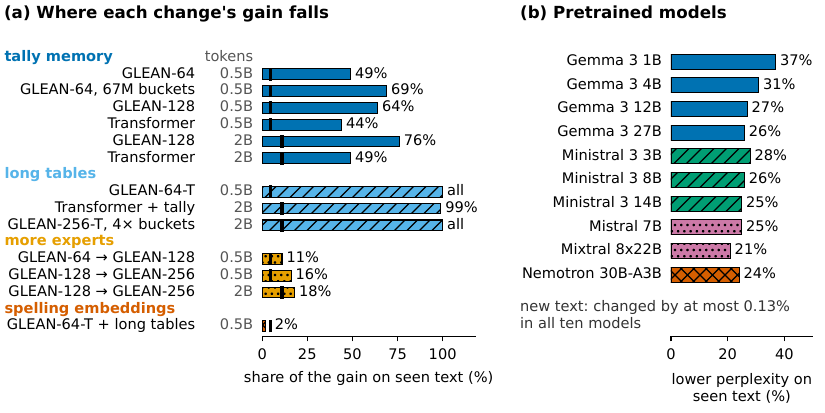}
\caption{Per position, the memories gain far more on seen text than on new text, while more experts and spelling put most of their gain on new text. (a)~Share of each change's gain on seen text; black ticks: seen text's share of all positions. (b)~Tables mixed into pretrained models.}
\label{fig:recall}
\end{figure}

Memories filled by counting during training lower perplexity far more on seen text than on new text (Figure~\ref{fig:recall}).
Web text repeats itself: in standard datasets, more than 4\% of the validation set overlaps with the training set~\citep{lee2022dedup}.
Replaying the training stream, we marked every validation position whose target ends a span of at least eight tokens that also occurs verbatim in the training tokens the model saw.
These seen positions are 4.6\% of all positions within 0.5B training tokens.
Within 2B tokens, they are 11\%.
For nearest-neighbour language models, such overlaps were known to matter~\citep{drozdov2022knnlm}; we ask how much of the memories' gain falls on them.

Most of what the two memories gain together falls on these few positions: 68--99\% over all the models with both memories that we measured (Table~\ref{tab:bothshares}).
In the models where we measured the two parts separately, seen text receives 44--80\% of the tally's gain and 70\% or more of the long tables'.
More experts do the opposite: 79--86\% of their gain falls on new text, and the spelling embeddings put 97\% of theirs there.

Memories can replace depth on seen text, but not on new text.
At 0.5B tokens in the Transformer, six layers with both memories ended 0.8--1.1\% below twelve layers without them (three seeds); in GLEAN-64 they ended level (four seeds).
On new text, the shallow models with memories had 5.5--6.1\% higher perplexity in all seven runs, and on seen text about three quarters lower in the first seed of each family.
A product-key memory let 12 layers beat 24~\citep{lample2019pkm}; our split shows where such a replacement holds.

Tables mixed into pretrained models show the same split (Figure~\ref{fig:recall}b).
In ten pretrained models, they lowered perplexity on seen text by 21--37\% and changed it on new text by at most 0.13\%.
The models are Gemma~3~\citep{gemmateam2025gemma3}, Ministral~3~\citep{liu2026ministral}, Mistral~7B~\citep{jiang2023mistral}, the sparse mixture of experts Mixtral~8x22B~\citep{jiang2024mixtral} and NVIDIA's hybrid Nemotron~3.5 Lightning~\citep{nvidia2026nemotron35}.
The tables were built from 2.0B tokens of our training corpus and mixed with the network's prediction by one fixed weight per context length, as nearest-neighbour and unbounded n-gram models are combined with trained networks~\citep{khandelwal2020knnlm,liu2024infinigram}.
In Gemma~3 and Ministral~3, the gain on seen text fell with model size, which agrees with the finding that larger models memorize more of their training data~\citep{carlini2022quantifying,tirumala2022memorization}.
The text comes from FineWeb-Edu~\citep{penedo2024fineweb}, which these models may have seen in pretraining, so ``new'' means new to the tables.

On text that repeats the training text less than ours, the memories would gain less, and on text that repeats it more, such as code or boilerplate, they recall it cheaply.
GLEAN's own lead over the Transformer, in contrast, is not recall.
Only 12--13\% of it comes from the 9\% of targets that end a span of thirteen tokens seen in training, little more than their share (Appendix~\ref{sec:clean}).
Large models now add learned n-gram tables. In the Qwen3.8-Next report, adding a larger n-gram vocabulary on top of a fixed model keeps lowering the loss while accuracy on some downstream tasks levels off~\citep{qwen38next}. A split into seen and new text, as here, can test whether such gains in loss are recall.

\section{An occupancy model predicts how much a table recalls}
\label{sec:cachemodel}

The classical occupancy model of set-associative caches predicts, from the training stream alone, how much of the validation text a table can recall.
A table can return a stored successor only if the context occurred in training and its entry is still in its bucket.
We model the hash functions as independent and uniform, so that each table is a hashed cache of the training stream.
An entry of a one-slot table with $B$ buckets that is followed by $F$ distinct later keys then survives them with probability
\begin{equation}
\Pr[\text{survive}]=\Bigl(1-\frac{1}{B}\Bigr)^{F}\in\bigl[e^{-F/(B-1)},\,e^{-F/B}\bigr],
\label{eq:survive}
\end{equation}
the classical hit probability of a set-associative cache with random set mapping~\citep[for set-associative mapping in caches, see][]{smith1978comparative}.
Here $F$ is the reuse or stack distance of cache models~\citep{mattson1970evaluation,yuan2018locality,gysi2019cache}.

The same law governs the exact index of our companion paper~\citep{wang2026exactrecall}; the table version is proved here in Lean.
The predicted recall of a table is the share of validation positions whose key occurred in training, each weighted by this survival.
It never falls as the table grows and never exceeds the share of positions whose key occurred (Appendix~\ref{sec:occupancy}).
Averaged over the write time, an entry of the 268M-bucket long tables survives with probability 0.45 after 0.5B tokens.
After 2B tokens, it survives with probability 0.13.

\begin{figure}[t]
\centering
\includegraphics[width=\textwidth]{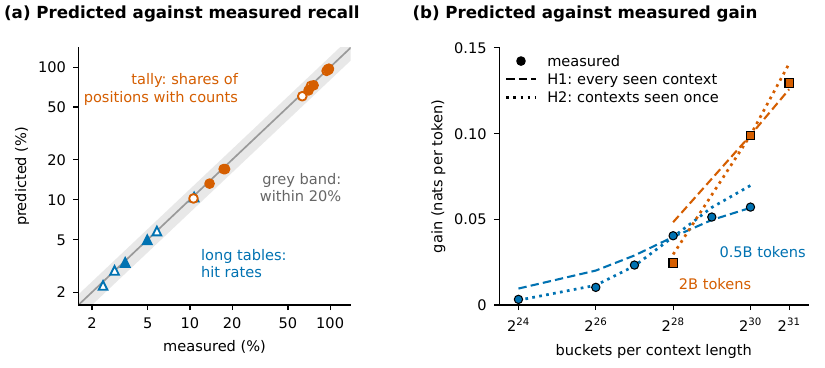}
\caption{Recall predicted from the training stream alone matches what the runs measured. (a)~Long tables' hit rates and the tally's shares of positions with counts; open markers: 0.5B tokens, filled: 2B; band: within 20\%. (b)~Measured gains and the two registered predictors, each scaled to one earlier run.}
\label{fig:cache}
\end{figure}

Registered before the computation, the predictions matched what the runs measured with their own hash functions (Figure~\ref{fig:cache}a).
The long tables' hit rates came within 6.2\% of the measured ones, and the tally's shares of positions with counts within 5\%.
The recall of a one-slot table depends mainly on its load, the number of distinct contexts per bucket.
As registered, four times the buckets therefore raised the recall more after 2B tokens than after 0.5B.

We also registered two predictors of the gain of a larger table: H1, the recall of every seen context, and H2, the recall of the contexts seen exactly once in training.
After 0.5B tokens, the gain rose with every larger table and both predictors stayed within their tolerance.
But our backup, H2, fitted better than our primary, H1, so our choice of the primary predictor was wrong there, as Appendix~\ref{sec:occupancy} details.
After 2B tokens, H2 was the registered primary; scaled to one measured gain, it predicted the gains of two new table sizes within 0.012 nats (Figure~\ref{fig:cache}b).
A recalled position was also worth less in a fuller table, which we measured but did not explain.

\section{Spelling helps on new text}
\label{sec:spelling}

Spelling embeddings lowered perplexity by 1--2\% on every model and seed without the memories (Appendix~\ref{sec:spell}).
With the memories they gained 0.7--1.2\%, and their control gained less than half as much.
To the network, `` Paris'' with a leading space and ``Paris'' without are unrelated token ids, and a rare token ending in ``ing'' learns nothing from the common ones.

Spelling Bee embeddings add each token's spelling to its embedding and help language models of 40M to 800M parameters \citep{rabe2026spellingbee}.
Our spelling embeddings add to every token's embedding the mean of learned rows, one row for each byte feature that the token shares with other tokens.
The features are its lowercased form, case pattern, leading space, length, and first one to three and last one to four bytes.
The rows start at zero and are used wherever the embedding is: at the input, in the tied output layer and in the memories' reads.
Because the two forms of ``Paris'' share most of their features, a gradient step through one of them moves the other almost as far (proved in Lean).
The control gives every token the features of another, randomly chosen token: the same rows and the same sharing, but no spelling.

\begin{figure}[t]
\centering
\includegraphics[width=0.71\textwidth]{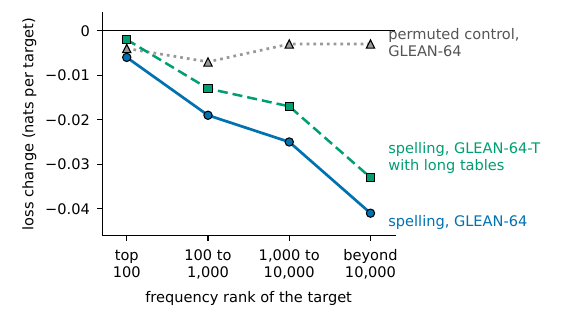}
\caption{The spelling embeddings' gain grows with the rarity of the target, with or without the memories. Change in loss per target by the target's frequency rank, on 2M validation tokens; lower is better, and 0.01 nats is about 1\% of perplexity.}
\label{fig:spelling}
\end{figure}

The gain grows with the rarity of the target (Figure~\ref{fig:spelling}).
On GLEAN-64, it is 0.6\% on the hundred most frequent tokens and 4\% on tokens ranked beyond 10{,}000.
The spelling gain is also one that the memories leave: with the long tables, 97\% of it falls on new text.
The rows have to act at both ends of the tied embedding: at the input alone they gained 0.8\%, which one seed does not resolve, and in the output layer alone nothing.
Character features learned from the bytes gained nearly as much, but the same network gained as much when given another token's bytes: its gain is extra embedding capacity, not spelling.

\section{GLEAN per training token and per GPU-hour}
\label{sec:storage}
\label{sec:cost}

\begin{figure}[t]
\centering
\includegraphics[width=\textwidth]{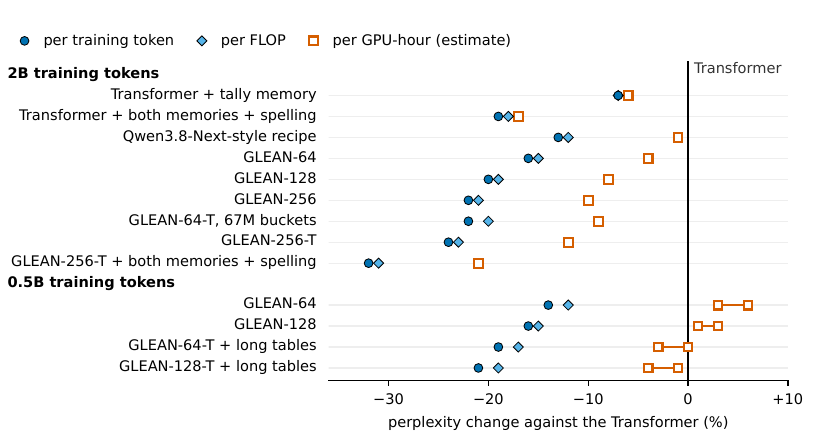}
\caption{Per FLOP the gains barely shrink; per GPU-hour (estimated), our implementation turns GLEAN's gain into a loss of up to 6.5\% at 0.5B tokens and keeps a fifth to nearly two thirds of it at 2B. GLEAN-64's lead over a speedrun-style Transformer fell short of its registered range.}
\label{fig:cost}
\end{figure}

GLEAN has lower perplexity per training token than a standard Transformer, but with our implementation its lead shrinks or turns into a loss per GPU-hour (Figure~\ref{fig:cost}).
The search that built it ran in rounds, each planned from the results and the scored predictions of the one before.
It first screened published components on the Transformer: a mixture of experts, gated residual lanes and the linear-attention hybrids each lowered perplexity by 3--5\%, and together they gave 10\%.
Then it added capacity (more experts and table rows), and the gains kept coming, whereas its own ways of organizing that storage did no better than the same parameters spent on plain capacity.

Per training token, the three GLEAN sizes have 16--22\% lower perplexity than the Transformer after 2B tokens. With third seeds of the smallest and the largest, run later, the range is 17--22\%.
Against a Transformer with two changes from training speedruns~\citep{jordan2024moddednanogpt}, ReLU$^2$ feed-forward layers~\citep{so2021primer} and a logit soft-cap, the lead is smaller but remains.
GLEAN-64's lead there after 2B tokens falls short of the 14.3--16.0\% we had registered for it (Appendix~\ref{sec:finals}).
The lead grows with the number of experts and table rows, cheap storage that each token reads sparsely.
About two thirds of the gains of more experts and of the n-gram table fell on mid-frequency tokens, which carry most of the loss.

Per FLOP the gains barely shrink, because GLEAN computes only 9--11\% more per token than the Transformer.
Per GPU-hour they shrink a lot, because our implementation runs GLEAN at under a third of the Transformer's speed at 2B tokens.
A faster implementation would narrow the gap, by how much we did not measure.

Comparing at equal GPU time needs the Transformer's loss at more tokens than it trained on, which we extrapolate with a power law (Appendix~\ref{sec:compute}).
At 2B tokens GLEAN then keeps an advantage of 4--10\% per GPU-hour without the memories.
At 0.5B tokens the advantage is gone: per GPU-hour GLEAN-64 is 3--6\% worse than the Transformer.
The memories cost the Transformer 8--12\% of its speed and keep most of their gain per GPU-hour.

A registered check at three larger sizes, trained for 0.5B tokens each, found GLEAN-64's lead smaller than at 124M but outside seed noise at all three.
Its lead fell up to the middle size and then stayed about level: at the largest size its perplexity was 8.3\% below the Transformer's, against 14\% at 124M.
At the two smaller sizes GLEAN-64 ran slower, and did worse per GPU-hour, than the ranges we had registered allowed.

In three of its four lead comparisons there, the difference between the two nodes that ran them could move the share across the 67\% our rule required (Appendix~\ref{sec:limitations}).
A registered rerun at 355M, with both models on one node, removed this doubt against the Transformer: GLEAN-64 kept 79\% of its lead at 124M.

At 1.3B all three models ran on one node, one seed each.
There the leads over the Transformer and the speedrun-style one kept 60\% and 64\% of their value at 124M. Both are below the 67\% our rule required for a lead to hold.
The leads themselves and the 27\% deficit per GPU-hour still fell inside the ranges we had registered.

\paragraph{What did not work.}
\label{sec:failed}
Besides the memories and the spelling embeddings, the agent built more than a dozen mechanisms of its own, and none survived the controls (Appendix~\ref{sec:rejected}).
They fed the experts' routing decisions back into the network, organized the n-gram table, adapted the output to the document without gradients, or copied tokens within the window.
Part of what first looked like gains was noise in the parent run: several mechanisms gained on the first seed and lost about as much on the second.
From these failures we drew six rules for testing a mechanism, most of them standard practice~\citep{melis2018sota,narang2021transformer,bouthillier2021variance}; Appendix~\ref{sec:checklist} lists them.

\section{Related work}
\label{sec:related}

\paragraph{Memories of stored text.}
Language models that use stored text at prediction time include cache and count-based models \citep{kuhn1990cache}, nearest-neighbour language models \citep{khandelwal2020knnlm}, models trained with such a memory \citep{yogatama2021spalm,zhong2022trime}, retrieval-augmented models \citep{borgeaud2022retro} and unbounded n-gram models \citep{liu2024infinigram}.
Memory-augmented networks for rare events and episodic control rest on the premise that a memory written during training can keep a rare event after one occurrence, where gradient descent needs many \citep{kaiser2017rare,blundell2016mfec}.
Large language models answer questions about a fact less well the fewer of their pretraining documents mention it \citep{kandpal2023longtail}, and in a linear associative memory, gradient descent learns the rare associations slowly \citep{li2026muonassoc}.

COUNT reads n-gram counts as our tally memory does, but counts the corpus offline in advance \citep{magnusson2026count}; streaming n-gram language models also count over a stream \citep{goyal2009streaming,levenberg2009stream}, and NN-grams fed a network n-gram counts \citep{damavandi2016nngrams}.
Our memories count online and causally during pretraining, with the bounded summaries of streaming algorithms \citep{metwally2005spacesaving}, so that the network trains with the counts it will have at test time.
The long tables are the match model of context-mixing compressors \citep{mahoney2007lpaq1}. In a public run of research agents during our search, one agent mixed online successor counts into the output of a small GPT, without gain, and another read tables of the last successor of short contexts as inputs \citep{harris2026neonautoresearch}.

\paragraph{Spelling.}
Spelling Bee embeddings add each token's spelling to its embedding \citep{rabe2026spellingbee}, as character n-grams \citep{bojanowski2017fasttext}, morphemes \citep{botha2014compositional} and character encoders \citep{kim2016charaware} did for earlier models, but enriching subword models with character information left the learning curve of language modelling nearly unchanged in \citet{itzhak2022spellingbee}.
Kronecker embeddings replace the input embedding table by a learned projection of a fixed encoding of each token's bytes and their positions \citep{shravan2026kronecker}.
Our spelling embeddings are a variant that keeps the table, shares rows across byte features and starts at zero, so that a permuted control can test it.

\paragraph{GLEAN's parts.}
GLEAN combines published parts: mixtures of many small and shared experts \citep{shazeer2017outrageously,fedus2022switch,dai2024deepseekmoe,kimik3}, residual lanes \citep{zhu2025hyperconnections,qwen38next}, hashed n-gram tables \citep{cheng2026engram,qwen38next} and delta-rule linear attention \citep{yang2024gdn,kimilinear}.
Qwen3.8-Next and Kimi K3 already combine most of these parts in large models; GLEAN is a small member of that family, and what we add is its capacity settings and controlled comparisons.
A related replicated factorial study by one of us compares five ingredients, among them a mixture of experts and a Gated DeltaNet hybrid, in a small language model \citep{sengupta2026ingredients}.

\paragraph{Lean and research agents.}
Certigrad implemented a machine-learning system in Lean together with a proof that it is correct \citep{selsam2017certigrad}, and TorchLean formalizes, runs and verifies neural networks in Lean \citep{torchlean}.
Our specifications cover one hybrid model with its memories, and we test the training code against cases they generate instead of verifying it.
Agents that run experiments and write papers \citep{lu2024aiscientist} raise the question of how to keep their conclusions honest; pre-registration has been proposed for NLP and predictive-modelling research \citep{vanmiltenburg2021preregistering,hofman2023preregistration}, and another recent agent also pre-registered its tests \citep{prereg2026compression}.
In Karpathy's autoresearch, agents run research on the training of a small language model automatically \citep{karpathy2026autoresearch}.
Supplement~\ref{sec:related_work} discusses these and further work.

\section{Limitations}
\label{sec:limits}

\begin{itemize}
\item \emph{Scale and seeds.} The models of the search are small and were trained on at most 2B tokens of one English web corpus. Those trained for 2B tokens have 124M to 1.1B parameters in total. Most results rest on few seeds: single-seed differences below about 0.8\% are not resolved, and two of GLEAN-64's three seeds at 2B tokens differ by 0.9\%.
\item \emph{Larger sizes.} A registered check at three larger sizes found GLEAN-64's lead smaller than at 124M. At 1.3B, on one seed, its leads over both Transformers kept less than the 67\% of their 124M value that our rule required. Larger sizes remain untested, and longer training at these sizes was tested only at 757M, on one seed.
\item \emph{Repetition.} The memories' gains depend on how often the evaluation text repeats the training text: 68--99\% of what the two memories gain falls on seen text. The upper end combines three measured steps, a choice made after the results; the two registered steps give 95\%. We split the gain of the memories filled by counting, not that of GLEAN's learned n-gram table on its own. Enlarging that table together with the experts put most of the gain on new text (Table~\ref{tab:recall}), and Engram reports gains on reasoning, code and math as well as on knowledge benchmarks~\citep{cheng2026engram}.
\item \emph{Pretrained models.} On frozen Gemma~3 models, a trained read of the tables failed its registered control, so for pretrained models we report only the mixture with fitted weights.
\item \emph{Occupancy model.} It predicts recall, not loss, and its tests use one corpus and at most 2B training tokens.
\item \emph{Cost and proofs.} Throughput was measured on a shared node, and the comparison per GPU-hour depends on our unfused implementation and on a power law fitted to two points. The Lean proofs are about exact arithmetic, and the tests cover the forward pass only.
\end{itemize}
Our search for prior work covered GitHub, curated paper lists and arXiv abstracts, but no full texts; Appendix~\ref{sec:limitations} lists the remaining limitations, among them a loss of the tally memory under RoPE~\citep{su2021roformer} length extrapolation.

\section{Conclusion}

Memories filled by counting during training lower perplexity far more on seen text than on new text.
They let six layers match twelve on seen text, not on new text, and tables mixed into ten pretrained models also lower perplexity far more on seen text.
Spelling embeddings help on new text, most on rare tokens.
The gains of the models we trained are per training token.
Per GPU-hour, with our implementation, GLEAN's gain turns into a loss of up to 6.5\% at 0.5B tokens and keeps a fifth to nearly two thirds of it at 2B tokens.
How much such memories are worth depends on how much the evaluation text repeats the training text.

\bibliography{references,evolve_extra}
\bibliographystyle{iclr2025_conference}

\appendix
\section{The full record}
\label{app:record}

The appendices and the supplement are the detailed record of the work, for reproduction and checking: the architecture and the protocol in full, every run with its validation loss in nats to four decimals and its throughput, the analyses behind the main text, the mechanisms the search rejected, the formal statements with their names in the Lean development, and the pre-registered predictions with the identifiers of their rounds. Differences between losses are computed from the unrounded values, so they can differ in the last digit from the difference of the printed losses.
A difference of 0.01 nats is about 1\% of perplexity; ``w5'' marks the runs with a 5\% warmup, which are compared only with each other.
Table~\ref{tab:guide} maps each claim of the main text to the parts of this appendix that give its evidence and to the Lean theorems behind it.
\begin{table}[!htb]
\caption{Reader's guide: for each claim of the main text, where this appendix gives the evidence and which Lean theorems certify its numbers or prove its properties (modules in parentheses; Appendix~\ref{app:lean} lists all).}
\label{tab:guide}
\centering
\footnotesize
\sloppy
\begin{tabular}{@{}p{0.32\linewidth}p{0.24\linewidth}p{0.38\linewidth}@{}}
\toprule
claim of the main text & appendix & Lean theorems \\
\midrule
Memories filled by counting lower perplexity far more on seen text than on new text & \ref{sec:tally}, \emph{Text seen verbatim in training}; \ref{app:fresh} & \texttt{recall\_far\_more\_seen} (P1NumF); \texttt{b7\_mostly}, \texttt{b7\_cut\_39\_84}, \texttt{b7\_new\_44}, \texttt{b7\_range} (P1B7Shares) \\
Controls that store shuffled or random tokens in the same tables gain nothing & \ref{sec:tally}, \emph{Results} and \emph{Long contexts with one slot} & \texttt{controls\_no\_resolved\_gain} (P1B2Claims) \\
With the memories, six layers match twelve on seen text, not on new text & \ref{sec:tally}, \emph{Memory in place of depth} & \texttt{v9\_depth\_tf\_08\_11} (P1NumF); \texttt{depth\_glean\_level\_four}, \texttt{depth\_new\_55\_61\_seven} (P1B2Claims) \\
Tables mixed into ten pretrained models show the same split & \ref{sec:tally}, \emph{Tables in pretrained models} & \texttt{b1\_seen\_ten\_21\_37}, \texttt{b1\_new\_ten\_013}, \texttt{b1\_controls\_ten} (P1CdaoB1) \\
Spelling embeddings help on new text, most on rare tokens & \ref{sec:spell} & \texttt{abstract\_spell\_07\_2}, \texttt{f1a\_rank\_top100\_06}, \texttt{f1a\_rank\_10k\_4} (P1NumF); \texttt{mc1c\_N08\_1} (P1TightC) \\
The tally memory's counts are sound, and a read sees only earlier micro-batches (the read order is tested) & \ref{sec:tally}, \emph{Counts} and \emph{Read}; \ref{app:lean} & \texttt{sound\_run}, \texttt{one\_shot} (Tally); \texttt{run\_sound}, \texttt{readAt\_sound} (TallySpec); \texttt{read\_earlier\_only} (P1B2Claims) \\
A count keeps a continuation seen once, where bounded gradient steps need many occurrences & \ref{sec:tally}; \ref{app:lean} & \texttt{count\_beats\_drift} (Tally); \texttt{count\_beats\_drift\_one} (P1Drift) \\
How a one-slot table forgets, and what a bigger table buys & \ref{sec:tally}, \emph{Long contexts with one slot} and \emph{How much a bigger table buys} & \texttt{mean\_survival} (Capacity); \texttt{mean\_survival\_prob} (P1Hash) \\
GLEAN's lead per training token after 2B tokens & \ref{sec:finals} & \texttt{v9\_lead2B\_range} (P1NumF); \texttt{b2e\_main\_g256\_222} (P1EmpcB2e) \\
Per FLOP the gains barely shrink; per GPU-hour they shrink or turn into a loss & \ref{sec:compute} & \texttt{b3\_cost\_fifth\_two\_thirds} (P1EmpcB3); \texttt{gpuh05\_up\_to\_6\_5} (P1NumE) \\
A registered check at three larger sizes & \ref{sec:limitations} & \texttt{scale\_leads} (P1Scale); \texttt{r3\_trend}, \texttt{r3\_shares} (P1ScaleR3) \\
How the agent's registered predictions fared & \ref{app:predictions} & \texttt{pred\_ledger\_counts} (P1Counts); \texttt{verdicts\_eq} (Verdicts) \\
Every layer and the whole model as executable Lean specifications & \ref{app:lean} & \texttt{logitsF\_exact\_init\_glean} (Spec.ModelFull) \\
\bottomrule
\end{tabular}
\end{table}
The record contains (losses and differences in nats):
\begin{itemize}
\item \textbf{The tally memory}: online Space-Saving counts of the training data, read as a count-weighted mixture of the current token embeddings (the read of COUNT~\citep{magnusson2026count}, whose counts are made offline); two-seed gains of 0.037, 0.028 and 0.055 nats on GLEAN-64, GLEAN-128 and a Transformer at 0.5B tokens, 0.092 with the largest table (134M buckets, one seed), and 0.029 on GLEAN-128, 0.028 on GLEAN-256 and 0.074 on the Transformer at 2B tokens, while a null control that counts shuffled successors gains nothing on GLEAN-64; how its gain differs from using the same counts at the output; and Lean~4 proofs of its soundness, retention and read (Section~\ref{sec:tally} and Supplement~\ref{supp:tally}).
\item \textbf{Long-context tables}: a one-slot match memory over the training stream that keeps the last successor of every context of 7, 15 and 31 tokens and adds 0.022--0.040 nats on four models at 0.5B tokens, 0.017 and 0.026 on GLEAN-128-T and GLEAN-256-T at 2B tokens (0.089 and 0.099 with four times the buckets, which takes GLEAN-256-T to 2.722) and 0.099 on the Transformer with the tally; controls that keep its parameters and hit flags and remove the stored successors gain nothing; and a Lean model of how such a table forgets, under which four times the buckets keep 0.80 instead of 0.45 of the entries after 0.5B tokens and 0.45 instead of 0.13 after 2B (Section~\ref{sec:long}).
\item \textbf{What the memories store}: their gain falls on successors seen once in training and on text seen verbatim in training, and it replaces depth only on those positions: with the memories a 6-layer Transformer ends 0.011 below its 12-layer version and a 6-layer GLEAN-64 0.004 below (seed 0), but on the positions without an 8-token overlap with the training data both are 0.054 nats per token worse (Sections~\ref{sec:tally} and~\ref{sec:long}).
\item \textbf{Spelling embeddings}, a variant of Spelling Bee embeddings~\citep{rabe2026spellingbee}: one shared row per byte feature of the vocabulary (lowercased form, case, length, first and last bytes), zero at initialization, which lower the loss by 0.010--0.018 nats on two seeds of GLEAN-64, by 0.018--0.021 on three seeds of a Transformer at 0.5B tokens and by 0.014 at 2B tokens, against at most 0.009 for a control with permuted spellings, most on rare tokens; they add 0.011 on top of the memories at 0.5B tokens, 97\% of it on positions the memories do not reach, and 0.007--0.012 to models with both memories at 2B tokens (GLEAN-256-T: 2.7128 on two seeds, the lowest loss of the search; Section~\ref{sec:spell}).
\item \textbf{GLEAN, with evidence for each of its parts and for why it works}: the architecture and the protocol in full; results at 2B tokens against two published recipes and a Transformer baseline, per training token, per FLOP and per GPU-hour; ablations of every component; how far each capacity knob scales; and where the loss and the gains lie: 61\% of the loss, and about two thirds of the gains of more experts and of the n-gram table, fall on mid-frequency tokens; split instead by whether the target occurred earlier in the window, about two thirds of the same gains fall on targets that did not (Sections~\ref{sec:glean} to~\ref{sec:why}, and the supplement).
\item \textbf{The search and what it rejected}: which of about twenty published components helped and how they combined, how the agent's pre-registered predictions fared, and the new mechanisms that did not make it, built around the routing decision of the mixture of experts (MoE), the n-gram table and the output head, from which we derive a six-rule checklist for testing architectural mechanisms (Section~\ref{sec:rejected}, Appendix~\ref{app:predictions} and the supplement).
\item \textbf{Formal backing}: Lean~4 proofs about most of the new mechanisms, executable Lean specifications of every layer and of the whole model, which the deployed code reproduces in float32 on small test configurations, and a collision model of hashed n-gram tables that predicts the measured bucket ownership on real data to within half a percentage point (Appendix~\ref{app:lean}; Supplement~\ref{supp:lean} and~\ref{sec:msn}).
\end{itemize}

\section{The counting memories in detail}
\label{sec:tally}
This section gives the details of the tally memory and the long-context tables of Section~\ref{sec:model}.
Together they lower perplexity by 6--9\% after 0.5B training tokens and, with large tables, 12--18\% after 2B; controls with shuffled or random successors gain nothing.

Gradient descent with small steps needs many occurrences to learn a rare continuation.
A five-token context that occurs three times in 0.5B training tokens gives its parameters three small gradient steps, and a softmax that started out uniform over GPT-2's 50{,}257 tokens has then moved only a little towards the right successor.
A counter needs one occurrence: after $n$ occurrences of a context with a single successor, the read of Equation~\eqref{eq:readsimple} gives that successor the weight $n/(n+1)$, a half after one occurrence, as long as no other pair has taken its slot and no other context in its bucket has its fingerprint.
A Lean proof makes the comparison precise: after one occurrence, counting gives the successor more weight than any softmax over GPT-2's vocabulary that started uniform and whose logits moved by less than 5 per occurrence (Appendix~\ref{app:lean}).

The tally memory lowered GLEAN-64's perplexity by 4.1\% and 3.2\% on two seeds (Table~\ref{tab:memories}), about as much as doubling the experts and quadrupling the n-gram table together (3.3\%), and the control, which counts shuffled successors in the same tables, gained nothing.
It gained about 3\% on GLEAN-128 and GLEAN-256 and 5\% on the Transformer; at 2B tokens it gained about the same on GLEAN (3\%) and more on the Transformer (7\%).

Larger tables gain more: from 1 to 34\,GB of counts, each doubling of the buckets lowered GLEAN-64's perplexity by another 1.4--2\% on average, with no sign of saturation within one GPU's memory.

Contexts longer than five tokens add nothing to the tally: most of them occur once, and they compete for the same four slots per bucket as the short ones.
The long-context tables store them differently: one successor per context, the one that followed its last occurrence.
They lowered perplexity by another 3--3.5\% on GLEAN-64-T on two seeds, 2.9\% on GLEAN-128-T and 3.9\% on the Transformer with the tally; storing random successors, or only whether the context had been seen, gained nothing.

Such a table forgets, because every training token overwrites one bucket per context length.
If every write lands in an independent, uniformly random bucket, an entry written at a random time survives the later writes with probability 0.45 after 0.5B tokens but only 0.13 after 2B tokens with 268M buckets per length, and 0.80 and 0.45 with four times as many (Lean proves the formula). At 2B tokens the tables accordingly gained 2.6\% on GLEAN-256-T with 268M buckets and 9.4\% with four times as many (against the mean of GLEAN-256-T's two seeds).

The same model predicts, from the training stream alone, how much of the validation text a table can recall: the share of positions whose context still has its entry in the table.
For every validation position we computed whether its context occurred in training and how many distinct contexts followed its last occurrence, the reuse (stack) distance of cache models~\citep{mattson1970evaluation,yuan2018locality,gysi2019cache}, and applied the classical hit probability of a set-associative cache with random set mapping~\citep[for set-associative mapping in caches, see][]{smith1978comparative}.
With uniform hashing, this predicts the long tables' hit rates and the tally's shares of positions with counts within 6.2\% and 5\% of the measured values (registered before the computation; Appendix~\ref{sec:occupancy}).
The recall of a one-slot table depends mainly on its load, the number of distinct contexts per bucket: 1.8 for the 268M-bucket tables after 0.5B tokens and about 7 after 2B, so four times the buckets recall 1.43 times as much after 0.5B tokens and 2.05 times after 2B.
A recalled position was also worth less in a fuller table, 1.8--2.1 nats at loads below 2 against 0.9--1.0 at a load of about 7, so four times the buckets gained 4.0--5.1 times as much after 2B tokens but only 1.2--1.4 times after 0.5B.
In a registered sweep after 0.5B tokens, the gain rose with every larger table, and both registered predictors stayed within their tolerance (Appendix~\ref{sec:occupancy}). But the backup predictor, the recall of the contexts seen once in training, fitted the gains better than the primary one, the recall of every seen context, so our choice of the primary predictor was wrong there.
After 2B tokens, the recall of the contexts seen once in training was the registered primary predictor; scaled to the 0.099 nats that 1.07B buckets gained, it predicted that 268M and 2.15B buckets would gain 0.029 and 0.141 nats, and they gained 0.025 and 0.129.

The trained network relies on the counts.
Mixing GLEAN-64's predictions with the same counts after training, with the best weight for each context length, gains a sixth as much as training with the memory (0.6\% against 4\%), and switching off the trained model's read costs it 22\%.
Mixing the counts into the output distribution through a gate trained with the network gains nearly as much as reading them in.

As the comparison with gradient descent suggests, half of the tally's gain falls on the 3\% of positions whose top stored successor occurred exactly once in training and is the target (Appendix~\ref{sec:tally}).

The largest capacity gains in this paper came from parameters that a token reaches by a lookup (routed experts and hashed n-gram rows), and every attempt to organize those parameters better failed.
But a lookup table learns only from gradient steps.
The context of a mid-frequency target occurs a handful of times in 0.5B training tokens. With AdamW at learning rate $4\times10^{-3}$, one occurrence moves its n-gram rows by about 0.02 at most, counting the later steps over which momentum carries its gradient (5.8 times the learning rate if no other gradient reaches those rows, in a model of Adam without bias correction, $\epsilon$ and weight decay; \texttt{adam\_isolated\_value}), so a handful of occurrences moves them by about a tenth. Logits that move by at most $\eta$ per occurrence have moved by at most $n\eta$ after $n$ occurrences, so a softmax that started uniform still gives the right successor a probability of at most $e^{2n\eta}/V$ (\texttt{softmax\_le\_of\_drift}, Appendix~\ref{app:lean}).
Counting needs one occurrence.
The tally memory counts, during training, which token followed each context, and gives the network the counts.

\paragraph{Counts.}
For every context length of one, two, three or five tokens (order $n\in\{2,3,4,6\}$), the context $c_t=x_{t-n+2}\dots x_t$ of the next token is hashed into one of $P=16{,}777{,}213$ buckets of four slots, each holding $(\phi,y,\kappa,\varepsilon)$: a 16-bit fingerprint of the context, a successor token, a count and an error.
After the forward and backward pass of every training micro-batch, its pairs $(c_t,x_{t+1})$ are counted with Space-Saving~\citep{metwally2005spacesaving}: a stored pair adds its count in the batch, and a new pair takes the slot with the smallest count $m$, with count $m+c$ and error $m$.
Counting needs no gradients, so the tables are buffers without optimizer state (4.3\,GB of 32-bit integers); every read sees earlier micro-batches only, and evaluation uses the tables as they are at the end of training.

\paragraph{Read.}
At position $t$ the memory takes, for every order, the slots of $c_t$'s bucket whose fingerprint matches, their \emph{guaranteed counts} $g_k=\kappa_k-\varepsilon_k$, which never exceed the pair's true count (\texttt{sound\_run}; for the deployed batched update \texttt{readAt\_sound}), and the weights $p_k=g_k/(\sum_jg_j+\lambda)$ with $\lambda=1$; it mixes the current tied embeddings of the stored successors and adds
\begin{equation}
\begin{gathered}
u^{(n)}_t=\sum_kp_k\,E_{y_k},\qquad z_t=\Big[u^{(n)}_t,\ \log\big(1+\textstyle\sum_kg_k\big)\Big]_{n},\\
\mathrm{tally}_t=\sigma\big(\langle\mathrm{RMSNorm}(h_t),\mathrm{RMSNorm}(W_kz_t)\rangle/\sqrt d\big)\,W_vz_t
\end{gathered}
\label{eq:tally}
\end{equation}
to the n-gram sublayer's output (or, in a variant, to the final read before the head).
The weights are a sub-probability vector whose mass $G/(G+\lambda)$ grows with the evidence $G$; after $n$ occurrences of a context with one successor, that successor has weight $n/(n+\lambda)$ if its pair was never evicted and no other context shares its bucket and fingerprint (\texttt{one\_shot}, \texttt{one\_shot\_of\_kept}, \texttt{one\_shot\_deployed}).
Because the read uses the embeddings of the current step, stored successors never go stale.
$W_v=0$ at initialization, so the model starts as its parent; all new weights come from a separate random stream.
In the control, the successors are shuffled within the micro-batch before they are counted: the same tables, parameters and context occurrences, and no information about which token follows which context.

\begin{figure}[t]
\centering
\includegraphics[width=\linewidth]{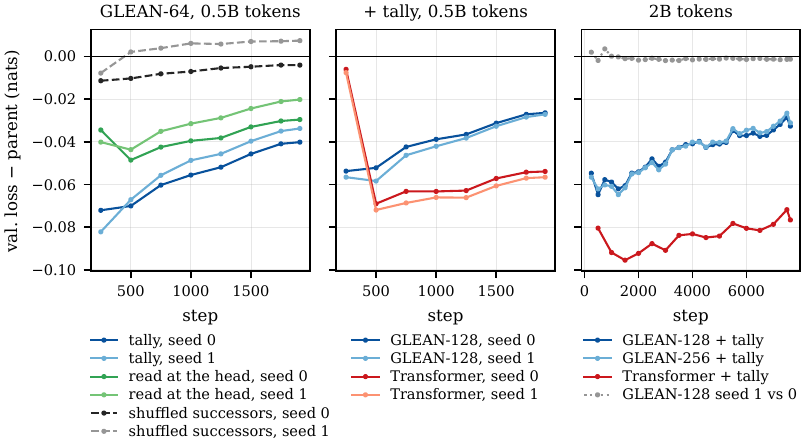}
\caption{Validation loss minus the same-seed parent's over training (the training loss of a tally run is biased: other windows of a training document were counted before, validation documents never are). \textbf{Left:} GLEAN-64 at 0.5B tokens, the tally memory read in front of layer 1 and at the head, two seeds each, and the control that counts shuffled successors. \textbf{Middle:} the tally memory on GLEAN-128 and on the Transformer at 0.5B tokens, two seeds each. \textbf{Right:} at 2B tokens, GLEAN-128, GLEAN-256 and the Transformer with the tally memory against their parents, and GLEAN-128's second seed against its first.}
\label{fig:tally}
\end{figure}

\paragraph{Results.}
Table~\ref{tab:tally} compares the tally memory with the parents' mean over four seeds, since single parent runs carry about 0.003 of noise (Section~\ref{sec:protocol}).
On GLEAN-64 at 0.5B tokens it lowered the validation loss by 0.0415 and 0.0330 on two seeds (mean 0.037), about as much as doubling the experts and quadrupling the n-gram table together (0.034, the step from GLEAN-64 to GLEAN-128 over four seeds). The control that counts shuffled successors moved it by $-0.0058$ and $+0.0076$ (mean $+0.0009$), so the gain is the information about which token follows which context, not the extra parameters, the read or the context frequencies.
Read at the head instead of in front of layer 1, the counts gained 0.026, two thirds as much.
The memory cost 8\% of the throughput (49.8K against 54.3K tokens per second) and 4.4\,GB of peak memory, and it left BLiMP (0.790 against 0.785) and PIQA (0.622 against 0.616) where they were.
On GLEAN-128, which stores more, it gained 0.0273 and 0.0290 (mean 0.028), more than GLEAN-256's 128 additional experts per layer gained over GLEAN-128 at 0.5B tokens (0.009 and 0.015). On GLEAN-256 it gained 0.036 on seed 0 (3.1173 against 3.1534), so the gain does not shrink steadily with the network's capacity. On the Transformer baseline, which stores least, it gained 0.054 and 0.057.
The update of these runs synchronized with the host several times per micro-batch, and the read was excluded from compilation~\citep{ansel2024pytorch2}; with one synchronization per order and the read compiled with the model, a 40-step benchmark of the Transformer ran at 86K instead of 96K tokens per second with 4.3\,GB more memory, the size of the tables, and the updates give identical tables (tested).
At 2B tokens, with 33.6M buckets per context length (8.6\,GB), the tally memory lowered the Transformer's validation loss from 3.0991 to 3.0264 ($-0.073$, more than at 0.5B tokens) and on a second seed from 3.0999 to 3.0252 ($-0.075$); the baseline would need about 1.8 times its training data for this loss (1.7--1.9 for data exponents 0.2--0.4, Table~\ref{tab:finals}).
With 67M buckets per context length the Transformer reached 2.9998, another 0.027 lower ($-0.100$ against the baseline, worth 2.2 times its training data).
With 33.6M buckets, its advantage peaked at $-0.095$ after 1{,}500 steps and then shrank slowly to $-0.073$, and it cost 8\% of the throughput (161K against 176K tokens per second) and 8.1\,GB of memory, the size of the tables.
On GLEAN-128 at 2B tokens, with the same table, it reached 2.8449 on two seeds (2.8464 and 2.8434), 0.031 below the mean of GLEAN-128's two seeds (2.8763 and 2.8751), about as much as at 0.5B tokens, and within 0.0035 of GLEAN-256 (2.8483 on two seeds), which has 416M more parameters, though by a different route (Table~\ref{tab:tallyoverlap}).
Its advantage was largest early ($-0.065$ after 500 steps) and shrank to about $-0.03$ in the last thousand steps, as the network's own storage caught up (Figure~\ref{fig:tally}). It cost 7\% of the throughput and 8.4\,GB of peak memory, and the model's BLiMP (0.815) and PIQA (0.650) did not differ from those of GLEAN-128's two seeds (0.809 and 0.818; 0.666 and 0.658) by more than seed and test-set noise.
On GLEAN-256 at 2B tokens it reached 2.8215 on two seeds (2.8182 and 2.8248), 0.027 below GLEAN-256 (2.8483 on two seeds): a network with twice the experts did not leave clearly less for the counts, 0.027 against 0.031 on GLEAN-128, a difference smaller than the 0.0065 between GLEAN-256-T's two seeds; at 0.5B tokens the same seed gained 0.036 on GLEAN-256 (3.1173 against 3.1534) and 0.027 on GLEAN-128.
Its advantage over GLEAN-256 was $-0.06$ over the first 1{,}500 steps and shrank to $-0.03$ at the end, as GLEAN-128-T's did, and it cost 5\% of the throughput (46K against 49K tokens per second) and 8\,GB of peak memory.

\begin{table}[t]
\caption{Tally memory at 0.5B tokens (w5 protocol): validation loss and its difference to the parent's mean over four seeds (GLEAN-64 3.1971, GLEAN-128 3.1631; GLEAN-256: two seeds, 3.1503; for the Transformer, to the same-seed parent); seeds 0 and 1. Throughput in thousands of tokens per second on one A100 (the Transformer runs shared their GPUs with analysis jobs; see the text for their overhead).}
\label{tab:tally}
\centering
\small
\begin{tabular}{lrrrrr}
\toprule
 & seed 0 & seed 1 & $\Delta$ (mean) & tok/s & memory \\
\midrule
GLEAN-64 (parent, four seeds) & 3.1962 & 3.1979 & 0 & 54.3 & 39.1\,GB \\
+ tally & 3.1556 & 3.1641 & $-0.0373$ & 49.8 & 43.5\,GB \\
+ tally read at the head & 3.1657 & 3.1766 & $-0.0260$ & 49.1 & 43.5\,GB \\
+ tally of shuffled successors (control) & 3.1913 & 3.2048 & $+0.0009$ & 49.8 & 43.5\,GB \\
+ tally, 67M buckets & 3.1248 & 3.1343 & $-0.0676$ & 51.6 & 55.3\,GB \\
\midrule
GLEAN-128 (parent, four seeds) & 3.1623 & 3.1621 & 0 & 52.1 & 45.2\,GB \\
+ tally & 3.1358 & 3.1341 & $-0.0281$ & 48.3 & 49.5\,GB \\
+ tally, 67M buckets & 3.1038 & -- & $-0.0592$ & 49.7 & 61.4\,GB \\
\midrule
GLEAN-256 (parent, two seeds) & 3.1534 & 3.1472 & 0 & 49.1 & 53.6\,GB \\
+ tally & 3.1173 & -- & $-0.0331$ & 46.8 & 57.8\,GB \\
\midrule
Transformer (parent) & 3.3430 & 3.3444 & 0 & -- & -- \\
+ tally & 3.2889 & 3.2878 & $-0.0554$ & -- & -- \\
\bottomrule
\end{tabular}
\end{table}

\paragraph{Where the gain is.}
Replaying the training stream rebuilds the tables exactly (the replayed model's validation loss is 3.15562 against the run's 3.15561), so we can ask what the memory knows about each validation position (Table~\ref{tab:tallybins}; seed 0, 2M tokens).
The gain sits where a context was seen in training and its most frequent successor is the target.
For 3.5\% of the positions the five tokens before the target were seen with the target as their top successor; there the loss falls from 0.93 to 0.37 nats, half of the whole gain.
Two- and three-token contexts whose top successor is right (17\% of the positions) give most of the rest, and where the top successor is wrong the loss changes by at most 0.023.
By target frequency, the gain grows from 0.018 nats on the 100 most frequent tokens to 0.080 on tokens ranked beyond 10{,}000, and 60\% of it falls outside the top 1{,}000 tokens, where Table~\ref{tab:lossmap} puts most of the loss.
The network does not just add the counts to its own predictions.
Mixing the parent's predictions with the same counts after training (interpolation), with the best weight for each order, gains 0.006, a sixth of the trained memory's 0.040; and zeroing the trained model's tally read costs it 0.20 nats: the trained network relies on the counts.
The second seed gives the same picture: its replay is exact, its five-token contexts with the right top successor fall from 0.93 to 0.37 nats, interpolation gains 0.0065 against the trained memory's 0.034, and the gains by target rank are 0.014, 0.033, 0.051 and 0.073.

\paragraph{Recall after one occurrence.}
The Lean statements of Section~\ref{sec:tally} predict where counting should beat gradient descent: after $n$ occurrences the read gives a successor the weight $n/(n+\lambda)$ if its pair was never evicted and no other context matches it (\texttt{one\_shot\_of\_kept}), a half after one occurrence, while a softmax that started uniform and whose logits moved by at most $\eta$ per occurrence gives it less as soon as $(n+\lambda)e^{2n\eta}<nV$, for one occurrence and GPT-2's vocabulary whenever $\eta<5$ (\texttt{count\_beats\_drift}, \texttt{count\_beats\_drift\_gpt2}).
We grouped the positions by the guaranteed count of the longest context's top successor (Table~\ref{tab:tallyshot}).
Half of the gain (51\%) falls on the 3.4\% of the positions whose top successor was seen exactly once in training and is the target; there the loss falls from 1.55 to 0.93 nats.
Pairs seen 2 to 15 times give most of the rest (47\%), pairs seen 16 to 255 times 8\% and pairs seen more often nothing: those the network has mostly learned by itself (its loss there is already 0.46 and 0.40 nats).
With four times the buckets, which evict fewer rare pairs, 65\% of the gain falls on pairs seen once, where the loss falls from 1.82 to 0.73 nats.
Where the top successor is wrong, the memory costs 0.003 nats per token (0.011 with the larger table).

\begin{table}[t]
\caption{Recall after one occurrence (GLEAN-64 + tally against its parent, seed 0, 2M validation tokens): positions grouped by the guaranteed count of the top successor in the longest context with counts, for positions where that successor is the target, and all positions where it is not. Share of the positions, change of the loss in nats per token, and the group's part of the mean change.}
\label{tab:tallyshot}
\centering
\small
\begin{tabular}{lrrrrrr}
\toprule
 & \multicolumn{3}{c}{default table (16.8M buckets)} & \multicolumn{3}{c}{67M buckets} \\
top successor seen & share & $\Delta$ & part & share & $\Delta$ & part \\
\midrule
once, and right & 3.4\% & $-0.612$ & 51\% & 4.7\% & $-1.094$ & 65\% \\
2--3 times, right & 2.9\% & $-0.292$ & 21\% & 3.8\% & $-0.439$ & 22\% \\
4--15 times, right & 4.5\% & $-0.230$ & 26\% & 5.5\% & $-0.286$ & 20\% \\
16--255 times, right & 6.7\% & $-0.045$ & 8\% & 6.3\% & $-0.047$ & 4\% \\
$\geq256$ times, right & 3.9\% & $+0.004$ & 0\% & 3.0\% & $+0.004$ & 0\% \\
wrong & 78.6\% & $+0.003$ & $-5\%$ & 76.7\% & $+0.011$ & $-11\%$ \\
\midrule
all & 100\% & $-0.040$ & 100\% & 100\% & $-0.078$ & 100\% \\
\bottomrule
\end{tabular}
\end{table}

\begin{table}[t]
\caption{Where the tally memory's gain is (GLEAN-64 + tally against its parent, seed 0, 2M validation tokens): positions grouped by the longest context (in tokens) that has counts and by whether its most frequent stored successor is the target, and by the target's frequency rank. Loss in nats per token; the contribution is the group's share of the mean difference; one contribution is given to three decimals, because its stored inputs do not decide the fourth.}
\label{tab:tallybins}
\centering
\small
\begin{tabular}{llrrrrr}
\toprule
longest context & top successor & share & parent & tally & $\Delta$ & contribution \\
\midrule
1 & right & 0.7\% & 0.78 & 0.79 & $+0.008$ & $+0.0001$ \\
1 & wrong & 4.9\% & 3.33 & 3.33 & $-0.008$ & $-0.0004$ \\
2 & right & 5.8\% & 0.83 & 0.70 & $-0.124$ & $-0.0072$ \\
2 & wrong & 25.3\% & 3.75 & 3.75 & $-0.002$ & $-0.0004$ \\
3 & right & 11.3\% & 0.75 & 0.61 & $-0.136$ & $-0.0155$ \\
3 & wrong & 41.4\% & 3.95 & 3.96 & $+0.003$ & $+0.0014$ \\
5 & right & 3.5\% & 0.93 & 0.37 & $-0.560$ & $-0.0197$ \\
5 & wrong & 7.1\% & 4.03 & 4.06 & $+0.022$ & $+0.0016$ \\
\midrule
\multicolumn{2}{l}{target rank 1--100} & 42.9\% & 1.81 & 1.79 & $-0.018$ & $-0.0079$ \\
\multicolumn{2}{l}{target rank 101--1{,}000} & 20.5\% & 3.47 & 3.43 & $-0.040$ & $-0.008$ \\
\multicolumn{2}{l}{target rank 1{,}001--10{,}000} & 25.4\% & 4.38 & 4.32 & $-0.060$ & $-0.0152$ \\
\multicolumn{2}{l}{target rank $>10{,}000$} & 11.2\% & 5.40 & 5.32 & $-0.080$ & $-0.0089$ \\
\bottomrule
\end{tabular}
\end{table}

\paragraph{Text seen verbatim in training.}
Exact counts should be best where the validation text repeats the training text, which web data does: boilerplate, quotations and copied passages survive deduplication.
During the replay we hashed every span of 8, 16 and 32 tokens of the training windows and marked each validation position whose target ends such a span (Table~\ref{tab:tallyoverlap}).
Within 0.5B training tokens, 4.6\% of the validation positions end a span of at least 8 tokens seen verbatim there, and 2.2\% one of at least 32.
The parent's loss there is lower than elsewhere but far from zero (1.5--2.8 nats), because gradient descent saw such a span once or a few times.
On these positions the tally memory gains 0.27--0.53 nats, half of its whole gain, five times what GLEAN-128's extra experts and table gain there; on the other 92.4\% it gains 0.021 per token, less than GLEAN-128's 0.031, whose gain falls 86\% on them.
The Transformer gives the same split: 44\% of its tally gain falls on the 4.6\% of positions with a verbatim overlap of at least 8 tokens.
What a larger table adds falls almost entirely on recurring text: with 67M buckets per context length, the loss on positions that end a span of at least 32 tokens seen in training falls from 2.79 to 1.14 nats, 91\% of the extra gain over the default table falls on the positions with an overlap of at least 8 tokens, and on the rest it gains 0.023 per token against the default's 0.021.
A larger network leaves less to the counts on the rest: on GLEAN-128 the tally memory gains 0.009 per token on the positions without an overlap of 8 tokens (64\% of its gain falls on the overlapping ones), still a little more than GLEAN-256's 128 additional experts per layer gain there (0.008), and 0.22--0.47 nats on the overlapping positions, where GLEAN-256 gains 0.03--0.04. On GLEAN-128, interpolation after training gains a fifth as much as the trained memory (0.005 against 0.027).
Four times the training data covers more of the validation text: after 2B tokens, 11\% of the positions end a span of at least 8 tokens seen in training (6.6\% for 32), and the Transformer's tally gain grew on both kinds of positions, to 0.25--0.41 nats on the overlapping ones (49\% of its gain). At 2B tokens the replay is exact as well (3.02641 against 3.02637), zeroing the read costs 0.34 nats, and interpolation after training gains 0.013 against the trained memory's 0.073.
At 2B tokens, GLEAN-128-T and GLEAN-256 reach the same validation loss by different routes (Table~\ref{tab:tallyoverlap}, bottom): 76\% of the tally memory's gain falls on the 11\% of the positions with a verbatim overlap of at least 8 tokens, where it gains 0.12--0.27 nats, and 79\% of GLEAN-256's gain falls on the other positions, where it gains 0.028 per token against the tally memory's 0.007.
So the tally memory is the faster store for what recurs exactly, and a larger network the better one for what does not: the two are complements, and GLEAN-256-T, which has both, reached one of the two lowest losses of the search without the long tables of Section~\ref{sec:long} (2.8215 on two seeds, against 2.8236 for GLEAN-128-T with twice the buckets, a difference within the 0.0065 between GLEAN-256-T's seeds).

\begin{table}[t]
\caption{Gains of the tally memory and of more capacity by the longest span ending at the target that occurs verbatim in a training window (seed 0, 2M validation tokens; the first 30 positions of a window have too little context to tell). Top: at 0.5B tokens over GLEAN-64, the tally memory with the default table, with four times the buckets, and with the default table and the long-context tables (Section~\ref{sec:long}), and GLEAN-128's extra capacity (128 instead of 64 experts, four times the n-gram buckets). Bottom: at 2B tokens over GLEAN-128, the tally memory (GLEAN-128-T) and GLEAN-256's 128 additional experts per layer, which reach the same validation loss. Loss and differences in nats per token.}
\label{tab:tallyoverlap}
\centering
\small
\setlength{\tabcolsep}{4pt}
\begin{tabular}{lrrrrrr}
\toprule
\multicolumn{7}{l}{\emph{0.5B tokens, over GLEAN-64}} \\
 & & & \multicolumn{3}{c}{+ tally} & \\
verbatim overlap & share & parent & default & 67M buckets & + long tables & GLEAN-128 \\
\midrule
$\geq32$ tokens & 2.2\% & 2.79 & $-0.527$ & $-1.657$ & $-2.095$ & $-0.084$ \\
16--31 tokens & 0.6\% & 2.11 & $-0.526$ & $-1.223$ & $-1.348$ & $-0.116$ \\
8--15 tokens & 1.9\% & 1.48 & $-0.271$ & $-0.588$ & $-0.493$ & $-0.071$ \\
fewer than 8 tokens & 92.4\% & 3.23 & $-0.021$ & $-0.023$ & $-0.016$ & $-0.031$ \\
first 30 positions & 2.9\% & 3.99 & $-0.050$ & $-0.092$ & $-0.080$ & $-0.030$ \\
\midrule
all & 100\% & 3.20 & $-0.040$ & $-0.078$ & $-0.080$ & $-0.033$ \\
gain share on overlaps $\geq8$ & & & 49\% & 69\% & 78\% & 11\% \\
\midrule
\multicolumn{7}{l}{\emph{2B tokens, over GLEAN-128}} \\
verbatim overlap & share & parent & + tally & & & GLEAN-256 \\
\midrule
$\geq32$ tokens & 6.6\% & 2.54 & $-0.270$ & & & $-0.050$ \\
16--31 tokens & 1.3\% & 2.01 & $-0.240$ & & & $-0.057$ \\
8--15 tokens & 3.3\% & 1.42 & $-0.123$ & & & $-0.045$ \\
fewer than 8 tokens & 85.9\% & 2.94 & $-0.007$ & & & $-0.028$ \\
first 30 positions & 2.9\% & 3.73 & $-0.055$ & & & $-0.026$ \\
\midrule
all & 100\% & 2.88 & $-0.033$ & & & $-0.030$ \\
gain share on overlaps $\geq8$ & & & 76\% & & & 18\% \\
\bottomrule
\end{tabular}
\end{table}

\begin{table}[t]
\caption{Share of the memories' gain that falls on seen text, in each of the 17 models with both memories that we measured (seed 0 unless noted; table sizes per context length in parentheses where they differ from the defaults, 16.8M buckets for the tally at 0.5B tokens, 33.6M at 2B and 268M for each long table, or where they contrast two rows). ``Tally'' and ``long tables'': the share of each memory's own gain, where the two parts were measured separately; ``both'': the share of what the two gain together. A share above 100\% means that the memory loses on new text; --: the two memories were measured only together. Section~\ref{sec:recall} gives the ranges over these models. $^\ast$Combines three measured steps, a choice made after the results; the two registered steps give 95\% for both memories.}
\label{tab:bothshares}
\centering
\small
\begin{tabular}{llrrr}
\toprule
model & tokens & tally & long tables & both \\
\midrule
GLEAN-64-T & 0.5B & 49\% & 108\% & 78\% \\
Transformer & 0.5B & 44\% & 95\% & 68\% \\
GLEAN-128-T & 0.5B & 64\% & 110\% & 91\% \\
Transformer (tally 67M, long 1.07B) & 2B & 59\% & 99\% & 81\% \\
GLEAN-128-T (tally 67M, long 268M) & 2B & 80\% & 107\% & 87\% \\
GLEAN-128-T (tally 67M, long 1.07B) & 2B & 80\% & 100\% & 93\% \\
GLEAN-256-T (long 1.07B) & 2B & 74\% & 105\%$^\ast$ & 99\%$^\ast$ \\
GLEAN-256-T (long 268M) & 2B & 74\% & 115\% & 93\% \\
GLEAN-64-T, seed 1 & 0.5B & 57\% & 98\% & 81\% \\
GLEAN-64-T, long tables, 4$\times$ buckets & 0.5B & 49\% & 110\% & 85\% \\
GLEAN-64-T, long tables, six lengths & 0.5B & 49\% & 98\% & 77\% \\
GLEAN-64-T, seed 1, 4$\times$ buckets & 0.5B & 57\% & 113\% & 92\% \\
GLEAN-64-T, seed 1, six lengths & 0.5B & 57\% & 101\% & 84\% \\
GLEAN-64-T (tally 67M) & 0.5B & 69\% & 70\% & 70\% \\
GLEAN-64-T (tally 67M), 4$\times$ buckets & 0.5B & 69\% & 91\% & 76\% \\
Transformer, 6 layers & 0.5B & -- & -- & 68\% \\
GLEAN-64-T, 6 layers & 0.5B & -- & -- & 72\% \\
\bottomrule
\end{tabular}
\end{table}

\paragraph{Long contexts with one slot.}
\label{sec:long}
Contexts of seven and eleven tokens in the Space-Saving tables add nothing (Table~\ref{tab:tallyabl}): those tables give a long context the same 16.8M buckets of four slots as a short one, and most long contexts occur once.
What recurs verbatim needs a different store.
A \emph{long-context table} keeps one 32-bit word per bucket (a 16-bit fingerprint of the context and the successor of the context's \emph{last} occurrence) in 268M buckets (1\,GB) per context length.
For contexts of 7, 15 and 31 tokens the read appends $[\,\chi\,E_y,\ \chi\,]$ per context length to $z_t$ in Equation~\eqref{eq:tally}, where the hit flag $\chi\in\{0,1\}$ says whether the stored fingerprint is the context's and $y$ is the stored successor: the match model of context-mixing compressors~\citep{mahoney2007lpaq1}, kept over the training stream and read by the network.
Within a micro-batch the last occurrence wins, which is what writing the batch position by position gives (\texttt{longUpdate\_eq\_last}), and a hit returns a successor that followed a context with the same bucket and fingerprint in the training stream (\texttt{longRead\_sound}); the deployed update and read reproduce the Lean definitions on test cases (Appendix~\ref{app:lean} and Supplement~\ref{supp:lean}).
On GLEAN-64-T at 0.5B tokens the tables lowered the validation loss from 3.1556 to 3.1249 ($-0.031$; Table~\ref{tab:long}), and from 3.1641 to 3.1285 on the second seed ($-0.036$); they cost 3\,GB of peak memory and no throughput (51.1K and 50.3K tokens per second against the parents' 49.8K and 49.7K, whose tally update was the older, slower one).
Their gain grew throughout training ($-0.008$, $-0.023$ and $-0.040$ after 250, 1{,}000 and 1{,}907 steps on seed 0, and $-0.000$, $-0.028$ and $-0.044$ on seed 1, on the 2M validation tokens of the periodic evaluations, which hold more recurring text than the 10.5M of the final one), and it was larger than the 0.005--0.030 we had predicted for both seeds.

The tables forget.
Every training position writes one bucket per context length, so after 0.5B tokens each of the 268M buckets has been written about twice.
If writes land in independent, uniformly distributed buckets, an entry followed by $k$ writes of other contexts survives with probability $(1-1/P)^k$ (\texttt{own\_prob}), and an entry written at a uniformly random one of the $N$ write times survives with probability $\tfrac PN\big(1-(1-1/P)^N\big)$ (\texttt{mean\_survival}, Appendix~\ref{app:lean}): 0.45 after 0.5B tokens and 0.13 after 2B tokens with 268M buckets, 0.80 and 0.45 with four times as many, and more buckets never lower it (\texttt{mean\_survival\_mono}).
Four times the buckets (12.9\,GB) lowered the loss by another 0.0134 (3.1114), and six context lengths (5, 7, 11, 15, 23 and 31 tokens, 6.4\,GB) instead of three by 0.0130 (3.1119; Table~\ref{tab:long}); on the second seed they lowered it by 0.0072 and 0.0073 (3.1213 and 3.1211 against 3.1285).
The tables helped every model we added them to: GLEAN-128-T by 0.030 (3.1062 against 3.1358), GLEAN-64-T with the 67M-bucket tally by 0.022 (3.1025 against 3.1248; with four times the long buckets 3.0982, the lowest loss of GLEAN-64 at 0.5B tokens), and the Transformer with the tally by 0.040 (3.2492 against 3.2889).
At 2B tokens, with four times the buckets (1.07B per context length, 12.9\,GB), they lowered the loss of the Transformer with the 67M-bucket tally from 2.9998 to 2.9008 ($-0.099$; Table~\ref{tab:finals}), as much again as the tally had gained over the Transformer and more than the $-0.015$ to $-0.080$ we had predicted, at 96\% of its throughput (157K against 164K tokens per second) and with 46\,GB of peak memory against 34.
On seed 0, the Transformer with both memories lies 0.015 below GLEAN-64 without them, and the Transformer alone would need about 6.2 times its training data for this loss (4.5--10 for data exponents 0.2--0.4).
This gain, too, is recall: on the 2M validation tokens it is 0.126 nats, of which 0.103 falls on the 6.6\% of the positions that end a span of at least 32 tokens seen in training (2.22 nats to 0.66), while on the 86\% without an overlap of eight tokens the loss rises by 0.001. The tables hit at 10.71\%, 4.96\% and 3.45\% of the positions of the first 16 validation windows, and zeroing their blocks costs 0.148 nats.
On GLEAN at 2B tokens the tables, with 268M buckets per context length, lowered the loss of GLEAN-128-T with the 67M-bucket tally from 2.8236 to 2.8062 ($-0.017$) and that of GLEAN-256-T from 2.8215 (the mean of two seeds) to 2.7953 ($-0.026$; Table~\ref{tab:finals}); both gains were within the $-0.003$ to $-0.030$ we had predicted.
With four times the buckets (1.07B per context length, 12.9\,GB) the tables took GLEAN-128-T with the 67M-bucket tally to 2.7350 and GLEAN-256-T to 2.7223, the lowest loss of the search without the spelling embeddings of Section~\ref{sec:spell}: another 0.071 and 0.073 below the 268M-bucket tables and 0.089 and 0.099 below the parents without long tables (for GLEAN-256-T, the mean of two seeds each), at the throughput of the 268M-bucket runs (48.9K and 46.1K tokens per second) and with 74\,GB of peak memory.
We had predicted $-0.005$ to $-0.050$ against the 268M-bucket tables and $-0.020$ to $-0.080$ against the parents, so both predictions failed by underestimating the gain, as the mean survival of an entry, 0.45 instead of 0.13 (\texttt{mean\_survival}), had suggested. On the 2M validation tokens the gap to the 268M-bucket tables grew until the end of training ($-0.092$ and $-0.095$ at the last evaluation).
The extra gain is recall as well: on the 2M validation tokens GLEAN-256-T with the larger tables (seed 0) is 0.095 nats below the 268M-bucket run, and the 11\% of the positions that end a span of at least eight tokens seen in training contribute 0.097 of it (on the 6.6\% that end one of 32 tokens or more the loss falls from 1.84 to 0.61 nats), while on the 86\% without such an overlap it rises by 0.005 nats per position. The larger tables hit at 10.71\%, 4.96\% and 3.45\% of the positions of the first 16 validation windows for contexts of 7, 15 and 31 tokens.

Two controls keep the read, its parameters and the hit flags, and remove the stored successors.
With the successor of a random other position of the micro-batch stored in place of the real one, GLEAN-64-T with the tables ended at 3.1588, 0.003 above the parent; with the successor blocks of the read set to zero, so that only the hit flags remain, at 3.1610 ($+0.005$, just above the $-0.010$ to $+0.004$ we had predicted).
Both lie 0.034--0.036 above the tables: the tables' gain is the stored successor, not the knowledge that a long context recurred or the read's parameters.

The gain is recall of text seen verbatim (Table~\ref{tab:tallyoverlap}; seed 0, 2M validation tokens, with the replayed tables, which reproduce the run's validation loss to $2\times10^{-5}$).
On the 2.2\% of the positions that end a span of at least 32 tokens seen in training, the loss falls from GLEAN-64-T's 2.26 nats to 0.70 (GLEAN-64: 2.79), 85\% of the tables' gain; on spans of 16--31 and 8--15 tokens it falls from 1.58 to 0.76 and from 1.21 to 0.99 nats, and on the 92\% of the positions without an overlap of eight tokens it rises by 0.004.
The tables hit at 5.8\%, 2.9\% and 2.4\% of the positions of the first 16 validation windows for contexts of 7, 15 and 31 tokens, and zeroing their blocks of the trained read costs 0.049 nats, more than they gain, so the trained network relies on them (zeroing the whole read costs 0.24).
Matching contexts after normalizing case, leading spaces and digits would add little: it raises the share of all validation positions (the first 30 of each window included) that end a span seen in training from 4.76 to 5.75\% for spans of 8 tokens, but only from 2.85 to 3.05\% for 16 and from 2.23 to 2.33\% for 32.

\paragraph{How much a bigger table buys.}
\label{sec:occupancy}
A recalled position is worth less in a fuller table: 1.8--2.1 nats at fewer than two distinct contexts per bucket, but 0.6 at 29.

A table can return a stored successor only if the context occurred in training and its entry is still in its bucket.
We model the hash functions as independent and uniform, and a bucket of $K$ slots as keeping the $K$ keys used most recently (an idealization: the long tables keep the last write, the Space-Saving tally evicts by count), so that each table is a hashed cache of the training stream.
An entry then survives the $F$ distinct keys used after it if fewer than $K$ of them land in its bucket, with probability $\sum_{j<K}\binom Fj B^{-j}(1-1/B)^{F-j}$ for $B$ buckets (\texttt{survive\_slots\_prob}), the classical hit probability of a set-associative cache with random set mapping and least-recently-used replacement~\citep[for set-associative mapping in caches, see][]{smith1978comparative}; for one slot this is $(1-1/B)^F$, which lies between $e^{-F/(B-1)}$ and $e^{-F/B}$ (\texttt{survival\_le\_exp}, \texttt{exp\_le\_survival}).
This reuse distance $F$ is the stack distance of \citet{mattson1970evaluation}, from which cache models predict hit rates~\citep{yuan2018locality,gysi2019cache}; probabilistic approaches to data-locality analysis include StatCache~\citep{berg2004statcache}.
The predicted recall of a table is the share of validation positions whose key occurred in training, each weighted by the survival of its entry.
For one slot, it never falls when the table grows, never exceeds the share of positions whose key occurred in training and tends to that share as $B$ grows, and a larger table's advantage in survival, $(1-1/B')^F/(1-1/B)^F$ for $B'>B$, grows with $F$, that is with the length of training (\texttt{recall\_mono}, \texttt{recall\_le}, \texttt{tendsto\_recall}, \texttt{survival\_ratio\_mono}).

We computed this recall exactly on the training stream of our runs (the shards in the data order of seed 0, 2.0B positions; one hour on CPU), at every position of the 10.5M validation tokens, after 0.25B, 0.5B, 1B and 2B training tokens.
The keys were the contexts of 1, 2, 3, 5, 7, 15 and 31 tokens and the tally's (context, successor) pairs; keys of up to four tokens are exact, longer ones 64-bit hashes.
The quantities, the model and a go/no-go rule were registered before the computation: the predicted hit rates of the long tables had to lie within 20\% of the measured ones, the predicted recall had to order every pair of measured gains of table size that differ by at least 0.005 nats, and four times the long tables' buckets had to raise the recall more after 2B tokens than after 0.5B.
All three held.

The predictions match what the runs measured with their own hash functions (Table~\ref{tab:occupancy}): the six hit rates of the long tables within 6.2\%, five of them within 3\%, and the twelve shares of the tally within 5\%, eleven of them slightly low (\texttt{gate\_a}, \texttt{hit\_within3}, \texttt{tally\_within5}, \texttt{tally\_low}).
The runs measured the hit rates on the first 16 validation windows, which repeat the training text more than the rest; on the 2M validation tokens the model predicts 4.0\%, 1.7\% and 1.2\% with 268M buckets after 0.5B tokens and 8.5\%, 4.4\% and 3.4\% with 1.07B buckets after 2B (\texttt{hit\_rates\_2m}).
In all 17 pairs of gains of table size, the larger table gained more and has the larger predicted recall (4 pairs of the long tables, 10 of the tally and 3 of the n-gram table; Tables~\ref{tab:capacity2}, \ref{tab:tallyabl}, \ref{tab:tally}, \ref{tab:long} and~\ref{tab:finals}; \texttt{gate\_b}); the registration expected this from the model's monotonicity, so it checks the computation, not the model.

The recall of a one-slot table depends mainly on its load, the number of distinct keys in training per bucket.
Long contexts are nearly all new: for contexts of 7, 15 and 31 tokens, 91--98\% of the first 2B positions have a context that had not occurred before (\texttt{new\_contexts}), so the load of a long table grows almost in proportion to the training tokens.
For contexts of 7 tokens, the share of the positions with a seen context that the table recalls is the same, 0.62, for the 268M-bucket tables after 0.5B tokens and the 1.07B-bucket tables after 2B, whose loads are both about 1.8 (\texttt{recalled\_share}).
At loads from 5 to 100 each doubling of the table multiplies the predicted recall by 1.38--1.55 (\texttt{doubling\_high\_c7}, \texttt{doubling\_high\_c15}, \texttt{doubling\_high\_c31}), for every context length and training length, because such a table keeps only the entries written in roughly the last $B$ distinct keys, the idea behind Che's characteristic-time approximation for least-recently-used caches~\citep{che2002hierarchical}. Between loads of 0.9 and 1.8 a doubling adds 13--32\%, and below a load of 0.3 less than 5\% (\texttt{doubling\_mid}, \texttt{doubling\_low}).
The 268M-bucket tables had a load of 1.8 after 0.5B tokens and 6.8--7.3 after 2B, the 1.07B-bucket tables 1.7--1.8 after 2B, so four times the buckets recalled 1.43 times as many positions after 0.5B tokens and 2.05 times after 2B (mean over the three context lengths; \texttt{loads}, \texttt{gate\_c}).

A registered sweep tested how the gain grows with the table size (Table~\ref{tab:occsweep}); its two predictors, their tolerances and the verdict rules were written down before the runs.
On the Transformer with the 16.8M-bucket tally, after 0.5B tokens, long tables with $2^{24}$, $2^{26}$, $2^{27}$, $2^{28}$, $2^{29}$ and $2^{30}$ buckets gained 0.0033, 0.0103, 0.0233, 0.0404, 0.0513 and 0.0571 nats (means of two seeds, which agreed within 0.0035), so the gain rose with every larger table, as registered (\texttt{e1\_gains}, \texttt{e1\_order}, \texttt{e1\_seeds}).
Scaled by one least-squares factor, each predictor stayed within its tolerance of 0.006 nats plus 20\% of the prediction at all six sizes: the recall of every seen context (H1, the primary one) and the recall of the contexts seen exactly once in training (H2), which fitted better, with a root-mean-square residual of 0.0032 against 0.0052 nats (\texttt{e1\_shape\_h1}, \texttt{e1\_shape\_h2}, \texttt{e1\_rms}).
The backup predictor thus beat the primary one, so our registered choice of the primary predictor was wrong after 0.5B tokens.
Anchored instead on the run of Table~\ref{tab:long} with 268M buckets, H1 over-predicted the gains of the three smallest tables by 0.006--0.010 nats and H2 those of the two largest by 0.006 and 0.013 (\texttt{e1\_apriori}).
After 2B tokens, with the 67M-bucket tally, H2, the primary predictor there, gave 0.029 and 0.141 nats for $2^{28}$ and $2^{31}$ buckets, scaled to the 0.099 that $2^{30}$ buckets gained (Table~\ref{tab:finals}); the runs gained 0.025 and 0.129, both within its tolerance of 0.008 nats plus 20\% of the prediction, while H1 predicted 0.048 for $2^{28}$ buckets, outside it (\texttt{e2\_gains}, \texttt{e2\_order}, \texttt{e2\_h2\_consistent}, \texttt{e2\_h1\_inconsistent}, \texttt{e2\_within}).

The gain per unit of predicted recall depended on the load in the same way after both training lengths: 1.80--1.85 nats at loads of 0.45--1.8 after 0.5B tokens and 2.02--2.08 at loads of 0.89--1.8 after 2B, but 1.44 at a load of 3.6, 0.91 and 1.03 at loads of 7.3 and 7.1, and 0.61 at 29 (\texttt{value\_per\_recall}, \texttt{loads\_e12}).
A fuller table therefore both recalls fewer positions and gains less on each: four times the buckets gained 4.0--5.1 times as much after 2B tokens, where they lowered the load from about 7 to 1.8 (\texttt{ratio\_2b}, \texttt{gain\_ratios}), but 1.2--1.4 times after 0.5B, where it fell from 1.8 to 0.45.
We did not test why a recalled position is worth less in a fuller table.

Single tokens follow Zipf's law with exponent one (1.02); for contexts of 3 to 31 tokens the rank-frequency curves have exponents $\alpha$ of 0.62--0.73 (\texttt{zipf\_exponents}), so a table that kept the $B$ most frequent contexts would hold a share growing like $B^{1-\alpha}$, not like $\log B$ (\texttt{zipf\_sum\_lower}, \texttt{zipf\_sum\_upper}, \texttt{zipf1\_head\_mass}). Zipf's law has also been used to derive Heaps' law on the growth of the vocabulary and, under broad assumptions, the neural scaling law~\citep{debowski2026zipf}.

\begin{table}[t]
\caption{Recall predicted from the training stream with uniform hashing, against the recall the runs measured with their own hash functions. Long tables: hit rates for contexts of 7, 15 and 31 tokens on the first 16 validation windows, where the runs measured them. Tally memory: shares of the 2M validation positions whose longest context with counts has 5 tokens, at least 3, and at least 2. The registered rule required the hit rates within 20\% of the measured ones; the relative errors quoted in the text use the unrounded values.}
\label{tab:occupancy}
\centering
\small
\begin{tabular}{lllrr}
\toprule
memory & buckets & tokens & predicted & measured \\
\midrule
long tables, hit rate & 268M & 0.5B & 5.79, 2.92, 2.25\% & 5.81, 2.90, 2.40\% \\
 & 1.07B & 2B & 10.44, 4.96, 3.35\% & 10.71, 4.96, 3.45\% \\
\midrule
tally, share with counts & 16.8M & 0.5B & 10.2, 60.3, 93.7\% & 10.6, 63.3, 94.4\% \\
 & 67M & 0.5B & 17.0, 72.2, 96.3\% & 17.4, 73.0, 96.3\% \\
 & 33.6M & 2B & 13.2, 66.7, 95.7\% & 13.8, 70.1, 97.5\% \\
 & 67M & 2B & 17.0, 72.9, 97.3\% & 17.8, 76.2, 98.0\% \\
\bottomrule
\end{tabular}
\end{table}

\begin{table}[t]
\caption{Registered sweep and prediction runs of the long tables on the Transformer with the tally memory: the load after training (distinct contexts per bucket, mean over contexts of 7, 15 and 31 tokens), the registered predictions of the gain (H1: recall of every seen context; H2: recall of the contexts seen once in training; scaled to the runs of Table~\ref{tab:long} with 268M buckets at 0.5B tokens and Table~\ref{tab:finals} with 1.07B at 2B), the measured gain in validation loss (nats) against the same model without long tables, and the gain per unit of predicted recall. 0.5B tokens: 16.8M-bucket tally, means of two seeds; 2B tokens: 67M-bucket tally, one seed; the 1.07B row at 2B is the run of Table~\ref{tab:finals}.}
\label{tab:occsweep}
\centering
\small
\begin{tabular}{lrrrrr}
\toprule
buckets & load & H1 & H2 & gain & gain per recall \\
\midrule
\multicolumn{6}{l}{\emph{0.5B training tokens}} \\
$2^{24}$ (16.8M) & 29 & 0.0096 & 0.0028 & 0.0033 & 0.61 \\
$2^{26}$ (67M) & 7.3 & 0.0201 & 0.0115 & 0.0103 & 0.91 \\
$2^{27}$ (134M) & 3.6 & 0.0289 & 0.0228 & 0.0233 & 1.44 \\
$2^{28}$ (268M) & 1.8 & 0.0397 & 0.0397 & 0.0404 & 1.82 \\
$2^{29}$ (537M) & 0.91 & 0.0496 & 0.0569 & 0.0513 & 1.85 \\
$2^{30}$ (1.07B) & 0.45 & 0.0567 & 0.0697 & 0.0571 & 1.80 \\
\midrule
\multicolumn{6}{l}{\emph{2B training tokens}} \\
$2^{28}$ (268M) & 7.1 & 0.0483 & 0.0295 & 0.0245 & 1.03 \\
$2^{30}$ (1.07B) & 1.8 & 0.0990 & 0.0990 & 0.0990 & 2.02 \\
$2^{31}$ (2.15B) & 0.89 & 0.1258 & 0.1408 & 0.1295 & 2.08 \\
\bottomrule
\end{tabular}
\end{table}

\paragraph{Memory in place of depth.}
If the memories store what the network would otherwise store in its weights, a shallower network with them might reach a deeper one without them, as a 12-layer Transformer with a product-key memory outperformed a 24-layer one \citep{lample2019pkm}.
A Transformer with 6 layers instead of 12 ended 0.090 above the 12-layer one (3.4327 against 3.3430); with the tally and the long tables it ended at 3.3323, 0.100 lower than without them and 0.011 below the 12-layer Transformer, at 216K tokens per second (the 12-layer Transformer: 170K on its second seed; Table~\ref{tab:long}).
The same holds for GLEAN-64: with 6 layers it ended 0.077 above the 12-layer GLEAN-64 (3.2736, at 95.6K tokens per second against 54.4K), and with the memories at 3.1921, 0.081 lower than without them and 0.004 below the 12-layer GLEAN-64, at 86.0K tokens per second.
In both families the advantage is recall.
On the 2M validation tokens the 6-layer Transformer with the memories is 0.020 below the 12-layer one; the 4.6\% of the positions that end a span of at least eight tokens seen in training contribute $-0.069$ (2.25 nats per position on spans of 32 tokens or more), and on the other 92.4\% it is 0.054 nats per position worse, $+0.050$ in total.
On a second seed of the Transformer, 6 layers ended 0.094 above 12 layers without the memories and 0.009 below them with the memories (3.3353 against 3.3444), and on the 2M validation tokens 0.018 below, with $-0.069$ from the same 4.6\% of the positions and 0.057 nats per position worse, $+0.053$ in total, on the other 92.4\%.
The 6-layer GLEAN-64 with the memories is 0.012 below the 12-layer one on the same tokens, with $-0.061$ from the same 4.6\% of the positions (2.07 nats per position on spans of 32 tokens or more) and again 0.054 nats per position worse, $+0.050$ in total, on the other 92.4\%.
On a third seed of the Transformer, 6 layers ended 0.096 above 12 layers without the memories and 0.008 below them with the memories (3.3333 against 3.3409), and 0.058 nats per position worse on the other 92.4\%; on a second seed of GLEAN-64, 6 layers with the memories ended 0.005 below 12 layers (3.1933 against 3.1979) and 0.055 nats per position worse on the other 92.4\%.
These three runs ran on a second node; a parity check of one configuration on both nodes found the second node's training loss 0.0022 nats higher on average (exact permutation test, $p=0.71$).

\begin{table}[t]
\caption{Long-context tables (one slot per bucket; contexts of 7, 15 and 31 tokens and 268M buckets per length unless noted) and admission at 0.5B tokens (w5 protocol, seed 0 unless noted): validation loss of the parent and of the model with the change, and their difference.}
\label{tab:long}
\centering
\small
\begin{tabular}{llrrr}
\toprule
parent & change & parent & with it & $\Delta$ \\
\midrule
GLEAN-64-T & long tables (3.2\,GB) & 3.1556 & 3.1249 & $-0.0307$ \\
GLEAN-64-T, seed 1 & long tables & 3.1641 & 3.1285 & $-0.0356$ \\
GLEAN-64-T & long tables, 4$\times$ buckets (12.9\,GB) & 3.1556 & 3.1114 & $-0.0442$ \\
GLEAN-64-T & long tables, six lengths (6.4\,GB) & 3.1556 & 3.1119 & $-0.0437$ \\
GLEAN-64-T, seed 1 & long tables, 4$\times$ buckets & 3.1641 & 3.1213 & $-0.0428$ \\
GLEAN-64-T, seed 1 & long tables, six lengths & 3.1641 & 3.1211 & $-0.0430$ \\
GLEAN-64-T, 67M buckets & long tables & 3.1248 & 3.1025 & $-0.0223$ \\
GLEAN-64-T, 67M buckets & long tables, 4$\times$ buckets & 3.1248 & 3.0982 & $-0.0266$ \\
GLEAN-128-T & long tables & 3.1358 & 3.1062 & $-0.0296$ \\
Transformer + tally & long tables & 3.2889 & 3.2492 & $-0.0397$ \\
Transformer, 6 layers & tally + long tables & 3.4327 & 3.3323 & $-0.1004$ \\
GLEAN-64, 6 layers & tally + long tables & 3.2736 & 3.1921 & $-0.0814$ \\
GLEAN-64-T & admission (loss above one nat) & 3.1556 & 3.1493 & $-0.0063$ \\
\bottomrule
\end{tabular}
\end{table}

\begin{table}[t]
\caption{Where the gains fall. Compare the columns: per position, the memories gain far more on seen text, the few positions that repeat the training text, than on new text, and more experts and spelling put most of their gain on new text. ``Seen text'': validation positions whose target ends a span of at least eight tokens that occurs verbatim in the model's training tokens (4.6\% of the positions within 0.5B tokens, 11\% within 2B); ``new text'': the remaining positions, without the first 30 of each window. Perplexity change on each group, and the part of the whole gain that falls on seen text (all: the change on new text is a small loss). Seed 0, 2M validation tokens; per-position losses are in Appendix~\ref{sec:tally}.}
\label{tab:recall}
\centering
\small
\begin{tabular}{lrrr}
\toprule
 & \multicolumn{2}{c}{perplexity change} & gain on \\
model: change & seen text & new text & seen text \\
\midrule
\multicolumn{4}{l}{\emph{0.5B training tokens}} \\
GLEAN-64: + tally memory & $-35\%$ & $-2.0\%$ & 49\% \\
GLEAN-64: + tally memory, 67M buckets & $-69\%$ & $-2.3\%$ & 69\% \\
GLEAN-64-T: + long tables & $-61\%$ & $+0.4\%$ & all \\
GLEAN-128: + tally memory & $-30.5\%$ & $-0.9\%$ & 64\% \\
Transformer: + tally memory & $-40\%$ & $-3.0\%$ & 44\% \\
GLEAN-64: 128 experts, 4$\times$ table rows (GLEAN-128) & $-8\%$ & $-3.1\%$ & 11\% \\
GLEAN-128: 256 experts (GLEAN-256) & $-3\%$ & $-0.8\%$ & 16\% \\
GLEAN-64-T with long tables: + spelling & $-0.6\%$ & $-1.2\%$ & 2\% \\
Transformer, 12 layers: 6 layers with both memories & $-77\%$ & $+5.6\%$ & \\
GLEAN-64, 12 layers: 6 layers with both memories & $-73\%$ & $+5.5\%$ & \\
\midrule
\multicolumn{4}{l}{\emph{2B training tokens}} \\
GLEAN-128: + tally memory & $-20\%$ & $-0.7\%$ & 76\% \\
GLEAN-128: 256 experts (GLEAN-256) & $-5\%$ & $-2.7\%$ & 18\% \\
Transformer: + tally memory & $-29\%$ & $-4.1\%$ & 49\% \\
Transformer + tally (67M): + long tables (1.07B) & $-67\%$ & $+0.1\%$ & 99\% \\
GLEAN-256-T: long tables with 1.07B, not 268M buckets & $-58\%$ & $+0.5\%$ & all \\
\bottomrule
\end{tabular}
\end{table}

Web text repeats itself: language-modelling corpora hold many near-duplicates and long repeated substrings, and in standard datasets, more than 4\% of the validation set overlaps with the training set \citep{lee2022dedup}. Our validation documents, although held out from training, share many spans with the training documents. For nearest-neighbour language models, large n-gram overlaps between the datastore and the evaluation text were found to be important for performance, even if the datastore is the training data \citep{drozdov2022knnlm}. We ask how much of the gain of memories filled during training falls on text that overlaps the training data.
Replaying the training stream, we marked every validation position whose target ends a span of at least eight tokens that also occurs verbatim in the training tokens the model saw: 4.6\% of the positions within 0.5B training tokens and 11\% within 2B.
Table~\ref{tab:recall} splits each gain between these positions, ``seen text'', and the rest, ``new text''.

In the models of Table~\ref{tab:recall}, on seen text the tally memory cuts perplexity by 20--40\% (69\% with 67M buckets) and the long tables by 58--67\%; on new text the tally gains 0.7--4\% and the long tables nothing.
In these models, between 44\% and 76\% of the tally's gain falls on these few positions, and 98\% or more of the long tables'; on GLEAN-64, 78\% of what the two memories gain together falls on seen text (Table~\ref{tab:tallyoverlap}).
Over all 17 models with both memories that we measured (Table~\ref{tab:bothshares}), 68--99\% of what the two memories gain together falls on seen text, and they cut perplexity by 39--84\% on seen text and by at most 4.4\% on new text; in the 15 models where the two parts were measured separately, 44--80\% of the tally's gain and 70\% or more of the long tables' fall on seen text.
For GLEAN-256-T at 2B (seed 0), the 99\% combines the gains of three measured steps that lead from the model without memories to the model with both, a combination we chose after seeing the results; the two steps we had registered do not connect these two models, and combining them gives 95\%.

More experts do the opposite: 79--86\% of their gain falls on new text, where they gain more than the tally does on the same model (2.7\% against 0.7\% at 2B tokens).
At 2B tokens GLEAN-128 with the tally memory and GLEAN-256 reach the same loss by these two different routes.

At 0.5B tokens, a 6-layer Transformer with both memories ends 0.8--1.1\% below the 12-layer Transformer without them (three seeds), and a 6-layer GLEAN-64 with them ends level with the 12-layer GLEAN-64 (four seeds).
On seen text the shallow models with memories have about three quarters lower perplexity (seed 0), and on new text 5.5--6.1\% higher in all seven runs of the two families.
So the memories can replace six layers on seen text, but not on new text; a product-key memory let 12 layers beat 24 \citep{lample2019pkm}, and our split shows where such a replacement holds.

\paragraph{Tables in pretrained models.}
Mixed with fitted weights into pretrained Gemma~3 models of 1B, 4B, 12B and 27B parameters~\citep{gemmateam2025gemma3}, the same tables built from 2.0B tokens lowered perplexity on text seen verbatim in those tokens by 26--37\% and changed it on new text by at most 0.13\%: in these Gemma models, all of the memories' gain is recall.
Over the Gemma~3 sizes we measured, the gain on seen text fell with model size: 37\%, 31\%, 27\% and 26\% for 1B, 4B, 12B and 27B.
This agrees with the finding that larger models memorize more of their training data~\citep{carlini2022quantifying,tirumala2022memorization}.
The gain persists in a second family.
Tables built the same way from 2.0B tokens of the same corpus, in Ministral~3's tokenization, lowered seen-text perplexity by 28\%, 26\% and 25\% for its 3B, 8B and 14B base models~\citep{liu2026ministral}, again falling from each measured size to the next.
New-text perplexity changed by at most 0.05\%, and at least 99\% of the drop in log-loss falls on seen text.
The gain also holds in a third family, which includes a sparse mixture of experts five times the size of Gemma~3 27B.
This model, Mixtral~8x22B, has the Mixtral architecture~\citep{jiang2024mixtral} and 141B parameters, 39B of them active per token, as counted from its released configuration; it shares its tokenization with Mistral~7B~\citep{jiang2023mistral}.
With tables built the same way from 2.0B tokens of the same corpus in this tokenization, perplexity on seen text fell by 25\% for Mistral~7B and by 21\% for Mixtral~8x22B.
On new text, perplexity rose by 0.085\% for Mistral~7B and fell by 0.001\% for Mixtral~8x22B, and at least 99\% of the drop in log-loss falls on seen text.
The gain on seen text was smaller in Mixtral~8x22B than in Mistral~7B, but the two models differ in architecture as well as in size.
The gain also holds for a third maker's hybrid. In NVIDIA's Nemotron~3.5 Lightning 30B-A3B base model~\citep{nvidia2026nemotron35}, whose 52 layers are 23 Mamba-2, 23 mixture-of-experts and 6 attention layers, tables built the same way from 2.0B tokens of the same corpus in its tokenization lowered seen-text perplexity by 24\% and changed new-text perplexity by $-0.05$\%.
Tables of shuffled or random successors gained nothing in any of the ten models: they changed perplexity on all targets by at most 0.002\%.
Unlike in the rest of this paper, the network does not read the tables here: the longest context with stored successors gives a distribution over the next token, and one fixed weight per context length, fitted on 200K calibration targets, mixes it with the network's, as nearest-neighbour and unbounded n-gram models are combined with trained networks \citep{khandelwal2020knnlm,liu2024infinigram}. An independent evaluation of exact suffix retrieval inside a frozen pretrained model found it inert on ordinary prose and useful on long verbatim repeats beyond the attention window \citep{thorballer2026rosaeval}.
The fitted weights were below 0.006 for the counts of contexts of one, two, three and five tokens in all ten models, 0.04--0.13 for the table of 7-token contexts, and 0.73--0.91 and 0.92--0.98 for those of 15 and 31 tokens: the pretrained models took almost nothing from the counts of short contexts and gained from recall of long ones.
The text comes from FineWeb-Edu~\citep{penedo2024fineweb}, which Gemma, Ministral, Mistral, Mixtral and Nemotron may have seen in pretraining, so ``new'' means new to the tables.

How much the memories are worth therefore depends on how much the evaluation text repeats the training text.
Within 2B training tokens, ours repeats it at one target in nine; on text that repeats it less, the memories would gain less, and on text that repeats it more, such as code or boilerplate, they recall it cheaply.

The same question applies to GLEAN without memories, since more storage can also recall more.
Against all 2.65B tokens of our training data, 12\% of the validation targets end a span of eight tokens that occurs there, and 9\% a span of 13 tokens, the usual test for contamination~\citep{brown2020gpt3}.
On the remaining 91\% of the targets, GLEAN's lead over the Transformer (Section~\ref{sec:storage}) hardly changes: 13\% instead of 14\% for GLEAN-64 at 0.5B tokens (three seeds), and 21\% instead of 22\% for GLEAN-256 at 2B.
Only 12--13\% of its gain comes from the 9\% of targets that the training data contains, little more than their share.
The same holds for every change to the Transformer that we tested without memories, from lanes to spelling to doubling the depth (8--13\% of the gain, Appendix~\ref{sec:clean}).

\section{Spelling and in-context matching in detail}
\label{sec:spell}

\begin{table}[t]
\caption{Spelling embeddings gain 1--2\% on every model and seed without the memories and 0.7--1.2\% with them; their control gains less than half as much. Perplexity change from spelling embeddings, and from the control in which every token gets another token's features, against the same model without them. Both memories: the tally memory and the long tables with 1.07B buckets. Losses are in Appendix~\ref{sec:spell}.}
\label{tab:spelling}
\centering
\small
\setlength{\tabcolsep}{2.8pt}
\begin{tabular}{llrr}
\toprule
model & tokens & spelling & control \\
\midrule
Transformer, seeds 0, 1 and 2 & 0.5B & $-1.8\%$, $-2.1\%$, $-1.9\%$ & $-0.6\%$, $-0.9\%$, $-0.8\%$ \\
GLEAN-64, seeds 0 and 1 & 0.5B & $-1.7\%$, $-1.0\%$ & $-0.5\%$, $+0.3\%$ \\
GLEAN-64-T + long tables, seeds 0 and 1 & 0.5B & $-1.1\%$, $-1.2\%$ & $-0.1\%$, $+0.1\%$ \\
Transformer & 2B & $-1.4\%$ & \\
Transformer + both memories, seeds 0, 1 and 2 & 2B & $-0.7\%$, $-0.8\%$, $-0.8\%$ & --, $-0.1\%$, -- \\
GLEAN-128-T + both memories & 2B & $-0.7\%$ & \\
GLEAN-256-T + both memories, seeds 0 and 1 & 2B & $-1.2\%$, $-0.7\%$ & \\
\bottomrule
\end{tabular}
\end{table}

To the network, `` Paris'' with a leading space and ``Paris'' without are unrelated token ids, and a rare token ending in ``ing'' learns nothing from the common ones.

Spelling Bee embeddings add each token's spelling to its embedding and help language models of 40M to 800M parameters \citep{rabe2026spellingbee}.
Our spelling embeddings add to every token's embedding the mean of learned rows, one row for each byte feature that the token shares with other tokens: its lowercased form, case pattern, leading space, length, and first one to three and last one to four bytes (22{,}532 rows, about ten per token).
The rows start at zero and are used wherever the embedding is: at the input, in the tied output layer and in the memories' reads.
Because the two forms of ``Paris'' share most of their features, a plain gradient step through one of them moves the rows they share by one vector and so moves the other almost as far; in general, adding the same vector to every row of a set moves each token by the fraction of its features in that set (proved in Lean; the runs use AdamW, \citealp{loshchilov2019adamw}).
The control gives every token the features of another, randomly chosen token: the same rows and the same sharing, but no spelling.

Spelling embeddings lowered the Transformer's perplexity by 1.8\%, 2.1\% and 1.9\% on three seeds (95\% interval of the mean 1.6--2.3\%) and GLEAN-64's by 1.7\% and 1.0\% on two (Table~\ref{tab:spelling}); against the average of several runs that start as GLEAN-64, which smooths the scatter of single parent runs, the gain is 1.3\% and 1.4\%.
The control gained at most 0.9\%.

Character features learned from the bytes gained nearly as much, but their gain does not depend on the spelling.
A small convolutional network over each token's bytes, added to the embedding like the spelling rows, lowered the Transformer's perplexity by 1.4--1.9\% on three seeds, and so did the same network given another token's bytes (1.5\%): its gain is extra embedding capacity.
For the hand-picked features, the same kind of control gains only a third of what the features gain (0.6\% against 1.8\% on the same seed).

The gain grows with the rarity of the target, on GLEAN-64 from 0.6\% on the 100 most frequent tokens to 4\% on tokens ranked beyond 10{,}000.
The spelling gain was about as large at 2B tokens (1.4\% on the Transformer). The spelling embeddings cost 1--2\% of the throughput.

The spelling gain is also one that the memories leave: on GLEAN-64-T with the long tables, spelling gained 1.1\% and 1.2\% on two seeds, 97\% of it on new text (Table~\ref{tab:recall}), and it lowered the perplexity of the best model at 2B tokens by another 1.2\%. On a third seed of GLEAN-64-T with the long tables, run later, spelling gained 1.2\%.
The rows have to act at both ends of the tied embedding: at the input alone they gained 0.8\%, which one seed does not resolve, and in the output layer alone nothing.

Every gain of phases 5 and 6 of the search (Supplement~\ref{sec:search}) above 0.01 nats came from storing the training stream.
In phase 7 the agent turned to information that the network never receives at all: how a token is spelled.
To the network, `` Paris'' and ``Paris'' are unrelated ids, and a rare token ending in ``ing'' learns nothing from the common ones; it can only infer such relations from co-occurrence, slowly.
With \emph{spelling embeddings}, token $v$'s embedding, at the input, in the tied output layer and in the tally's reads, becomes
\begin{equation}
E'_v=E_v+\frac{1}{|F_v|}\sum_{g\in F_v}C_g,
\label{eq:spell}
\end{equation}
where $F_v$ holds the byte features that $v$ shares with at least one other token (its lowercased form without a leading space, its case pattern, whether it starts with a space, its length, and its first one to three and last one to four lowercased bytes; 22{,}532 features, ten or eleven for most tokens) and the table $C$ is zero at initialization.
A token without features keeps its embedding, tokens with the same features get the same correction, and adding $\delta$ to the rows of a set $S$ of features moves token $w$ by $\frac{|F_w\cap S|}{|F_w|}\delta$ (\texttt{spellVec\_shift}): what a gradient step writes into the rows that `` Paris'' shares with ``Paris'' moves both; the deployed module reproduces the Lean definitions to $7\times10^{-8}$ (Supplement~\ref{supp:lean}).
The control gives every token the feature list of a fixed random other token: the same table, sizes and sharing, no spelling.

On GLEAN-64 at 0.5B tokens the spelling embeddings lowered the validation loss from 3.1962 to 3.1786 ($-0.0176$; Table~\ref{tab:spell}) at 98\% of the throughput, and the control to 3.1915 ($-0.0047$): 0.013 of the gain is the spelling, more than the 0.001--0.010 we had predicted.
The gain grows with the rarity of the target: on the 2M validation tokens it is $-0.006$ on the 100 most frequent tokens and $-0.019$, $-0.025$ and $-0.041$ on ranks 100--1{,}000, 1{,}000--10{,}000 and beyond, against $-0.004$, $-0.007$, $-0.003$ and $-0.003$ for the control.
It was largest early ($-0.052$ after 250 steps, the control $-0.021$) and settled at about $-0.018$ ($-0.022$, $-0.019$, $-0.018$ and $-0.018$ after 1{,}250, 1{,}500, 1{,}750 and 1{,}907 steps).
Zeroing the table of the trained model costs 4.2 nats (the control 3.2): embeddings and spelling rows were trained together, so the lesion shows only that the model uses the rows (rule 3 of Section~\ref{sec:checklist}); the control shows what they gain.
On the Transformer the spelling embeddings gained as much (3.3248 against 3.3430, $-0.018$), against the $-0.001$ to $-0.012$ we had predicted, and again most on rare targets ($-0.006$ on the 100 most frequent tokens, $-0.049$ beyond rank 10{,}000); their permuted control gained 0.0060 (3.3370), 0.012 less than the spelling.
On two more seeds of the Transformer, run later (round 22a) together with the parent of seed 2, they lowered the loss from 3.3444 to 3.3234 ($-0.0210$) and from 3.3409 to 3.3216 ($-0.0193$), as predicted (at least 0.010 on both); over the three seeds the gain is 0.0195 nats, with a 95\% interval of 0.016--0.023 from the $t$-distribution with two degrees of freedom.
Their permuted control, run later on the same two seeds, gained 0.0086 and 0.0083 (3.3359 and 3.3326): over the three seeds the spelling embeddings lowered perplexity by 1.9\% and the control by 0.8\%, and the spelling beat the control by 0.012 nats (95\% interval 0.010--0.014).
On the second seed the spelling embeddings lowered the loss of GLEAN-64 from 3.1979 to 3.1881 ($-0.0098$).
The two parents are single draws (Section~\ref{sec:protocol}): the seed-0 parent lies 0.004 above the mean of the nine variants of rounds 15b--c and 16a--b listed there (3.1921), and the seed-1 parent 0.004 below the mean of their five seed-1 runs (3.2021); against these means the spelling embeddings gain 0.0136 and 0.0140 on the two seeds, and their permuted control, run on both seeds (3.1915 and 3.2007), 0.0007 and 0.0014.
At the input alone (the input lookup and the memories' reads, with the tied output layer keeping $E$) they gained 0.0076 (3.1886), and in the tied output layer alone nothing (3.1969, $+0.0007$): the two ends together gain more than the sum of either alone, which suggests that with tied embeddings the rows pay when they correct a token's input and output vector together; one run per end cannot say more.
They add to the memories, where the memories do not reach: on GLEAN-64-T with the long tables they lowered the loss from 3.1249 to 3.1136 ($-0.0113$, at 98\% of its throughput), more than the at most $0.008$ we had predicted, and on the second seed from 3.1285 to 3.1169 ($-0.0116$). On the 2M validation tokens 97\% of the gain (0.0112 of 0.0115 nats) falls on the 92\% of the positions without an overlap of eight tokens with the training data, where the long tables gain nothing (Section~\ref{sec:long}). On the spans of 32 tokens or more that the memories recall, the spelling gains 0.006 nats per position.
As without the memories, the gain grows with the rarity of the target ($-0.002$ on the 100 most frequent tokens, $-0.013$, $-0.017$ and $-0.033$ on ranks 100--1{,}000, 1{,}000--10{,}000 and beyond). On GLEAN-64-T with the long tables the permuted control, run later on both seeds with newer code, ended at 3.1242 and 3.1298 ($-0.0007$ and $+0.0013$), and the seed-0 spelling model rerun with that code ended 0.0009 below its first run.
At 2B tokens they lowered the Transformer's loss from 3.0991 to 3.0852 ($-0.0139$, at 99\% of its throughput), about as much as at 0.5B tokens. Two more seeds of the Transformer with spelling embeddings, run on another node, reached 3.0872 and 3.0825.
On the Transformer with both memories at 2B tokens they gained 0.0074 (2.8934 against 2.9008, at 98\% of its throughput), about half of what they gained on the Transformer alone. On a second seed they gained 0.0080 (2.8925 against 2.9005), and their permuted control 0.0007 (2.8998); on a third seed they gained 0.0085 (2.8922 against 2.9006).
Character features learned from the bytes (round 22b) are no substitute. We tested a convolution over each token's framed bytes: byte embeddings of 64 dimensions, 256 filters of width three, a ReLU, the maximum over the windows and a projection that is zero at initialization, added to the embedding at the input and in the tied output layer. It lowered the Transformer's loss by 0.0150, 0.0196 and 0.0144 on three seeds (3.3280, 3.3249 and 3.3265), but with every token given the bytes of a fixed random other token it lowered the loss by as much, 0.0153 (3.3277): their gain is the capacity of the extra embedding parameters, not the spelling.
By feature family, on GLEAN-64, the first and last bytes alone gained 0.0155 (3.1807), nearly all of the 0.0176 of every family together, the lowercased forms alone 0.0126 (3.1835), and the leading space, case pattern and length alone, 16 rows, 0.0043 (3.1919), as much as the permuted control: the families overlap, and the affixes carry most of the gain. Against the mean of the nine variants of Section~\ref{sec:protocol} (3.1921) they gain 0.0115, 0.0086 and 0.0002.
On GLEAN-256-T with the long tables at four times the buckets, the model with the lowest loss of the search, they lowered the loss at 2B tokens from 2.7223 to 2.7105 ($-0.0119$, at 99\% of its throughput) and, on a second seed, from 2.7223 to 2.7151 ($-0.0072$; mean $-0.0095$), the new lowest loss, within the $-0.001$ to $-0.015$ we had predicted, and a little more than on the Transformer with both memories (0.0074--0.0085 on three seeds), a difference that two seeds do not resolve.
On GLEAN-128-T with the 67M-bucket tally and the long tables at four times the buckets they lowered the loss at 2B tokens from 2.7350 to 2.7277 ($-0.0073$, at 99\% of its throughput), within the $-0.001$ to $-0.015$ we had predicted, as much as on the Transformer with both memories.

\paragraph{In-context matching.}
For contexts of 3, 7 and 15 tokens, the \emph{in-context match model} reads the token that followed the most recent earlier occurrence of the context in the same window, as $[\chi E_y,\chi]$ through a gate like the tally's, with the hit flag $\chi=1$ if an earlier position of the window has the same context key and $\chi=0$ otherwise.
The match lies in the past, is the most recent one and depends on the tokens so far only (\texttt{lastSame\_max}, \texttt{matchSucc\_causal}), and the deployed search, one stable sort of the window's context keys, reproduces the Lean definition exactly on its test cases.
It has no tables and no state: the window is the memory, as the history is for the match model of context-mixing compressors, and attention can learn the same lookup, as induction heads do~\citep{olsson2022induction}. The mechanism is not new: ROSA feeds a network the token that followed the longest earlier occurrence of the current suffix \citep{blinkdl2025rosa,zheng2026rosatuning}, hard-wired n-gram heads attend to the tokens that followed earlier occurrences of the current n-gram \citep{akyurek2024icll}, In-gram writes a note for each n-gram into a hashed slot that its next occurrence reads \citep{aquinomichaels2026ingram}, and an agent in a concurrent public run added the same feature for the current bigram \citep{harris2026neonautoresearch}.
On GLEAN-64 it lowered the loss from 3.1962 to 3.1855 ($-0.011$) at 99\% of the throughput, against $-0.007$ for the unigram cache and $-0.0085$ for the dynamic-evaluation head of Supplement~\ref{sec:dyneval}, differences that one seed does not resolve; GLEAN's nine KDA layers keep a fixed-size state and its three attention layers have to learn the lookup.
On the Transformer, whose twelve attention layers learn it, the match model gained 0.003 (3.3398 against 3.3430).
The gain on GLEAN-64 lies mostly outside the matches.
On the 2M validation tokens, the 6.2\% of the positions with a match contribute 0.001 of the 0.010 (where the matched successor is the target, the loss falls by 0.024, 0.072 and 0.138 nats for contexts of 3, 7 and 15 tokens), and the 93.8\% without one the rest, 0.0099 nats per position; zeroing the read of the trained model gives back only part of it.
The network that trained with exact matches in its input stays ahead even without them, by less than one seed resolves; one run cannot tell whether it no longer had to spend capacity on finding them, or whether the gain comes from the read's parameters or a lucky draw, and the controls below show that it is mostly the latter.
On a second seed the match model gained only 0.0026 (3.1953 against 3.1979), and on the first its two controls gained nearly as much as it did: with a pseudo-random earlier token of the window in place of the matched successor 0.0077 (3.1885), with the hit flags alone 0.0079 (3.1882).
Against the means of the variants that are exact at initialization (Section~\ref{sec:protocol}) the match model gains 0.0066 and 0.0068 on the two seeds and its controls 0.0037 and 0.0039: half of its small gain needs no matched successor, and the successor itself, a lookup that attention mostly learns, is worth about 0.003 nats on seed 0, a difference that one seed does not resolve.
We had predicted that both controls would end at least 0.004 above the match model; they ended 0.003 above it.
On GLEAN-64-T with the long tables, which recall spans of 7 to 31 tokens seen in training, the match model lost 0.0035 (3.1283 against 3.1249), more than the at most $+0.002$ we had predicted.

\begin{table}[t]
\caption{Spelling embeddings and the in-context match model at 0.5B tokens (w5 protocol, seed 0 unless noted) and at 2B tokens: validation loss of the parent and of the model with the change, their difference and the throughput (thousands of tokens per second; parents: GLEAN-64 54.4, GLEAN-64-T with the long tables 51.1; the Transformer between 124 and 171 at 0.5B tokens, depending on the load of the shared node, which also explains the spread of the runs with character features, and 175.5 at 2B). Memories at 2B tokens: the tally memory with 67M buckets per context length (33.6M on GLEAN-256-T) and the long tables with 1.07B.}
\label{tab:spell}
\centering
\small\setlength{\tabcolsep}{4.6pt}
\begin{tabular}{llrrrr}
\toprule
parent & change & parent & with it & $\Delta$ & tok/s \\
\midrule
GLEAN-64 & spelling & 3.1962 & 3.1786 & $-0.0176$ & 53.5 \\
GLEAN-64, seed 1 & spelling & 3.1979 & 3.1881 & $-0.0098$ & 53.3 \\
GLEAN-64 & permuted (control) & 3.1962 & 3.1915 & $-0.0047$ & 53.1 \\
GLEAN-64, seed 1 & permuted (control) & 3.1979 & 3.2007 & $+0.0028$ & 53.1 \\
GLEAN-64 & spelling at the input only & 3.1962 & 3.1886 & $-0.0076$ & 53.4 \\
GLEAN-64 & spelling at the output only & 3.1962 & 3.1969 & $+0.0007$ & 52.7 \\
GLEAN-64 & first and last bytes only & 3.1962 & 3.1807 & $-0.0155$ & 53.9 \\
GLEAN-64 & lowercased forms only & 3.1962 & 3.1835 & $-0.0126$ & 54.4 \\
GLEAN-64 & space, case, length only & 3.1962 & 3.1919 & $-0.0043$ & 53.9 \\
GLEAN-64-T + long & spelling & 3.1249 & 3.1136 & $-0.0113$ & 50.2 \\
GLEAN-64-T + long, seed 1 & spelling & 3.1285 & 3.1169 & $-0.0116$ & 50.2 \\ GLEAN-64-T + long & permuted (control) & 3.1249 & 3.1242 & $-0.0007$ & 50.2 \\ GLEAN-64-T + long, seed 1 & permuted (control) & 3.1285 & 3.1298 & $+0.0013$ & 49.9 \\
Transformer & spelling & 3.3430 & 3.3248 & $-0.0181$ & 161.1 \\
Transformer, seed 1 & spelling & 3.3444 & 3.3234 & $-0.0210$ & 115.7 \\
Transformer, seed 2 & spelling & 3.3409 & 3.3216 & $-0.0193$ & 115.3 \\
Transformer & permuted (control) & 3.3430 & 3.3370 & $-0.0060$ & 162.0 \\
Transformer & character features & 3.3430 & 3.3280 & $-0.0150$ & 102.9 \\
Transformer, seed 1 & character features & 3.3444 & 3.3249 & $-0.0196$ & 101.2 \\
Transformer, seed 2 & character features & 3.3409 & 3.3265 & $-0.0144$ & 102.4 \\
Transformer & permuted bytes (control) & 3.3430 & 3.3277 & $-0.0153$ & 142.1 \\
Transformer, 2B tokens & spelling & 3.0991 & 3.0852 & $-0.0139$ & 174.5 \\
Transformer + memories, 2B & spelling & 2.9008 & 2.8934 & $-0.0074$ & 154.1 \\ Transformer + memories, 2B, seed 1 & spelling & 2.9005 & 2.8925 & $-0.0080$ & 153.6 \\ Transformer + memories, 2B, seed 1 & permuted (control) & 2.9005 & 2.8998 & $-0.0007$ & 152.2 \\ Transformer + memories, 2B, seed 2 & spelling & 2.9006 & 2.8922 & $-0.0085$ & 152.2 \\
GLEAN-128-T + memories, 2B & spelling & 2.7350 & 2.7277 & $-0.0073$ & 48.2 \\
GLEAN-256-T + memories, 2B & spelling & 2.7223 & 2.7105 & $-0.0119$ & 45.5 \\ GLEAN-256-T + memories, 2B, seed 1 & spelling & 2.7223 & 2.7151 & $-0.0072$ & 45.0 \\
\midrule
GLEAN-64 & in-context match & 3.1962 & 3.1855 & $-0.0107$ & 53.8 \\
GLEAN-64-T + long & in-context match & 3.1249 & 3.1283 & $+0.0035$ & 50.4 \\
Transformer & in-context match & 3.3430 & 3.3398 & $-0.0032$ & 164.2 \\
\bottomrule
\end{tabular}
\end{table}

\section{GLEAN in detail}
\label{sec:glean}

\begin{figure}[t]
\centering
\begin{tikzpicture}[font=\scriptsize,
  blk/.style={draw, rounded corners=1pt, minimum width=3.9cm, minimum height=4.4mm, align=center, inner sep=1pt},
  kda/.style={blk, fill=blue!10}, att/.style={blk, fill=orange!25}, ngm/.style={blk, fill=red!12}, io/.style={blk, fill=gray!12}]
\node[io] (emb) at (0,0) {token embedding, copied into 4 lanes};
\node[kda] (l0) at (0,0.62) {layer 0: KDA $\cdot$ dense SwiGLU};
\node[ngm] (ng) at (0,1.24) {n-gram table (hashed 2- and 3-grams)};
\node[kda] (l12) at (0,1.86) {layers 1--2: KDA $\cdot$ MoE};
\node[att] (l3) at (0,2.48) {layer 3: attention $\cdot$ MoE};
\node[kda] (l46) at (0,3.10) {layers 4--6: KDA $\cdot$ MoE};
\node[att] (l7) at (0,3.72) {layer 7: attention $\cdot$ MoE};
\node[kda] (l810) at (0,4.34) {layers 8--10: KDA $\cdot$ MoE};
\node[att] (l11) at (0,4.96) {layer 11: attention $\cdot$ MoE};
\node[io] (head) at (0,5.58) {gated read $\rightarrow$ tied LM head};
\foreach \x in {-2.35,-2.5,-2.65,-2.8} { \draw[gray!70, line width=0.6pt] (\x,-0.1) -- (\x,5.7); }
\node[gray, rotate=90, font=\scriptsize] at (-3.0,2.8) {four gated residual lanes};
\foreach \n in {l0,ng,l12,l3,l46,l7,l810,l11,head} { \draw[->, gray] (-2.35,0 |- \n.west) -- (\n.west); }
\node[draw, rounded corners=1pt, align=left, text width=6.3cm, inner sep=3pt, anchor=west] at (2.35,2.8) {%
\textbf{every sublayer} reads $x=\sum_j w_jG_j\odot\hat R_j$ from the lanes\\and writes $R_j\leftarrow R_j+s_j\,y$ (gates $G$, $s$ from all lanes)\\[3pt]
\textbf{KDA} (9 layers): gated delta rule, 6 heads of 128,\\channel-wise decay, short convolutions\\[3pt]
\textbf{attention} (3 layers): 12 heads of 64, no positional\\encoding, sigmoid output gate\\[3pt]
\textbf{MoE} (layers 1--11): shared SwiGLU (1{,}024 units) and the\\top 4 of $E$ SwiGLU experts (256 units) in a 384-dim latent;\\$E=64$ in GLEAN-64, $E=128$ in GLEAN-128, $E=256$ in GLEAN-256\\[3pt]
\textbf{n-gram table}: 8 hashed rows of 64 dimensions under a\\contextual gate; 65{,}521 or 262{,}139 rows per hash table};
\end{tikzpicture}
\caption{GLEAN. Twelve layers of width 768 read from and write to four gated residual lanes (left); nine KDA layers and three softmax-attention layers mix the tokens, a latent MoE is the feed-forward sublayer of layers 1--11, and a hashed n-gram table is a sublayer in front of layer 1.}
\label{fig:glean-detail}
\end{figure}
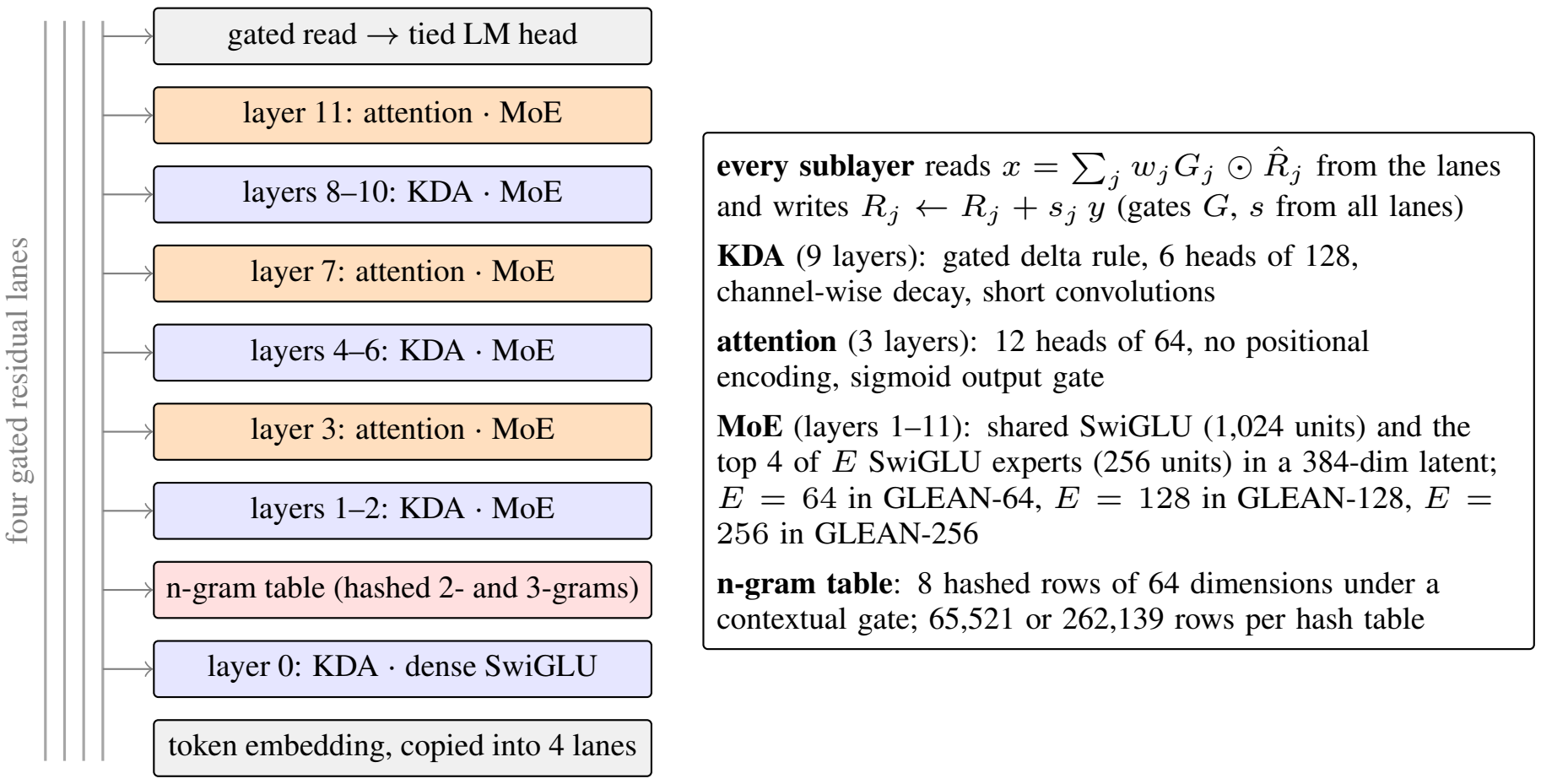

GLEAN is a 12-layer decoder with width $d=768$, the GPT-2 BPE vocabulary~\citep{radford2019gpt2} and tied input and output embeddings~\citep{press2017tying}.
Each layer has a token mixer and a feed-forward sublayer, the n-gram table adds one sublayer in front of layer 1, and every sublayer reads from and writes to four residual lanes (Figure~\ref{fig:glean-detail}).

\paragraph{Token mixers.}
Layers 3, 7 and 11 are softmax attention with 12 heads of 64, QK-norm~\citep{henry2020qknorm}, a sigmoid output gate~\citep{qiu2025gatedattn} and no positional encoding (NoPE;~\citealp{kazemnejad2023nope}); the other nine layers are KDA with 6 heads of $d_k=d_v=128$.
A KDA head keeps a state $S_t\in\mathbb R^{d_k\times d_v}$ and updates it by the gated delta rule
\begin{equation}
S_t=\big(I-\beta_tk_tk_t^\top\big)\,\mathrm{Diag}(\alpha_t)\,S_{t-1}+\beta_tk_tv_t^\top,\qquad o_t=S_t^\top q_t/\sqrt{d_k},
\label{eq:kda}
\end{equation}
with keys normalized to norm just below one ($k/\sqrt{\lVert k\rVert^2+10^{-6}}$), a write strength $\beta_t\in(0,1)$ and a channel-wise decay $\alpha_t\in(0,1)^{d_k}$ computed from the input by a low-rank projection and bounded below as in Kimi K3~\citep{kimik3}; $q$, $k$ and $v$ pass through short causal convolutions, and the output through a gated RMSNorm.
The KDA layers do the local mixing and carry the position information, and the softmax layers do most of the retrieval: in the dense hybrid, 18 of the 24 heads of attention layers 3 and 7 were induction heads and none attended to the previous token, and resetting the decay of the longest-memory KDA channels broke copying (Supplement~\ref{app:search}).

\paragraph{Gated residual (GR) lanes.}
Following Qwen3.8-Next, $n=4$ lanes $R_1,\dots,R_n$, all initialized to the token embedding, replace the residual stream.
Sublayer $i$ reads
\begin{equation}
x=\sum_{j=1}^{n} w_j\, G_j\odot\hat R_j,\qquad \hat R_j=\gamma_{ij}\odot\mathrm{RMSNorm}(R_j),\qquad G=\sigma\big(W_u\,\mathrm{SiLU}(W_d\,\mathrm{vec}(\hat R)/n)\big),
\label{eq:read}
\end{equation}
with $w_j=1/n$, and writes its output $y$ as $R_j\leftarrow R_j+s_j\,y$ with $s=2\sigma(W_w\,\mathrm{vec}(\hat R)/n)$; the final read before the LM head is a gated read as well.

\paragraph{Latent mixture of experts.}
Layers 1--11 replace the feed-forward network by the latent MoE of Kimi K3,
\begin{equation}
y=\mathrm{FFN}_{\mathrm{sh}}(x)+W_{\mathrm{up}}\,\mathrm{RMSNorm}\Big(\sum_{e\in S}p_e\,E_e(W_{\mathrm{down}}x)\Big),
\label{eq:moe}
\end{equation}
where $\mathrm{FFN}_{\mathrm{sh}}$ is a shared SwiGLU expert with 1{,}024 hidden units, $W_{\mathrm{down}}$ maps to a 384-dimensional latent, each routed expert $E_e$ is a SwiGLU with 256 hidden units, $S$ holds the top 4 of the $E$ experts by $\sigma(W_rx)+b$, and $p_e=\sigma(W_rx)_e/\sum_{e'\in S}\sigma(W_rx)_{e'}$.
The bias $b$ is not trained by gradients, as in auxiliary-loss-free balancing \citep{wang2024auxfree,deepseekv3}: quantile balancing, the version of Kimi K3 \citep{kimik3}, sets it once per step from that step's routing scores, to even out the number of tokens the experts receive. In training, each expert takes at most $\lceil 1.25\,mk/E\rceil$ of the $mk$ assignments of a micro-batch of $m$ tokens and drops the rest (1.9\% of the assignments of GLEAN-128 at 2B tokens); evaluation drops none.
GLEAN-64 has $E=64$ experts per layer, GLEAN-128 $E=128$ and GLEAN-256 $E=256$; all activate the same expert parameters per token, and only the router grows with $E$ (Table~\ref{tab:sizes}).
Layer 0 keeps a dense SwiGLU with 2{,}048 hidden units.

\paragraph{N-gram table.}
In front of layer 1, the bigram and the trigram that end at position $t$ are each hashed by 4 hash functions into tables of $B$ buckets, each a row of 64 dimensions ($B=65{,}521$ in GLEAN-64 and $262{,}139$ in GLEAN-128 and GLEAN-256); the 8 rows are concatenated into $m_t\in\mathbb R^{512}$, and the sublayer adds
\begin{equation}
\sigma\big(\langle\mathrm{RMSNorm}(h_t),\mathrm{RMSNorm}(W_km_t)\rangle/\sqrt d\big)\,W_vm_t
\label{eq:ngram}
\end{equation}
to the lanes, where $h_t$ is the sublayer's read.
The tables are only read, so GLEAN-128's 134M table parameters cost no matrix multiplications.

\paragraph{Sizes.}
Table~\ref{tab:sizes} compares the three sizes with the parent of the capacity phase and with the Transformer baseline.
Throughput is measured with unfused PyTorch implementations of the MoE dispatch and the lanes and fused kernels for attention (PyTorch's scaled dot-product attention) and for KDA~\citep{yang2024fla}, so it understates what fused kernels would give (Section~\ref{sec:limitations}).

\begin{table}[t]
\caption{GLEAN's three sizes, the parent of the capacity phase (KDA-GR-MoE: 32 experts, no n-gram table) and the Transformer baseline. Throughput (training tokens per second on one A100) and peak memory: the 2B-token runs with seed 0.}
\label{tab:sizes}
\centering
\small
\setlength{\tabcolsep}{3.5pt}
\begin{tabular}{lrrrrr}
\toprule
 & GLEAN-64 & GLEAN-128 & GLEAN-256 & KDA-GR-MoE & Transformer \\
\midrule
parameters (M) & 371 & 680 & 1{,}096 & 232 & 124 \\
active non-emb.\ parameters (M) & 104 & 105 & 106 & 103 & 85 \\
n-gram table parameters (M) & 34 & 134 & 134 & -- & -- \\
routed experts (top 4) & 64 & 128 & 256 & 32 & -- \\
throughput (K tokens/s) & 54.1 & 52.1 & 48.8 & 56.2 & 175.5 \\
peak memory (GB) & 39.1 & 45.2 & 53.6 & 35.9 & 17.5 \\
\bottomrule
\end{tabular}
\end{table}

GLEAN (gated residual lanes, latent experts, an attention--KDA hybrid and an n-gram table) is a 12-layer decoder of width 768 with GPT-2's vocabulary \citep{radford2019gpt2} (Figure~\ref{fig:glean}; details in Appendix~\ref{sec:glean}).
Nine of its layers mix the tokens with Kimi Delta Attention (KDA, \citealp{kimilinear}), a linear attention that keeps a fixed-size state per head, and three with softmax attention without position encoding \citep{kazemnejad2023nope}.
Four residual lanes \citep{qwen38next} replace the single residual stream: every sublayer reads the lanes through learned gates and adds its output to each lane with a learned gain.
In a side study, mixing the lanes between layers gained nothing over not mixing them, whereas one lane with the same gates gave only a quarter to a third of the gain of four (Supplement~\ref{sec:lanes}).
In every layer but the first, the feed-forward network is a mixture of experts \citep{shazeer2017outrageously,dai2024deepseekmoe,kimik3}: a shared expert plus the best 4 of $E$ small experts for each token, with $E=64$, 128 or 256 (GLEAN-64, -128 and -256).
The three sizes use about 105M non-embedding parameters per token; their totals grow from 371M to 1.1B.
In front of layer 1, the second layer, a hashed n-gram table \citep{cheng2026engram,qwen38next} adds learned rows for the last two and three tokens; it is a recent form of the n-gram embeddings of earlier Transformers \citep{roy2022ngrammer,huang2025overtokenized,yu2025scone}.
GLEAN with the tally memory is GLEAN-T; the long-context tables and the spelling embeddings of Section~\ref{sec:spelling} are added to it, and to the Transformer baseline (Supplement~\ref{app:search}), one at a time.

\section{Training and search protocol in detail}
\label{sec:protocol}

The memories came out of a broader search. Recent hybrid models add several new ways to store and to compute at once: linear attention, widened residual streams, mixtures of many small experts and hashed n-gram tables \citep{kimik3,qwen38next,cheng2026engram}.
Finding out which of these parts pay at a given budget, and why, takes many controlled runs.
We gave this question to an autonomous research agent with one node of eight A100 GPUs.
In about 400 finished training runs and 1{,}100 GPU-hours, not counting two side studies, one of them reported in Supplement~\ref{sec:lanes}, it screened about twenty published components, combined the best into a hybrid it called GLEAN, scaled its capacity, and then built and tested mechanisms of its own.
A human chose the two model reports whose components the search screened \citep{kimik3,qwen38next} and a blog post on reading and writing network weights \citep{sparkswsp}, and suggested mixtures of experts and gated delta attention as directions.
The human also asked for the Lean specifications and, late in the search, for a speedrun-style baseline, several seeds, comparisons per FLOP and per GPU-hour, and a contamination check; the agent planned, ran and scored the rounds.
The memories and the spelling embeddings are among the mechanisms it built; we report them first and the search second, and the appendix is the full record.

\paragraph{Training.}
All models are trained on FineWeb-Edu~\citep{penedo2024fineweb} with 262{,}144 tokens per step at sequence length 1024, bf16 autocast, warmup over 2\% of the steps (5\% for the 0.5B runs from round 15 on, below) and cosine decay to 10\%.
Muon~\citep{jordan2024muon} (Nesterov momentum 0.95, decoupled weight decay 0.1, one orthogonalization per projection) trains the hidden matrices and AdamW~\citep{loshchilov2019adamw} trains embeddings, routers, gates, norms, lane parameters and the n-gram tables, both at learning rate $4\times10^{-3}$, with the gradient norm clipped to 1.
This rate was shared by all models after the screen and not tuned per model.
In a later check at 0.1B tokens with one seed per rate, the Transformer, the speedrun-style Transformer and GLEAN-64 all did best at $8\times10^{-3}$ among the rates from $10^{-3}$ to $8\times10^{-3}$, and $4\times10^{-3}$ was 0.024--0.029 nats worse for each. In a registered extension to $1.6\times10^{-2}$, GLEAN-64 was 0.018 nats worse than at $8\times10^{-3}$, and both Transformers ended within 0.003 nats of their losses there. Counting a higher rate as better only if it gained at least 0.002 nats, as registered, GLEAN-64 and the Transformer both did best at $8\times10^{-3}$, where GLEAN-64's lead was $-0.131$ nats ($-0.129$ at $4\times10^{-3}$). The runs at $1.6\times10^{-2}$ used another node; shifting their losses by three times the largest difference we measured between nodes (0.015 nats) keeps the lead between $-0.131$ and $-0.114$.
A run of 0.5B tokens has 1{,}907 steps and one of 2B tokens 7{,}629; each run uses one A100 GPU, except the 1.3B runs of the check at larger sizes, which use four.
Muon's bf16 orthogonalization occasionally fails on small expert blocks; such blocks are recomputed by an exact SVD (119 times in the 1.0M steps of the 430 finished runs of rounds 1 to 25 that record it, 0.12 times per 1{,}000 steps); our companion paper studies this failure~\citep{wang2026muonsilent}.

\paragraph{Pairing and noise.}
All runs share one data order.
New parameters are created on a separate random stream, so a model with a new mechanism starts with every weight of its parent and, where the mechanism is exact at initialization, with the parent's function; we report the difference $\Delta$ in final validation loss (on the first 10.5M tokens of a validation shard that is never trained on) to the parent with the same seed, and per-step differences of the training loss.
The same validation tokens guided every choice of the search, so the search had no separate test set; after the search we re-scored the main comparisons on two sets of fresh text (Appendix~\ref{app:fresh}).
Capacity changes (more experts, lanes or n-gram table rows) share the seed and the data order with their parent but draw more random numbers, so their other initial weights differ as well; for n-gram tables of a different size we later made the table draw the random numbers of the default table, which pairs them fully.
Two seeds of KDA-GR-MoE differ by 0.0049 in final validation loss (a third ended 0.0022 above the first, 3.2576) and two of GLEAN-64 by 0.0109 (3.2031 and 3.2140), and three seeds of the dense KDA hybrid have a standard deviation of 0.0049; a rerun of the Qwen recipe at 2B tokens with a later code version moved by 0.0007.
Paired same-seed differences are far less noisy over training (Figure~\ref{fig:paired}), but runs are not bit-reproducible.
With a 38-step warmup, the 0.5B runs almost always show a gradient spike (above norm 4 in 177 of 183 runs, median 6.7) at steps 11--29, in 173 of them while the loss passes 7.0--8.3; logging the gradient norm of every parameter group located the spikes in the output projections of the deep mixers (KDA layers 6 and 8--10, attention layers 7 and 11).
One such spike cost GLEAN-64 0.009 against a rerun with the same seed, code and data, whereas two reruns without a large spike agreed within 0.0015, so we treat a single-seed final difference below 0.01 as unconfirmed.
From round 15 on, the 0.5B runs warm up over 5\% of the steps; these runs are marked w5 and compared only with each other, and the 2B runs keep the 2\% warmup (152 steps).
Under w5, a rerun of GLEAN-64 with the same seed, code and data moved by 0.0016 (3.1962 and 3.1946), two seeds differ by 0.0018, and in the six runs of round 15a (GLEAN-64, GLEAN-64 with the four-times table, GLEAN-128) the largest gradient norm after step 10 was 2.9--3.8 in five and 5.1 in one; later w5 runs of the KDA hybrids that finished reached norms of up to 11.2, and five that did not finish reached 106 to $2\times10^{13}$ (they diverged early and were stopped).
A variant whose new parameters start at zero is, at initialization, a rerun of its parent, so the spread of such variants shows how noisy a single run is.
The nine such variants of the seed-0 GLEAN-64 parent in rounds 15b--c and 16a--b (head gates, pair memories and n-gram owner tags) ended between 3.1867 and 3.1954 (mean 3.1921, standard deviation 0.0028), all below the parent (3.1962), and their five seed-1 runs ended between 3.2000 and 3.2039, all above it (3.1979); the other such variants of rounds 15 and 16 fall on the same sides, except the plain second n-gram table, which gained on both seeds (Supplement~\ref{sec:msn}).
The parent's run is one draw from that spread, so a difference of 0.005 to it on one seed is not evidence; we ask for the same sign on two seeds.

\paragraph{Protocol.}
Before every round, the agent posted quantitative predictions to the project's issue tracker and scored them afterwards (Appendix~\ref{app:predictions}); from the round of the tally memory on, a Lean file states every prediction as conditions on the recorded losses and computes its verdict, except for two of round 20 that were scored by hand and checked in Lean afterwards.
A human chose the two model reports whose components the search screened (Kimi K3 and Qwen3.8-Next; \citealp{kimik3,qwen38next}) and a blog post on reading and writing network weights \citep{sparkswsp}, suggested the MoE and gated-delta directions, and asked for Lean specifications of the whole model and, late in the search, for a speedrun-style baseline, several seeds, comparisons per FLOP and per GPU-hour and a contamination check; the agent designed, ran and scored the rounds.
We checked novelty against GitHub code, repositories and issues, local copies of 18 curated paper lists and, after the search, keyword searches of arXiv abstracts; we read full texts only to check cited claims, not to search, so ``no prior work found'' is the strongest claim we make.
The Lean~4 statements (Appendix~\ref{app:lean}) use only the standard axioms (\texttt{propext}, \texttt{Classical.choice}, \texttt{Quot.sound}) and no \texttt{sorry}.
The statements about the mechanisms were mostly written with the code of their mechanism, before its results, and are about the function the mechanism computes in real arithmetic; those about hashing capacity, the boundedness of the delta rule, sign updates and the advantage of counting over gradient steps were written after the results they explain, and the modules whose names begin with \texttt{Cert.P1} (3{,}460 theorems, 3{,}281 of them in the modules that check the paper's numbers) were written after the text, during an audit of its statements.
For the tally memory, for the layers of GLEAN-T and for the whole model, the link to the code is tested: the theorems are proved about executable Lean specifications, which generate small test cases that the deployed PyTorch modules reproduce (Appendix~\ref{app:lean} and Supplement~\ref{supp:lean}).

\paragraph{Reproduction.}
The code (model, components, mechanisms, training, analyses), the specification of every round, per-run configurations, metrics and summaries, the issue-tracker predictions and the figure scripts will be released with the paper.
Each round is one command, e.g.\ \texttt{python -m archsearch.run\_batch -{}-spec search/r10q\_rcr\_ctl.json -{}-out results/r10q}.
The search ran on one node with eight A100 80GB GPUs. Some later runs used a second node of the same kind. Some used a third node, with eight A100 40GB GPUs: the third seed of the speedrun-style Transformer at 2B tokens (Section~\ref{sec:storage}), the second and third seeds of the Transformer with spelling embeddings at 2B tokens (Appendix~\ref{sec:spell}), the main runs and learning-rate sweeps of the Transformers in the check at larger sizes (Section~\ref{sec:limits}), the runs at $1.6\times10^{-2}$ of the learning-rate check and, for Ministral~3, the building of the tables and the scoring of the 3B and 8B models (Section~\ref{sec:recall}). In the check at larger sizes, the analysis script first labelled the result rows copied to the first node from the other two, for the decision on the 2B-token stage, as runs of the first node, so its first printout left out the rule for comparisons across nodes. We corrected the labels before stating any result; no rule, threshold or value changed. All runs used PyTorch 2.10~\citep{paszke2019pytorch,ansel2024pytorch2}; our training code also used flash-linear-attention~\citep{yang2024fla}, and the pretrained models of Section~\ref{sec:recall} ran in the Hugging Face Transformers library~\citep{wolf2020transformers}.
The pretrained Gemma~3 models of Section~\ref{sec:recall} are used under the Gemma Terms of Use (\nolinkurl{ai.google.dev/gemma/terms}) and the Ministral~3 base models, Mistral-7B-v0.1 and Mixtral-8x22B-v0.1 under the Apache License 2.0, and NVIDIA's Nemotron~3.5 Lightning 30B-A3B base model under the OpenMDW License 1.1.
The 489 training runs of rounds 1 to 25 that finished took 1{,}191 GPU-hours, including two side studies, of the optimizer (31 runs, 41 GPU-hours), reported elsewhere, and of the residual lanes (60 runs, 92 GPU-hours), whose main comparison Supplement~\ref{sec:lanes} reports.
The Lean~4 formalization~\citep{moura2021lean4} is in \texttt{lean/} (Lean 4.35, Mathlib~\citep{mathlib2020}) and builds with \texttt{lake build}.

\paragraph{How we tested.}
All comparisons use the same training data in the same order. A model with a new mechanism starts with all the weights of the model without it and the new part switched off, so that both start as the same function, as in function-preserving network transformations \citep{chen2016net2net}; models of different capacity share the seed but not their initial weights.
The standard deviation of perplexity over seeds is 0.1--0.4\% for the main models at 0.5B tokens and under 0.6\% at 2B (two seeds each of the Transformer, its speedrun-style variant, the Transformer with the tally memory, GLEAN-64, GLEAN-128, GLEAN-256, GLEAN-64-T, GLEAN-128-T, GLEAN-256-T and GLEAN-256-T with both memories (with and without spelling embeddings), and three each of the Transformer with both memories (with and without spelling embeddings) and of the Transformer with spelling embeddings; under 0.5\% with third seeds of GLEAN-64 and GLEAN-256, run later). Single runs can scatter more: two seeds of GLEAN-64 differ by 1.1\% in the earlier rounds and by 0.8\% at 2B tokens (the largest difference between two registered seeds at 2B; its second seed and a third, run later, differ by 0.9\%), and one run lost 0.9\% to an early gradient spike. We therefore treat single-seed differences below about 0.8\% as unresolved. The main comparisons at 0.5B tokens have two to four seeds; at 2B tokens 15 of the 26 models in Table~\ref{tab:finals} have two or three runs.
Every memory has a control with the same tables and parameters that stores useless information.

We report the loss on 10.5M held-out validation tokens, the same tokens that guided every choice of the search; there is no separate test set, but after the search we re-scored the main comparisons on two sets of fresh text, where all of them kept their sign (Appendix~\ref{app:fresh}).
Before every round of the search the agent posted what it expected, in numbers, on the project's issue tracker: of the 353 predictions of rounds 1 to 20 that could be scored, 204 held, 24 held in part and 125 failed. It often underestimated what more storage and the memories would gain; its misses on its own mechanisms went both ways (Appendix~\ref{app:predictions}).

Finally, machine-learning systems and neural networks have been written and proved correct in the Lean proof assistant before \citep{selsam2017certigrad,torchlean}; we write every layer of GLEAN and its memories, and the whole model, once as an executable Lean specification~\citep{moura2021lean4}. From that text we prove the properties we rely on, such as that a model with a new part starts as the model without it, and generate small test cases that the training code reproduces: the whole model with a plain recurrence in place of the fused kernels, and each fused GPU layer on its own. The proofs are about exact arithmetic, and the tests do not cover the trained models or the backward pass. We wrote the specifications of the mechanisms built last, among them the long-context tables and the spelling embeddings, before their runs ended, and the others after their runs (Supplement~\ref{supp:lean}).

\section{Results in detail}
\label{sec:results}

\subsection{Two billion tokens}
\label{sec:finals}

\begin{table}[t]
\caption{GLEAN against the Transformer, per training token. Read down the columns: the lead grows with capacity (GLEAN-64 to GLEAN-256) and with training, and the memories of Section~\ref{sec:counting} add to it. Perplexity change against a standard Transformer trained on the same data; at 0.5B tokens the mean over seeds (Transformer and its speedrun-style variant 3, GLEAN-64 and GLEAN-128 4, GLEAN-256 and Transformer + tally 2, other rows one run), at 2B tokens the mean over seeds (three for the Transformer + tally + long tables, with and without spelling; two for the Transformer, the Transformer + tally, the speedrun-style Transformer, GLEAN-64, GLEAN-256, GLEAN-256-T and GLEAN-256-T + long tables, with and without spelling; other rows one run); blank: no comparable run. Parameters: total, and non-embedding parameters used per token; the memories' tables are buffers, not parameters, and are larger at 2B tokens (tally memory 33.6M buckets per context length, 67M on the Transformer with long tables; long tables 1.07B). Per GPU-hour the picture differs (Table~\ref{tab:cost}); losses are in Appendix~\ref{sec:finals}.}
\label{tab:main}
\centering
\small
\begin{tabular}{lrrr}
\toprule
 & parameters (M) & \multicolumn{2}{c}{perplexity change} \\
model & total / per token & 0.5B tokens & 2B tokens \\
\midrule
Transformer & 124 / 85 & 0 & 0 \\
Transformer, speedrun-style (ReLU$^2$, logit soft-cap) & 124 / 85 & $-2.5\%$ & $-2.7\%$ \\
Qwen3.8-Next-style recipe & 265 / 102 & & $-13.0\%$ \\
GLEAN-64 & 371 / 104 & $-13.6\%$ & $-16.5\%$ \\
GLEAN-128 & 680 / 105 & $-16.4\%$ & $-20.0\%$ \\
GLEAN-256 & 1{,}096 / 106 & $-17.5\%$ & $-22.2\%$ \\
\midrule
Transformer + tally memory & 128 / 90 & $-5.3\%$ & $-7.1\%$ \\
\quad + long tables & 132 / 93 & $-8.9\%$ & $-18.0\%$ \\
\quad\quad + spelling & 149 / 93 & & $-18.7\%$ \\
GLEAN-256 + tally memory (GLEAN-256-T) & 1{,}101 / 111 & $-20.2\%$ & $-24.3\%$ \\
\quad + long tables & 1{,}105 / 114 & & $-31.4\%$ \\
\quad\quad + spelling & 1{,}122 / 114 & & $-32.1\%$ \\
\bottomrule
\end{tabular}
\end{table}

The search ran in rounds of a few runs each, every round planned from the results and the scored predictions of the one before (Supplement~\ref{sec:search}).
It first screened published components one at a time on the Transformer at 0.5B tokens.
A mixture of experts, gated residual lanes and the linear-attention hybrids each lowered perplexity by 3--5\%, and together they gave 10\%. A related replicated factorial study by one of us also found a mixture of experts, Muon~\citep{jordan2024muon} and a Gated DeltaNet hybrid to give the largest gains among five such ingredients, with gains that mostly combine \citep{sengupta2026ingredients}.

Then it added capacity, and the gains kept coming: twice the experts lowered perplexity by 3\%, an n-gram table by 2.5\%, and both together (GLEAN-64) by 4--5\%; twice the experts again with four times the table rows (GLEAN-128) gave another 3\%, and twice the experts once more (GLEAN-256) another 0.9--1.5\% on two seeds. A third seed of GLEAN-256, run later, gained 1.1\%.
Removed one at a time from GLEAN-128, the experts cost 7\% of perplexity, the lanes 4\%, the n-gram table 3\% and KDA 2\% (Supplement~\ref{sec:ablations}).

Per training token, GLEAN-64, -128 and -256 have 14\%, 16\% and 18\% lower perplexity than the Transformer after 0.5B tokens, and 16\%, 20\% and 22\% after 2B (Table~\ref{tab:main}). A power law through the Transformer's own losses at 0.5B and 2B tokens, extrapolated far beyond them, says that it would need about five and eight times its 2B tokens to match GLEAN-64 and GLEAN-128 (4--7 and 6--17 times if the law's exponent is 0.2 or 0.4 instead of 0.3).
With two changes from training speedruns \citep{jordan2024moddednanogpt}, squared-ReLU feed-forward networks~\citep{so2021primer} and a logit soft-cap, our Transformer is 2.5\% better at 0.5B tokens (three seeds); GLEAN-64, -128 and -256 are 11\%, 14\% and 15\% below this speedrun-style Transformer. At 2B tokens it is 2.7\% better on two seeds (2.8\% with a third seed, run on another node), and GLEAN-64, -128 and -256 are 14\%, 18\% and 20\% below it (two seeds each). GLEAN-64's lead, 14.1\% (14.29\% with a third seed run later, which decides nothing), falls short of the 14.3--16.0\% we had registered for it.
At 2B tokens the three are also 4\%, 8\% and 11\% better than our implementation of a Qwen3.8-Next-style recipe \citep{qwen38next} with about the same compute per token.
Most of that advantage is capacity, which the recipe can add as well: given GLEAN-128's experts and table rows, it ends 2\% above GLEAN-128.
The gain of every doubling of the experts grew during training. A second seed of GLEAN-128 at 2B tokens ended 0.1\% below the first.

More storage helps because most of the loss falls on tokens that have to be memorized; more experts at a fixed number of active parameters are known to raise memorization more than reasoning \citep{jelassi2024parrots}.
Tokens that occur about 3 to 300 times per million training tokens are 46\% of the targets but 61\% of the loss, and about two thirds of the gains of more experts and of the n-gram table fell on them (Appendix~\ref{sec:why}).
Experts and table rows are cheap storage: a token uses only 4 of the experts and 8 of the table rows, so GLEAN-256 holds three times GLEAN-64's parameters at the same compute per token.

Organizing the storage differently did not help: the agent fed the experts' routing decisions back into the network, gave every table bucket several rows chosen by the context, and told the network which rows its n-gram owns; none of this beat the same parameters spent on plain capacity (Section~\ref{sec:failed}).

\begin{table}[t]
\caption{Finals at 2B tokens. Rows marked ``2 seeds'' or ``3 seeds'' give the mean over seeds, and the other rows one run (seed 0); the single seeds, and the second seed of GLEAN-128, are given in the text (Section~\ref{sec:finals} and Appendix~\ref{sec:spell}). $\Delta$ relative to the mean of two baseline seeds (3.0995; the two seeds differ by 0.0008). Data multiple: baseline data needed for the same loss (effective data in the sense of \citealp{hernandez2021transfer}), from the power law $L(D)=E+BD^{-0.3}$ of Table~\ref{tab:compute} through the baseline's losses at 0.5B tokens (3.3430) and 2B tokens; in brackets: exponents 0.2 and 0.4 ($\infty$: below the asymptote $E$ of the fit with exponent 0.4). Params: total / active non-embedding (the tally memory's counts, 8.6\,GB with 33.6M buckets per context length and 17.2\,GB with 67M, and the long-context tables, 3.2\,GB with 268M buckets per context length and 12.9\,GB with 1.07B, are buffers, not parameters; their reads and the spelling rows are parameters). The Qwen and K3 recipes are reimplementations in our code base at our scale.}
\label{tab:finals}
\centering
\small\setlength{\tabcolsep}{4pt}
\begin{tabular}{lrrrc}
\toprule
model & params (M) & val loss & $\Delta$ & data multiple \\
\midrule
\textbf{GLEAN-256-T} + long tables, $4\times$, + spelling (2 seeds) & 1{,}122 / 114 & 2.7128 & $-0.387$ & 298 (34--$\infty$) \\
\textbf{GLEAN-256-T} + long tables, $4\times$ buckets (2 seeds) & 1{,}105 / 114 & 2.7223 & $-0.377$ & 209 (30--$\infty$) \\
GLEAN-128-T, 67M, + long tables, $4\times$, + spelling & 706 / 113 & 2.7277 & $-0.372$ & 174 (28--$\infty$) \\
GLEAN-128-T, 67M, + long tables, $4\times$ & 688 / 113 & 2.7350 & $-0.365$ & 138 (26--$\infty$) \\
\textbf{GLEAN-256-T} + long tables (Section~\ref{sec:long}) & 1{,}105 / 114 & 2.7953 & $-0.304$ & 31 (13--664) \\
GLEAN-128-T, 67M buckets, + long tables & 688 / 113 & 2.8062 & $-0.293$ & 25 (11--265) \\
\textbf{GLEAN-256-T} (GLEAN-256 + tally memory; 2 seeds) & 1{,}101 / 111 & 2.8215 & $-0.278$ & 19 (9.7--108) \\
GLEAN-128-T, 67M buckets & 685 / 110 & 2.8236 & $-0.276$ & 19 (9.5--97) \\
\textbf{GLEAN-128-T} (GLEAN-128 + tally memory; 2 seeds) & 685 / 110 & 2.8449 & $-0.255$ & 13 (7.6--42) \\
\textbf{GLEAN-256} (256 experts, $4\times$ n-gram buckets; 2 seeds) & 1{,}096 / 106 & 2.8483 & $-0.251$ & 13 (7.4--37) \\
GLEAN-64-T, 67M buckets (2 seeds) & 376 / 109 & 2.8560 & $-0.243$ & 11 (6.8--29) \\
\textbf{GLEAN-128} (128 experts, $4\times$ n-gram buckets) & 680 / 105 & 2.8763 & $-0.223$ & 8.4 (5.7--17) \\
\textbf{GLEAN-64} (64 experts; 2 seeds) & 371 / 104 & 2.9196 & $-0.180$ & 4.9 (3.8--7.3) \\
Qwen recipe with GLEAN-128's capacity & 678 / 103 & 2.8945 & $-0.205$ & 6.7 (4.8--11.5) \\
Qwen recipe (GDN, RoPE attn., GR, n-gram, MoE) & 265 / 102 & 2.9600 & $-0.139$ & 3.2 (2.7--4.0) \\
KDA-GR-MoE (2 seeds) & 232 / 103 & 2.9672 & $-0.132$ & 3.0 (2.6--3.6) \\
K3 recipe (KDA + Block AttnRes + SiTU + MoE) & 217 / 88 & 2.9681 & $-0.131$ & 3.0 \\
KDA hybrid + GR (no MoE) & 148 / 109 & 3.0159 & $-0.084$ & 1.9 \\
baseline + tally (67M) + long tables + spelling (3 seeds) & 149 / 93 & 2.8927 & $-0.207$ & 6.8 (4.9--12) \\
baseline + tally, 67M buckets, + long tables (3 seeds) & 132 / 93 & 2.9006 & $-0.199$ & 6.2 (4.5--10) \\
baseline + tally memory, 67M buckets & 128 / 90 & 2.9998 & $-0.100$ & 2.2 (2.0--2.5) \\
baseline + tally memory (2 seeds; Section~\ref{sec:tally}) & 128 / 90 & 3.0258 & $-0.074$ & 1.8 (1.7--1.9) \\
baseline + MoE & 208 / 79 & 3.0349 & $-0.065$ & 1.63 \\
speedrun-style baseline (2 seeds) & 124 / 85 & 3.0721 & $-0.027$ & 1.22 \\
baseline + spelling (3 seeds) & 141 / 85 & 3.0849 & $-0.015$ & 1.1 \\
baseline (2 seeds) & 124 / 85 & 3.0995 & 0 & 1 \\
\bottomrule
\end{tabular}
\par\smallskip
\begin{minipage}{\linewidth}\footnotesize \emph{Third seeds} (run after the registered pairs; they decide nothing). On three seeds, the rows of Table~\ref{tab:finals} would read 2.9179, $-0.182$ and 5.0 (3.9--7.5) for GLEAN-64 and 2.8488, $-0.251$ and 12 (7.3--37) for GLEAN-256. GLEAN-64 would be 16.6\% instead of 16.5\% below the Transformer per token (17\% and 16\% per token and per FLOP in Table~\ref{tab:cost}, instead of 16\% and 15\%), and 0.041 instead of 0.039 nats better per GPU-hour; GLEAN-256 0.100 instead of 0.101. With the tally memory, GLEAN-256-T's second seed would gain 2.4\% instead of 2.3\% against GLEAN-256's mean (Table~\ref{tab:memories}).\end{minipage}
\end{table}

\begin{figure}[t]
\centering
\includegraphics[width=\linewidth]{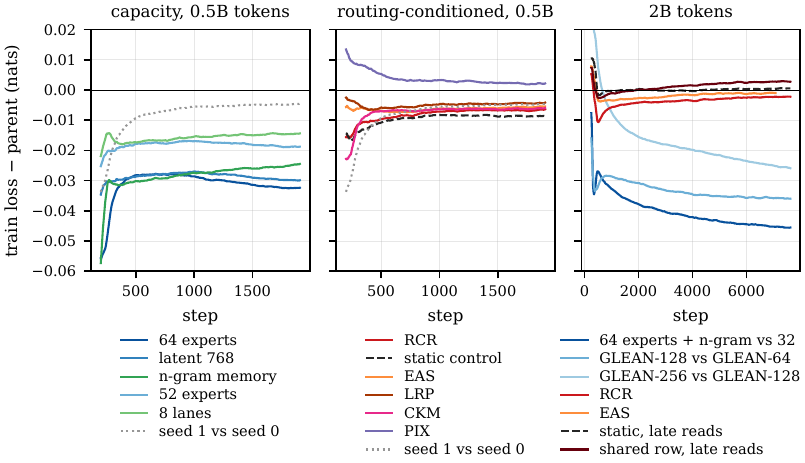}
\caption{Paired training-loss difference to the same-seed parent over training (moving average over 100 steps at 0.5B tokens, 250 steps at 2B). \textbf{Left:} capacity. \textbf{Middle:} mechanisms built around the routing decision and the static control. \textbf{Right:} at 2B tokens, GLEAN-64 against KDA-GR-MoE (blue), GLEAN-128 against GLEAN-64 and GLEAN-256 against GLEAN-128 (light blues), and mechanisms added to GLEAN-64 (expert-addressed lanes stopped at step 7{,}080 by a job time limit). Dotted: two seeds of the parent, which share the data order but not the initialization.}
\label{fig:paired}
\end{figure}

Table~\ref{tab:finals} compares GLEAN with the composites of phase 2, two published recipes and the Transformer baseline, all trained for 2B tokens on the same data order.
GLEAN-64 reached 2.9157, 0.049 below KDA-GR-MoE with the same seed (2.9646) and 0.044 below a rerun of the Qwen recipe (2.9593). A second seed reached 2.9236 and a third 2.9145; for the mean of the first two (2.9196) a Transformer would need about 4.9 times more data (5.0 for the mean of all three, 2.9179), while GLEAN-64 has 1.2 times its active non-embedding parameters.
GLEAN-128 reached 2.8763, 0.039 below GLEAN-64 with the same seed and 0.083 below the rerun of the Qwen recipe, at 96\% of GLEAN-64's throughput and with 45\,GB of peak memory per GPU. A second seed reached 2.8751, and its validation loss stayed within 0.004 of the first's at every evaluation. The Transformer would need about 8 times more data (5.7--17 times for exponents 0.2 and 0.4, an extrapolation beyond the measured range).
To measure copying, as in the copying tasks of \citet{jelassi2024repeat}, we insert a string of 48 random tokens into validation text and repeat it after $g$ further tokens of text; the copy accuracy at gap $g$ is the share of the repeated string's tokens, after its first, that are the model's most likely next token. GLEAN-128's copy accuracy is 0.82 at gap 512 and 0.35 at gap 2{,}048.
GLEAN-256, with 256 experts per layer, reached 2.8467, another 0.030 below GLEAN-128 and 0.113 below the Qwen recipe, at 94\% of GLEAN-128's throughput and with 54\,GB of peak memory. A second seed reached 2.8500 and a third 2.8498. The third seeds of GLEAN-64 and GLEAN-256 were run after the registered pairs and decide nothing; the note under Table~\ref{tab:finals} gives the values they would change. The data multiples of GLEAN-128 and GLEAN-256 lie beyond the measured range of the baseline and only rank the models.
GLEAN-128-T, GLEAN-128 with the tally memory of Section~\ref{sec:tally}, reached 2.8449 on two seeds (2.8464 and 2.8434), within 0.0035 of GLEAN-256 (2.8483 on two seeds), with 8.6\,GB of counts in place of 416M more parameters.
GLEAN-256-T, GLEAN-256 with the same tally memory, reached 2.8215 on two seeds (2.8182 and 2.8248), 0.027 below GLEAN-256 (2.8483 on two seeds), at 95\% of GLEAN-256's throughput and with 62\,GB of peak memory (copy accuracy 0.46 at gap 2{,}048). With the long-context tables of Section~\ref{sec:long} it reached 2.7953, with four times their buckets 2.7223 (on both of two seeds), and with the spelling embeddings of Section~\ref{sec:spell} on top 2.7128 on two seeds (2.7105 and 2.7151), the lowest loss of the search (74\,GB of peak memory). GLEAN-128-T with the 67M-bucket tally took the same three steps to 2.8062, 2.7350 and 2.7277.
With twice the buckets (67M per context length, 17.2\,GB of counts) GLEAN-128-T reached 2.8236, another 0.023 lower than with the default table on the same seed, and level with GLEAN-256-T (2.8215 on two seeds, which differ by 0.0065) with 416M fewer parameters (49.5K tokens per second, 61\,GB of peak memory), and GLEAN-64-T reached 2.8560 on two seeds (2.8552 and 2.8569), 0.060 below GLEAN-64 with seed 0 and 0.008 above GLEAN-256 on the means of two seeds with a third of its parameters (51.8K tokens per second, 55\,GB).
Scored once per model, these models' BLiMP~\citep{warstadt2020blimp} lies between 0.80 and 0.82 and their PIQA~\citep{bisk2020piqa} between 0.64 and 0.67; PIQA has only 1{,}838 questions, and among these models it does not clearly follow the loss. Across all 29 runs at 2B tokens (25 models, four of them with two seeds), however, both benchmarks follow the loss (rank correlation with the loss $-0.81$ for BLiMP and $-0.69$ for PIQA).
With GLEAN-128's capacity (128 experts, the four-times table), the Qwen recipe reached 2.8945: capacity accounts for 0.065 of GLEAN-128's 0.083 advantage over the rerun of the Qwen recipe, and KDA with NoPE attention for the remaining 0.018, as the 0.5B ablations predicted (Supplement~\ref{sec:ablations}). With RoPE attention it does not copy at twice the training length (0.00 against 0.35).
The advantage of capacity grew with training.
GLEAN-64's paired advantage over KDA-GR-MoE grew from $-0.028$ in the training loss over steps 200--600 to $-0.046$ at the end (Figure~\ref{fig:paired}, right), GLEAN-128's over GLEAN-64 from $-0.031$ over steps 100--400 to $-0.036$ over the last thousand steps ($-0.039$ in final validation loss), and GLEAN-256's over GLEAN-128 from $+0.007$ over steps 200--600 (more experts start slower) to $-0.025$ over the last thousand steps ($-0.030$ in final validation loss).
Among the phase-2 composites, the MoE part of the gain grew steadily as well (the baseline with MoE went from $-0.019$ at step 500 to $-0.065$ at the end), whereas the dense part shrank fast until step 2{,}000 (from $-0.126$ at step 500 to $-0.094$) and slowly after it ($-0.084$ at the end).

\subsection{Per token, per FLOP and per GPU-hour}
\label{sec:compute}

\begin{table}[t]
\caption{Per FLOP the gains barely shrink; per GPU-hour, with our implementation, GLEAN's gain turns into a loss of up to 6.5\% at 0.5B tokens and keeps a fifth to nearly two thirds of its size at 2B tokens, while the memories on the Transformer keep most of theirs. Perplexity change against the Transformer at the same training tokens, the same training FLOPs and the same GPU time; the last two columns are estimates from a power law through the Transformer's losses at 0.5B and 2B tokens, rounded to whole percent (positive: worse than the Transformer); with exponent 0.2 or 0.4 instead of 0.3, the per-GPU-hour values at 2B tokens move by up to 2.1 points. Throughput in thousands of tokens per second on one A100, measured on a shared node. At 0.5B tokens the per-GPU-hour range comes from the Transformer's speeds in its seed-0 and seed-1 runs (141K and 171K); with its slowest run (124K), each value would be about 2 points better for GLEAN than the better end of its range. Means over seeds as in Table~\ref{tab:main}; nats in Appendix~\ref{sec:compute}.}
\label{tab:cost}
\centering
\small
\begin{tabular}{lrrrr}
\toprule
 & & \multicolumn{3}{c}{perplexity change against the Transformer} \\
model & tokens/s & per token & per FLOP & per GPU-hour \\
\midrule
\multicolumn{5}{l}{\emph{2B training tokens; Transformer: 176K tokens per second}} \\
Transformer + tally memory & 161 & $-7\%$ & $-7\%$ & $-6\%$ \\
Transformer + both memories + spelling & 154 & $-19\%$ & $-18\%$ & $-17\%$ \\
Qwen3.8-Next-style recipe & 58 & $-13\%$ & $-12\%$ & $-1\%$ \\
GLEAN-64 & 54 & $-16\%$ & $-15\%$ & $-4\%$ \\
GLEAN-128 & 52 & $-20\%$ & $-19\%$ & $-8\%$ \\
GLEAN-256 & 49 & $-22\%$ & $-21\%$ & $-10\%$ \\
GLEAN-64-T, 67M buckets & 52 & $-22\%$ & $-20\%$ & $-9\%$ \\
GLEAN-256-T & 46 & $-24\%$ & $-23\%$ & $-12\%$ \\
GLEAN-256-T + both memories + spelling & 46 & $-32\%$ & $-31\%$ & $-21\%$ \\
\midrule
\multicolumn{5}{l}{\emph{0.5B training tokens; Transformer: 141K or 171K tokens per second}} \\
GLEAN-64 & 54 & $-14\%$ & $-12\%$ & $+3$ to $+6\%$ \\
GLEAN-128 & 52 & $-16\%$ & $-15\%$ & $+1$ to $+3\%$ \\
GLEAN-64-T + long tables & 51 & $-19\%$ & $-17\%$ & $-3$ to $0\%$ \\
GLEAN-128-T + long tables & 49 & $-21\%$ & $-19\%$ & $-4$ to $-1\%$ \\
\bottomrule
\end{tabular}
\end{table}

All gains of trained models so far are per training token.
GLEAN computes 9--11\% more per token than the Transformer, and 13--17\% more with the memories, so per floating-point operation its gains shrink by only one to two points (Table~\ref{tab:cost}).

Per GPU-hour they shrink a lot, because our implementation runs GLEAN at under a third of the Transformer's speed: 46 to 54 thousand tokens per second on one A100, against 176 thousand.
The experts and lanes are plain PyTorch code~\citep{paszke2019pytorch,ansel2024pytorch2} without fused kernels; a faster implementation would narrow the gap, by how much we did not measure.
To compare at equal GPU time, we ask what loss the Transformer would reach in the same GPU time, from a power law through its own losses at 0.5B and 2B tokens, extrapolated to at most four times its 2B tokens.

At 2B tokens GLEAN keeps an advantage per GPU-hour: 4--10\% without the memories and 9--21\% with them, or 2--11\% and 8--22\% if the power law's exponent is 0.2 or 0.4 instead of 0.3.
At 0.5B tokens the advantage is gone: per GPU-hour GLEAN-64 is 3--6\% worse than the Transformer and GLEAN-128 up to 3.5\% worse, and with both memories they range from level with the Transformer to 4\% better.

These numbers are rough.
Throughput was measured during training on a node whose GPUs were at times shared with analysis jobs. At 0.5B tokens the Transformer ran at 141, 171 and 124 thousand tokens per second in its three runs, and the ranges above use the first two. With the third, its slowest, each value at 0.5B tokens would be about 2 points better for GLEAN than the better end of its range: GLEAN-64 would be 1\% worse than the Transformer and GLEAN-128 2\% better. At 2B tokens the Transformer ran at 176 and 180 thousand in its two runs; the table uses 176 thousand.
A benchmark of the Transformer and GLEAN-64 alone on one otherwise idle GPU confirms the upper end of the Transformer's speeds: the Transformer runs at 172 thousand tokens per second there and GLEAN-64 at 55 thousand, 32\% of its speed, so the per-GPU-hour columns at 0.5B tokens are closer to the worse end of their ranges.
The same benchmark runs the Transformer with four residual lanes at 62--74\% of its speed, so in our implementation the lanes alone end 2--5\% above the Transformer at equal GPU time (Supplement~\ref{sec:lanes}).

The memories cost the Transformer 8--12\% of its speed (the upper end with the spelling embeddings) and keep most of their gain per GPU-hour, 6\% for the tally memory and 17\% for both.
They are not cheap in memory: their tables take 4 to 30\,GB on the GPU (34\,GB for the largest table we tried), and the best model uses 74 of the GPU's 80\,GB.

\begin{table}[t]
\caption{Validation loss minus the Transformer's at the same number of training tokens, at the same training FLOPs and in the same GPU time (nats; the perplexity changes of Tables~\ref{tab:main} and~\ref{tab:cost} are $e^{\Delta}-1$). MFLOP: training FLOPs per token, in millions; throughput in thousands of tokens per second on one A100. At 0.5B tokens the first value per GPU-hour uses the speed of the Transformer's seed-0 run, which shared its GPU with analysis jobs, the second that of its seed-1 run; GLEAN-64 and GLEAN-128 are means of four seeds, and the Transformer's loss is the power law's 3.3430 (mean of three seeds: 3.3428). At 2B tokens the models with two or three seeds in Table~\ref{tab:finals} are means over their seeds, with the speeds of their seed-0 runs.}
\label{tab:compute}
\centering
\small
\setlength{\tabcolsep}{4pt}
\begin{tabular}{lrrrrr}
\toprule
model & MFLOP & tok/s (K) & per token & per FLOP & per GPU-hour \\
\midrule
\multicolumn{6}{l}{\emph{2B training tokens; Transformer: 798 MFLOP and 175.5K tokens per second}} \\
Transformer + tally memory, seed 0 & 827 & 161.3 & $-0.073$ & $-0.068$ & $-0.061$ \\
Transformer + tally memory, seed 1 & 827 & 160.7 & $-0.074$ & $-0.069$ & $-0.062$ \\
\quad + tally (67M) + long tables (1.07B) & 848 & 157.3 & $-0.199$ & $-0.190$ & $-0.184$ \\
\quad\quad + spelling & 848 & 154.1 & $-0.207$ & $-0.198$ & $-0.189$ \\
Qwen recipe & 861 & 57.7 & $-0.139$ & $-0.129$ & $-0.005$ \\
GLEAN-64 & 873 & 54.1 & $-0.180$ & $-0.167$ & $-0.039$ \\
GLEAN-128 & 876 & 52.1 & $-0.223$ & $-0.210$ & $-0.079$ \\
GLEAN-256 & 883 & 48.8 & $-0.251$ & $-0.237$ & $-0.101$ \\
GLEAN-64-T, 67M buckets & 901 & 51.8 & $-0.243$ & $-0.227$ & $-0.099$ \\
GLEAN-128-T & 904 & 48.3 & $-0.255$ & $-0.237$ & $-0.103$ \\
GLEAN-256-T & 911 & 46.4 & $-0.278$ & $-0.260$ & $-0.123$ \\
\quad + long tables (1.07B) & 932 & 46.1 & $-0.377$ & $-0.356$ & $-0.221$ \\
\quad\quad + spelling & 932 & 45.5 & $-0.387$ & $-0.365$ & $-0.229$ \\
\midrule
\multicolumn{6}{l}{\emph{0.5B training tokens (w5); Transformer: 798 MFLOP and 141.4K or 170.5K tokens per second}} \\
GLEAN-64 & 873 & 54.3 & $-0.146$ & $-0.127$ & $+0.033$, $+0.062$ \\
GLEAN-128 & 876 & 52.1 & $-0.180$ & $-0.160$ & $+0.005$, $+0.034$ \\
GLEAN-64-T + long tables, seed 0 & 922 & 51.1 & $-0.218$ & $-0.188$ & $-0.030$, $-0.001$ \\
GLEAN-64-T + long tables, seed 1 & 922 & 50.3 & $-0.215$ & $-0.184$ & $-0.024$, $+0.005$ \\
GLEAN-128-T + long tables & 926 & 49.0 & $-0.237$ & $-0.206$ & $-0.042$, $-0.013$ \\
\bottomrule
\end{tabular}
\end{table}

All comparisons so far are at equal training tokens.
We also compare the models at equal training FLOPs and at equal GPU time (Table~\ref{tab:compute}).
The Transformer's loss as a function of its training tokens $D$ (in billions) is taken from a power law $L(D)=E+BD^{-0.3}$ of the form of the data term of the loss law of \citet{hoffmann2022chinchilla}, through its losses at 0.5B tokens (w5 protocol, 3.3430) and 2B tokens (3.0995, the mean of two seeds), which gives $E=2.627$ and $B=0.581$.
A model that reaches the loss $L$ after $D$ tokens is compared with $L(D)$, with $L(D')$ for the $D'$ at which the Transformer has used the same training FLOPs, and with $L(D'')$ for the $D''=D\,s_{\mathrm{TF}}/s$ tokens that the Transformer processes in the model's GPU time, where $s$ and $s_{\mathrm{TF}}$ are the two models' tokens per second.
We count training FLOPs per token as $6(N+dV)+6Td\,n_{\mathrm{attn}}$ (the delta-rule state updates and the table lookups are not counted), with $N$ the active non-embedding parameters, $dV$ the tied output layer, $T=1{,}024$ and $n_{\mathrm{attn}}$ the number of softmax-attention layers.
The same power law with the Transformer's speed gives the per-GPU-hour column of Table~\ref{tab:cost}; it extrapolates to at most 3.9 times the Transformer's 2B tokens.

GLEAN computes 9--11\% more per token than the Transformer, and 13--17\% with the memories, so per FLOP its gains shrink by only 0.013--0.021 nats at 2B tokens and 0.019--0.031 at 0.5B, where the power law is steeper.
Per GPU-hour they shrink much more, because our implementation of the experts and the lanes, plain PyTorch without fused kernels, runs GLEAN at under a third of the Transformer's speed at 2B tokens.
At 2B tokens GLEAN-64, GLEAN-128 and GLEAN-256 keep advantages of 0.039, 0.079 and 0.101 nats per GPU-hour, and the GLEAN models with the memories 0.099--0.229; the Transformer keeps most of the memories' gain (0.061--0.062 of 0.073--0.074 for the tally memory, 0.184 of 0.199 for both), because the memories cost it only 8--12\% of its speed.
At 0.5B tokens the advantage is gone: per GPU-hour GLEAN-64 is 0.033--0.062 nats worse than the Transformer and GLEAN-128 0.005--0.034 worse, and with both memories they range from 0.005 worse to 0.042 better.
The ranges come from the Transformer's speeds in its seed-0 and seed-1 runs at 0.5B tokens on the shared node, 141.4K and 170.5K tokens per second. Its seed-2 run ran at 124.0K; with that speed GLEAN-64 would be 0.011 nats worse per GPU-hour and GLEAN-128 0.016 better, and with both memories they would be 0.045--0.063 better.

\subsection{Gains on targets the training data does not contain}
\label{sec:clean}

\begin{table}[t]
\caption{Perplexity change against the Transformer on all validation targets and on the 91\% of targets whose 13-gram (the target and the 12 tokens before it) never occurs in the 2.65B training tokens, and the share of the gain on all targets that comes from the other 9\% (\texttt{clean\_eval.py}; paired by seed, means over the seeds listed). Models with counting memories are not in this table: their tables are rebuilt by replaying training (Appendix~\ref{sec:tally}), and their recall split is the one of Table~\ref{tab:tallyoverlap}. The rows at 0.5B tokens above GLEAN-64 each make one change to the Transformer (Sections~\ref{sec:storage} and~\ref{sec:spelling}, Supplement~\ref{app:search} and~\ref{sec:lanes}); in the embedding re-read, every sublayer reads the residual stream plus a learned multiple of the token embedding, scaled to the stream's size, as each block does in the speedrun code \citep{jordan2024moddednanogpt}.}
\label{tab:clean}
\centering
\small
\begin{tabular}{llrrrr}
\toprule
tokens & model & seeds & all targets & unseen 13-gram & from the 9\% \\
\midrule
0.5B & spelling embeddings & 3 & $-1.9\%$ & $-1.9\%$ & 11\% \\
 & learned character features & 3 & $-1.6\%$ & $-1.6\%$ & 11\% \\
 & \ldots\ with scrambled bytes & 1 & $-1.5\%$ & $-1.5\%$ & 12\% \\
 & canon layers~\citep{allenzhu2025canon} & 3 & $-1.1\%$ & $-1.0\%$ & 13\% \\
 & embedding re-read & 3 & $-1.0\%$ & $-1.0\%$ & 12\% \\
 & ReLU$^2$ feed-forward & 1 & $-1.6\%$ & $-1.7\%$ & 8\% \\
 & logit soft-cap 30 & 1 & $-0.5\%$ & $-0.5\%$ & 9\% \\
 & GatedNorm & 3 & $-2.0\%$ & $-1.9\%$ & 13\% \\
 & GR lanes & 3 & $-4.9\%$ & $-4.7\%$ & 12\% \\
 & mHC lanes~\citep{xie2025mhc} & 3 & $-4.0\%$ & $-3.9\%$ & 11\% \\
 & 24 layers & 2 & $-7.4\%$ & $-7.3\%$ & 11\% \\
 & GLEAN-64 & 3 & $-13.6\%$ & $-13.2\%$ & 12\% \\
 & GLEAN-128 & 3 & $-16.5\%$ & $-15.9\%$ & 13\% \\
 & GLEAN-256 & 2 & $-17.6\%$ & $-16.9\%$ & 13\% \\
\midrule
2B & Transformer + MoE & 1 & $-6.2\%$ & $-6.0\%$ & 13\% \\
 & KDA hybrid + GR (no MoE) & 1 & $-8.0\%$ & $-7.8\%$ & 11\% \\
 & Qwen recipe & 1 & $-13.0\%$ & $-12.6\%$ & 12\% \\
 & GLEAN-64 & 1 & $-16.8\%$ & $-16.2\%$ & 12\% \\
 & GLEAN-128 & 2 & $-20.1\%$ & $-19.3\%$ & 13\% \\
 & GLEAN-256 & 1 & $-22.3\%$ & $-21.4\%$ & 13\% \\
\bottomrule
\end{tabular}
\end{table}

A model can also lower its validation loss by recalling validation text that occurs in the training data.
We marked every validation target whose 8-gram or 13-gram occurs anywhere in the 2.65B training tokens (one streaming pass of 64-bit n-gram hashes over the training shards; 12.2\% and 9.0\% of the targets) and scored every finished model without counting memories separately on the marked and unmarked targets (Table~\ref{tab:clean}).
For every architecture change the gain on the unmarked 91\% is within one percentage point of the gain on all targets, and the marked 9\% contribute 8--13\% of it. That is on average about a third more per target than the rest, as targets that recur are easier, but nowhere near the counting memories: 44--80\% of the tally memory's gain and 70\% or more of the long tables' gain fall on seen text (Tables~\ref{tab:recall} and~\ref{tab:bothshares}, which mark spans of eight tokens in each model's own training tokens).

\subsection{The main comparisons on fresh text}
\label{app:fresh}

\begin{table}[t]
\caption{The main comparisons on fresh text. Perplexity change of the first model against the second in \%, $100(e^{\Delta}-1)$ with $\Delta$ the difference of their mean losses per token (means over the seeds that exist, or same-seed differences where stated), on the search's validation tokens (val.)\ and on the two fresh sets, with 95\% bootstrap intervals over windows (2{,}000 resamples), which do not include the scatter between seeds and are too narrow, because consecutive windows of a document are correlated: resampling blocks of 64 consecutive windows (2{,}000 resamples) widens them by a median factor of 1.8 on the validation tokens, 2.0 on fresh set 1 and 1.2 on fresh set 2, without changing any verdict. Paper: the value in our tables and text (the mean where they give two seeds; for the two capacity steps at 2B tokens, which they do not state, computed from the losses of Table~\ref{tab:finals}). TF: Transformer; -T: with the tally memory; long: the long-context tables; \ldots: the model of the row above. $^\dagger$The only effect that fell below three quarters of the paper's value and more than 0.5 points from it; its sign held. A dash: a comparison our tables do not report, which only had to keep its sign. The seed check, which asks that two seeds of GLEAN-128 differ by at most 0.5 points, is not one of the 41 comparisons. The rows of GLEAN-256-T, which now has two seeds, are seed 0.}
\label{tab:fresh}
\centering
\scriptsize
\setlength{\tabcolsep}{2.3pt}
\begin{tabular}{lrrrr}
\toprule
first vs second model & paper & val. & fresh set 1 [95\% interval] & fresh set 2 [95\% interval] \\
\midrule
\multicolumn{5}{l}{\emph{0.5B tokens}} \\
speedrun-style TF vs TF & $-2.5$ & $-2.46$ & $-2.48$ $[-2.50,-2.45]$ & $-2.49$ $[-2.52,-2.46]$ \\
GLEAN-64 vs TF & $-13.6$ & $-13.56$ & $-13.10$ $[-13.17,-13.03]$ & $-13.12$ $[-13.19,-13.05]$ \\
GLEAN-128 vs TF & $-16.4$ & $-16.45$ & $-15.87$ $[-15.97,-15.78]$ & $-15.85$ $[-15.93,-15.78]$ \\
GLEAN-256 vs TF & $-17.5$ & $-17.51$ & $-16.87$ $[-16.98,-16.77]$ & $-16.85$ $[-16.93,-16.77]$ \\
TF + tally vs TF & $-5.3$ & $-5.30$ & $-4.99$ $[-5.22,-4.77]$ & $-4.58$ $[-4.75,-4.43]$ \\
TF + tally + long vs TF & $-8.9$ & $-8.93$ & $-7.88$ $[-8.29,-7.49]$ & $-7.61$ $[-7.97,-7.29]$ \\
GLEAN-256-T vs TF & $-20.2$ & $-20.19$ & $-19.42$ $[-19.63,-19.23]$ & $-19.19$ $[-19.34,-19.05]$ \\
GLEAN-64 vs speedrun-style TF & $-11$ & $-11.37$ & $-10.89$ $[-10.97,-10.82]$ & $-10.90$ $[-10.97,-10.83]$ \\
GLEAN-128 vs speedrun-style TF & $-14$ & $-14.34$ & $-13.74$ $[-13.84,-13.64]$ & $-13.71$ $[-13.79,-13.63]$ \\
GLEAN-256 vs speedrun-style TF & $-15$ & $-15.42$ & $-14.77$ $[-14.88,-14.66]$ & $-14.73$ $[-14.81,-14.65]$ \\
GLEAN-128 vs GLEAN-64 & $-3.3$ & $-3.35$ & $-3.19$ $[-3.24,-3.15]$ & $-3.15$ $[-3.18,-3.12]$ \\
GLEAN-256 vs GLEAN-128 & $-0.9$ to $-1.5$ & $-1.27$ & $-1.19$ $[-1.23,-1.16]$ & $-1.18$ $[-1.21,-1.15]$ \\
GLEAN-64 + tally vs GLEAN-64 & $-3.65$ & $-3.66$ & $-3.40$ $[-3.60,-3.20]$ & $-3.05$ $[-3.20,-2.91]$ \\
control: shuffled successors & $+0.1$ & $+0.09$ & $+0.09$ $[+0.05,+0.14]$ & $+0.15$ $[+0.11,+0.18]$ \\
GLEAN-256 + tally vs GLEAN-256 & $-3.3$ & $-3.25$ & $-3.06$ $[-3.24,-2.90]$ & $-2.82$ $[-2.96,-2.69]$ \\
TF + tally vs TF, seeds 0, 1 paired & $-5.4$ & $-5.39$ & $-5.06$ $[-5.30,-4.84]$ & $-4.65$ $[-4.82,-4.50]$ \\
GLEAN-64-T + long vs GLEAN-64-T & $-3.0$ to $-3.5$ & $-3.26$ & $-2.60$ $[-2.86,-2.37]$ & $-2.69$ $[-2.97,-2.45]$ \\
control: long, random successors, seed 0 & $+0.3$ & $+0.31$ & $+0.31$ $[+0.27,+0.35]$ & $+0.27$ $[+0.23,+0.31]$ \\
control: long, hit flags only, seed 0 & $+0.5$ & $+0.55$ & $+0.54$ $[+0.50,+0.58]$ & $+0.50$ $[+0.45,+0.54]$ \\
TF-T + long vs TF-T, seed 0 & $-3.9$ & $-3.89$ & $-3.11$ $[-3.38,-2.85]$ & $-3.22$ $[-3.52,-2.95]$ \\
\multicolumn{5}{l}{\emph{2B tokens}} \\
Qwen recipe vs TF & $-13.0$ & $-13.02$ & $-12.59$ $[-12.68,-12.51]$ & $-12.50$ $[-12.56,-12.44]$ \\
GLEAN-64 (seed 0) vs TF & $-16.8$ & $-16.79$ & $-16.22$ $[-16.32,-16.12]$ & $-16.15$ $[-16.23,-16.08]$ \\
GLEAN-128 (seed 0) vs TF & $-20.0$ & $-20.00$ & $-19.35$ $[-19.48,-19.23]$ & $-19.26$ $[-19.35,-19.18]$ \\
GLEAN-256 (seed 0) vs TF & $-22.3$ & $-22.34$ & $-21.56$ $[-21.70,-21.43]$ & $-21.51$ $[-21.61,-21.43]$ \\
TF + tally vs TF & $-7.1$ & $-7.11$ & $-6.47$ $[-6.71,-6.23]$ & $-6.19$ $[-6.35,-6.05]$ \\
TF + tally (67M) + long (seed 0) vs TF & $-18.0$ & $-18.02$ & $-14.77$ $[-15.37,-14.22]$ & $-14.97$ $[-15.50,-14.44]$ \\
\ldots\ + spelling (seed 0) vs TF & $-18.6$ & $-18.62$ & $-15.43$ $[-16.03,-14.88]$ & $-15.58$ $[-16.10,-15.05]$ \\
GLEAN-256-T vs TF & $-24.5$ & $-24.52$ & $-23.38$ $[-23.59,-23.18]$ & $-23.32$ $[-23.47,-23.18]$ \\
GLEAN-256-T + long vs TF & $-31.4$ & $-31.42$ & $-28.42$ $[-28.89,-27.98]$ & $-28.66$ $[-29.08,-28.24]$ \\
\ldots\ + spelling vs TF & $-32.2$ & $-32.23$ & $-29.20$ $[-29.67,-28.77]$ & $-29.46$ $[-29.87,-29.05]$ \\
GLEAN-128 vs GLEAN-64, seed 0 & $-3.9$ & $-3.86$ & $-3.74$ $[-3.80,-3.67]$ & $-3.71$ $[-3.76,-3.66]$ \\
GLEAN-256 vs GLEAN-128, seed 0 & $-2.9$ & $-2.92$ & $-2.74$ $[-2.79,-2.69]$ & $-2.79$ $[-2.83,-2.74]$ \\
GLEAN-64 vs Qwen recipe, seed 0 & $-4$ & $-4.34$ & $-4.15$ $[-4.21,-4.10]$ & $-4.17$ $[-4.22,-4.13]$ \\
GLEAN-128 vs Qwen recipe, seed 0 & $-8$ & $-8.03$ & $-7.74$ $[-7.82,-7.65]$ & $-7.73$ $[-7.79,-7.67]$ \\
GLEAN-256 vs Qwen recipe, seed 0 & $-11$ & $-10.71$ & $-10.27$ $[-10.36,-10.17]$ & $-10.30$ $[-10.37,-10.23]$ \\
seed check: GLEAN-128 seed 1 vs seed 0 & $-0.1$ & $-0.12$ & $-0.06$ $[-0.10,-0.01]$ & $-0.10$ $[-0.15,-0.06]$ \\
TF + tally vs TF, seeds paired & $-7.1$ & $-7.11$ & $-6.47$ $[-6.71,-6.23]$ & $-6.19$ $[-6.35,-6.05]$ \\
GLEAN-256 + tally vs GLEAN-256, seed 0 & $-2.8$ & $-2.81$ & $-2.32$ $[-2.51,-2.14]$ & $-2.30$ $[-2.44,-2.18]$ \\
GLEAN-256-T + long (1.07B) vs GLEAN-256-T & $-9.1$ & $-9.14$ & $-6.58$ $[-7.04,-6.12]^\dagger$ & $-6.97$ $[-7.42,-6.49]$ \\ TF-T (67M) + long (seed 0) vs TF-T (33.6M) & -- & $-11.75$ & $-8.88$ $[-9.39,-8.38]$ & $-9.36$ $[-9.85,-8.85]$ \\
spelling on TF + both memories, seed 0 & $-0.7$ & $-0.73$ & $-0.77$ $[-0.81,-0.73]$ & $-0.71$ $[-0.76,-0.67]$ \\
spelling on GLEAN-256-T + both memories & $-1.2$ & $-1.18$ & $-1.09$ $[-1.13,-1.05]$ & $-1.12$ $[-1.16,-1.08]$ \\
\bottomrule
\end{tabular}
\end{table}

The search chose every model by its loss on the 10.5M validation tokens that we report.
We therefore re-scored 44 of the trained models, with the same evaluation code, on two sets of text that no decision used: 10{,}030 windows of 1{,}024 tokens from later documents of the validation shard, and 10{,}240 windows from one training shard, none of which any run trained on.
In three quarters of the second set's windows the preceding window was trained on by the 2B-token runs, so the second set is fresh text from partly seen documents.
Models with counting memories first rebuilt their tables by replaying their training stream; on the validation tokens every re-scored model reproduced its reported loss to within $4\times10^{-5}$ nats.
We wrote down the 41 comparisons of Table~\ref{tab:fresh} and the rules for judging them before the re-scoring.
On both fresh sets every comparison kept its sign, with a 95\% interval that excludes zero, and none of the three controls gained.
Most gaps are a little smaller on fresh text: without counting memories by less than 10\%, with them by up to 29\%.
The long-context tables lose the most: on GLEAN-256-T at 2B tokens (seed 0) they gain 9.1\% on the validation tokens and 6.6\% and 7.0\% on the fresh sets. Their gain sits in a few windows: the validation windows that gain more than 0.5 nats per token carry three quarters of it. It also varies across quarters of the validation tokens and of fresh set 1, so these data cannot tell this variation apart from an effect of having chosen the models on the validation tokens.

\section{Why GLEAN works}
\label{sec:why}

\paragraph{Where the loss is.}
We split the validation loss of KDA-GR-MoE (2M tokens) by how often the target token occurs in 94M training tokens, and by whether it occurred earlier in the same 1{,}024-token window (Table~\ref{tab:lossmap}).
Tokens seen 300 to 30{,}000 times in those 94M tokens (about 3 to 300 times per million) make up 46\% of the targets but 61\% of the loss.
Targets that have not occurred earlier in the window make up 45.5\% of the targets but 66.5\% of the loss (mean 4.77 nats), whereas a target repeated within 16 tokens costs 1.48 nats.
Capacity gains sit where the loss is: about two thirds of the gains of 64 experts and of the n-gram table fall on the mid-frequency band, and most of the gains of 64 experts, the n-gram table and eight lanes fall on targets new to the window.
Most mid-frequency targets are new to the window (70\%), and they receive 76\% and 77\% of the gains of 64 experts and of the n-gram table in that band.
These are tokens that a model cannot copy from the window; it has to predict them from what it has stored.

\begin{table}[t]
\caption{Where the loss of KDA-GR-MoE is, and where the gains of three changes come from (validation loss per target token, nats; gains are per-token averages within each row). Frequency: occurrences of the target in 94M training tokens.}
\label{tab:lossmap}
\centering
\small
\begin{tabular}{lrrrrrr}
\toprule
target frequency & share of targets & mean loss & share of loss & 64 experts & n-gram & static control \\
\midrule
$<300$ & 3.8\% & 6.1 & 7.1\% & $-0.048$ & $-0.047$ & $-0.011$ \\
300--3{,}000 & 18.6\% & 4.90 & 27.9\% & $-0.058$ & $-0.042$ & $-0.014$ \\
3{,}000--30{,}000 & 27.1\% & 4.00 & 33.3\% & $-0.049$ & $-0.033$ & $-0.013$ \\
30{,}000--300{,}000 & 17.4\% & 2.98 & 15.9\% & $-0.027$ & $-0.019$ & $-0.006$ \\
$\geq300{,}000$ & 33.1\% & 1.56 & 15.8\% & $-0.012$ & $-0.011$ & $-0.003$ \\
\midrule
all targets & 100\% & 3.26 & 100\% & $-0.035$ & $-0.025$ & $-0.009$ \\
\bottomrule
\end{tabular}
\end{table}

\paragraph{Capacity and feedback.}
GLEAN spends most of its parameters on such storage.
Of GLEAN-128's 680M parameters, 105M are active non-embedding parameters per token; the rest are experts that a token does not use (402M), n-gram rows that it only reads (134M) and the embeddings (39M).
The mechanisms the search rejected (Section~\ref{sec:rejected}) instead feed back information that the network already has.
The routing decision of an MoE layer is the top-$k$ of the router's scores, a fixed function of a hidden state that the network already holds. A mechanism that conditions on it adds an input that is piecewise constant in that state (\texttt{route\_idx\_locally\_constant}, \texttt{route\_idx\_finite}), which enlarges the function class but not the information available; Lean shows this enlargement for the expert-addressed lanes, the routing-conditioned reads, the pair-interaction experts and the routing-keyed memory.
In the first MoE layers routing is largely token identity, which the embedding already carries; in the late layers it is word class, which the residual stream already carries.
What such mechanisms add is a parametrization, a few logits that move what the parent can only move through many parameters, which speeds learning early; the parent catches up later.
Capacity adds stored knowledge, and that is where the loss is: more experts at fixed active parameters improve memorization more than reasoning \citep{jelassi2024parrots}, and language models store about two bits of knowledge per parameter \citep{allenzhu2024capacity}.

\paragraph{Formal backing.}
Four groups of Lean statements make this argument precise under stated idealizations (Appendix~\ref{app:lean}); hashing keys into buckets, as GLEAN's n-gram table does, is feature hashing \citep{weinberger2009feature}.
If two keys land in independent, uniformly distributed buckets, they share a bucket with probability $1/B$ and collide in all $H$ hash heads with probability $B^{-H}$; a key among $N$ then expects $(N-1)/B$ others in its bucket by linearity of expectation, so the first factor of four in the number of buckets removes four times as many expected collisions as the second (\texttt{collide\_prob\_heads}, \texttt{expected\_partners}, \texttt{expected\_partners\_uniform}, \texttt{diminishing\_returns}). In our runs, the first factor of four gained 0.0115 and 0.0125 nats and the second 0.004.
An MoE with more experts can compute every function of one with fewer, with the same number of active experts per token, since experts whose scores stay below all others are never selected (\texttt{moe\_extend}, \texttt{extend\_everywhere\_exists}; both are about the layer at evaluation, which drops no assignment): expert capacity costs memory, not function class, and active compute only through the router (873, 876 and 883 MFLOP per token for GLEAN-64, GLEAN-128 and GLEAN-256, Table~\ref{tab:compute}).
A copy distribution gives zero probability to a target absent from the context, so mixing copying into a parametric predictor cannot lower the loss on such targets below the parametric predictor's (\texttt{copy\_absent}, \texttt{nll\_absent}); these targets carry 66.5\% of the loss.
And any function of a hidden state and its routing decision is a function of the hidden state alone (\texttt{routing\_no\_new\_info}).

\section{Mechanisms the search rejected}
\label{sec:rejected}

Besides the memories and the spelling embeddings, the agent built more than a dozen mechanisms of its own, most of them ways to organize the experts' routing or the n-gram table.
Each started as its parent model and gained a little; most were used by the trained models, and none survived the controls (details in Supplement~\ref{supp:rejected}).
\begin{itemize}
\item \emph{Feeding the experts' routing back into the network}, for example by letting the routing choose how the following layers read the lanes: the best such change gained 1.2\% on one seed. A control with the same parameters and no routing information did as well, and at 2B tokens the gains faded: the routing sped up learning but carried no new information.
\item \emph{Organizing the n-gram table}: the trained models used several rows per bucket chosen by the context, gates for colliding rows, or tags that tell the network which rows its n-gram owns, but four times as many plain buckets did better with the same parameters, or a second seed reversed the sign.
\item \emph{Heads that adapt the output to the document without gradients} (a closed-form step of dynamic evaluation, \citealp{krause2018dynamic}; class prototypes, \citealp{snell2017prototypical}; a temperature) gained nothing on top of the tally memory. Without it, the dynamic-evaluation head kept 0.8\%, about what a unigram cache gains (0.7\%), and the prototype head's early lead faded by the end of training.
\item \emph{Copying within the window} (the in-context match model of Appendix~\ref{sec:spell}) gained 1.1\% on one seed and 0.3\% on another; it reads the token that followed the last occurrence of the current context in the same window. Controls without the copied token gained nearly as much, and on top of the memories copying gained nothing.
\end{itemize}

Part of what first looked like gains was noise in the parent run.
The standard deviation of perplexity over seeds is 0.1--0.4\% for the main models, and a single run can lie further out.
A variant whose new part starts at zero begins as the same function as its parent, so the spread of such variants shows how much one run scatters: nine such variants of one GLEAN-64 run (head gates, pair memories and n-gram owner tags; Section~\ref{sec:protocol}) all ended 0.1--0.9\% below it, and their five runs on its second seed all ended 0.2--0.6\% above it.
So several mechanisms gained on the first seed and lost about as much on the second.

From these failures we drew six rules for testing a mechanism, most of them standard practice \citep{melis2018sota,narang2021transformer,bouthillier2021variance}: start exactly at the parent; run a control with the same parameters and no new information; do not take a trained model's reliance on a part as evidence that the part helps; repeat a winner at longer training; compare with the same parameters spent on capacity; and ask for the same sign on two seeds.

In phase 4 the agent built new mechanisms on KDA-GR-MoE and GLEAN-64, and in phase 6 heads that adapt the output distribution to the document on GLEAN-64-T.
Each adds zero-initialized parameters, so it starts as its parent; Lean states this reduction for most of them, and for several also what they add to the function class (Appendix~\ref{app:lean}; details in Supplement~\ref{app:mech}).
None made it into GLEAN.

\subsection{A checklist}
\label{sec:checklist}

The rejected mechanisms suggest six rules for testing an architectural mechanism:
(1) make it exact at initialization and compare paired runs with the same seed and data;
(2) for every new parameter, run a control that keeps the parametrization but removes the new information, and establish the control's function class (for the static control of the routing-conditioned reads, by proof, equal to the parent's);
(3) do not read the cost of a lesion in a trained model as evidence that the part helps;
(4) repeat a winner at several times the training length before claiming a gain;
(5) compare a gain in expressivity with the same parameters spent on capacity;
(6) rerun the parent with the current code, or include a control that is the parent in all but name, and ask for the same sign on two seeds.
Rule (2) removed the routing-conditioned reads, the routing-keyed memory and the owner tags, rule (4) the expert-addressed lanes, and rule (5) the pair-interaction experts and multi-sense n-gram memory.
In round 18, rule (2) reduced the dynamic-evaluation head to a cache and confirmed the long-context tables, whose controls with random or no successors gained nothing, and rule (3) applied again: setting the prototype head's band weights to zero in the trained Transformer costs 1.6 nats, while the head lowered its loss by 0.002.
Rule (6) came from MSN's selection control: with an almost uniform selection it computes nearly the parent's function, yet it had ended 0.009 below GLEAN-64's first run, which turned out to have lost that much to an early gradient spike; in rounds 15 and 16 every zero-initialized variant of one parent run ended below it and every variant of the other seed's parent above it (Section~\ref{sec:protocol}).

\section{Limitations in detail}
\label{sec:limitations}

The models of the search are small and were trained on at most 2B tokens of one English web corpus with one tokenizer. Those trained for 2B tokens have 124M to 1.1B parameters in total and 79M to 114M non-embedding parameters per token.
Our Transformer baseline is a standard modern one. A speedrun-style Transformer (ReLU$^2$ feed-forward and a logit soft-cap; \citealp{jordan2024moddednanogpt}) is 2.5\% better at 0.5B tokens on three seeds, which shrinks GLEAN's lead there from 14--18\% to 11--15\%. With value embeddings~\citep{jordan2024moddednanogpt} and Block Attention Residuals~\citep{chen2026attnres} as well, it is 3.2\% better on two seeds, and the lead barely changes. At 2B tokens the first is 2.7\% better on two seeds, which shrinks the lead from 16--22\% to 14--20\%; we did not train the second for 2B tokens.
A registered check at two larger sizes used the widths and depths of Transformers of 355M and 757M parameters; GLEAN-64 then has 1.2B and 2.6B parameters and 365M and 813M non-embedding parameters per token. With learning rates tuned per model at the smaller size, GLEAN-64's perplexity after 0.5B tokens was 10.7\% and 8.6\% below the standard Transformer's and 9.4\% and 7.5\% below the speedrun-style one's (two seeds each; 14\% and 11\% at 124M). The lead thus falls with model size but stays outside seed noise. Against the speedrun-style Transformer at 355M, the lead kept 81\% of its size at 124M, above the 67\% that our registered rule required for it to hold. In the other three comparisons (77\% against the standard Transformer at 355M; 61\% and 64\% at 757M), the difference between the two nodes, one running GLEAN-64 and the other the Transformers, could move the share across 67\%. Per GPU-hour, with our unfused implementation, GLEAN-64 was 24\% worse than the Transformer at 355M and 28--31\% worse at 757M (3--6\% at 124M); the 757M figure extrapolates the Transformer's loss beyond four times its training tokens. At both sizes GLEAN-64 ran slower relative to the Transformer, and did worse per GPU-hour, than the ranges we had registered allowed. The next paragraph reports the third size, 1.3B.

At 1.3B parameters (GLEAN-64: 4.5B parameters, 1.4B of them non-embedding parameters used per token), each model trained one seed on the same node, with four GPUs and the same sharded code. After 0.5B tokens, GLEAN-64's perplexity was 8.3\% below the Transformer's and 7.4\% below the speedrun-style one's. These leads are 60\% and 64\% of those at 124M, below the 67\% that our rule required for a lead to hold; the leads themselves fell inside the ranges we had registered. GLEAN-64 processed 28\% as many tokens per second as the Transformer (19.2 against 69.2 thousand). Per GPU-hour, we compare it with the Transformer's loss after the 1.80B tokens the Transformer processes in the same time, read from a power law through the Transformer's losses at 0.1B and 0.5B tokens: GLEAN-64 was 27\% worse, inside the range we had registered. With exponents 0.4 and 0.2 instead of our registered 0.3, it would be 21\% and 33\% worse, and the second lies outside that range. We had also predicted that the share of the lead against the speedrun-style Transformer falls with size. The point estimates fell (81.3\%, 64.5\% and 63.8\% at 355M, 757M and 1.3B), but under our bound on the node effect the order of the two larger sizes can reverse, so the prediction is not decided.
At 757M, the three models were also trained for 2B tokens, one seed each: GLEAN-64's perplexity was then 10.3\% below the standard Transformer's and 8.5\% below the speedrun-style one's. We had predicted that its lead over the speedrun-style Transformer grows from 0.5B to 2B tokens; the change lies within the difference between our nodes, so the prediction is not decided. Whether GLEAN-64 keeps a lead after 2B tokens at 355M and 1.3B, or at sizes beyond 1.3B, is open.

For about two hours of the 1.3B GLEAN-64 run (01:00 to 02:56 UTC on 2 December), CPU jobs of ours on the same machine slowed its steps. Over the steps before 01:20 UTC, which we had fixed in advance for this comparison, its median speed was 1.3\% higher and its deficit per GPU-hour 26\%; the deficit holds with either speed.

To remove the node effect at 355M, we reran GLEAN-64 and the Transformer on one node, two seeds each, registered before the runs. GLEAN-64's perplexity was 10.9\% below the Transformer's ($-0.1156$ nats; 95\% interval $-0.1174$ to $-0.1137$), 79\% of its lead at 124M, so the lead holds under our rule, as we had predicted. On the same node, GLEAN-128 was 0.022 nats below GLEAN-64 on average, within the range we had predicted, but with two seeds the 95\% interval ($-0.054$ to $+0.010$) includes zero, so our prediction, which required an interval below zero, failed. Run on the two nodes, the same configurations differed by at most 0.0032 nats per seed, as we had predicted (at most 0.005).

Most results rest on few seeds: at 0.5B tokens the main models have two to four, but most variants one or two, and most runs at 2B tokens have one; single-seed differences below about 0.8\% (1\% in the earlier rounds, which had a shorter warmup; two of GLEAN-64's three seeds at 2B tokens differ by 0.9\%) are not resolved.

The memories' gains depend on how often the evaluation text repeats the training text. For models with memories, the data multiple (how many times its 2B training tokens the Transformer would need for the same loss) measures recall of repeated text as much as language modelling. We split their gains by overlap with the training data (Section~\ref{sec:recall}), but scored only the models without memories on targets whose 13-gram never occurs in the training data (Appendix~\ref{sec:clean}). We re-scored 44 models on two sets of about 10{,}000 windows of text that no search decision used, one of them from documents that the models partly saw in training. All 41 comparisons we checked, controls included, kept their sign, with somewhat smaller gains; the gains shrank most for the long-context tables at 2B tokens (on GLEAN-256-T, 9.1\% on the search's validation text against 6.6\% and 7.0\% on the fresh sets; Appendix~\ref{app:fresh}).
On frozen pretrained Gemma~3 models of 1B and 4B parameters we also trained our read of the tables for 0.25B tokens (one seed), with the tables of Section~\ref{sec:recall} counted before training and the read added before the head rather than inside the network. It failed its registered control: a read of tables with random successors had 4.1\% lower perplexity on seen text than a read of the same size without tables, and 0.6--0.7\% lower on all targets. Such a read still receives the tables' counts and hit flags, which show whether a context occurred in the counted tokens even when its stored successors are random. For pretrained models we therefore report only the mixture with fitted weights (Section~\ref{sec:recall}).
The occupancy model predicts recall, not loss: a recalled position was worth less in a fuller table (Appendix~\ref{sec:occupancy}), which we measured but did not explain, and its tests use one corpus and at most 2B training tokens.

Throughput was measured on a shared node, where the Transformer's speed varied from 124 to 171 thousand tokens per second over its three runs at 0.5B tokens (176 and 180 thousand at 2B). The comparison per GPU-hour depends on our unfused implementation and on a power law fitted to two points. The memories need 4 to 30\,GB of extra GPU memory in the models we compare, and 34\,GB for the largest table we tried.
With rotary position encoding~\citep{su2021roformer}, the tally memory made the Transformer worse beyond its training length; GLEAN, whose attention has no position encoding, gained at every length.

A human chose the two model reports whose components the search screened and a blog post on reading and writing network weights \citep{kimik3,qwen38next,sparkswsp}, suggested the mixture-of-experts and gated-delta directions, and asked for the Lean specifications, the stronger baseline, several seeds, the comparisons per FLOP and per GPU-hour and the contamination check. The agent designed, ran and scored the experiments.
Our search for prior work covered GitHub, curated paper lists and arXiv abstracts, but no full texts.

The Lean proofs are about the operations in exact arithmetic (real numbers, and integers for the tally memory's update and for scoring the predictions); they say nothing about floating-point rounding, and they cover training only through simple facts about single update steps.
Tests on small configurations check the code against the specifications: the whole model in float32 on the reference path without the fused kernels, the fused kernels one layer at a time, and the bf16 model only up to the first position where the top-$k$ routing differs. No test covers a backward pass or a trained model.
We wrote the specifications of the earlier layers and of the whole model after their runs, so they check the deployed forward pass on these cases but do not show that the claims were fixed in advance.

We test one active size of the main models (85M to 114M non-embedding parameters per token) on one data set, at 0.5B and 2B tokens, mostly with one or two seeds per configuration; GLEAN's advantage may shrink or grow at larger scale, and the mechanisms that failed here may help where routing decisions are made among many more experts.
GLEAN is a small member of the hybrid family of Qwen3.8-Next and Kimi K3; what is ours is its capacity settings and the controlled comparisons, and a larger search space might improve on them.
With a warmup of 38 steps, the 0.5B runs often have a gradient spike around step 20 (above norm 4 in 177 of 183 runs, median 6.7; Section~\ref{sec:protocol}), and kernels that are not bit-reproducible decide how large it is; one such spike cost a parent 0.009, so most single-seed mechanism differences in Table~\ref{tab:mech} are within run-to-run noise.
Even with a 5\% warmup, a single run of GLEAN-64 at 0.5B tokens is one draw from a spread with a standard deviation of about 0.003, so the gains and losses below about 0.008 (1.96 times 0.0039, the standard deviation of the difference of two such runs) that we report for single seeds are not resolved.
Our novelty checks cover GitHub, curated paper lists and arXiv abstracts, but no full texts.
Throughput was measured with unfused PyTorch implementations of the MoE dispatch and the lanes, which run GLEAN at less than a third of the Transformer's speed at 2B tokens; we compare models at equal training tokens and estimate the comparison at equal GPU time from a power law fitted to two of the Transformer's losses (Section~\ref{sec:compute}), and a fair comparison at equal wall-clock time needs fused kernels.
The Lean statements cover reductions and function classes; about training they state only how far bounded updates can move a softmax, the stationary point of a row shared by several n-grams in a quadratic model, a two-coordinate example of sign updates, the gradients behind the output heads (the dynamic-evaluation step and the prototype head's band weights), how a gradient step through one spelled token moves another, and how far one isolated gradient moves a row under Adam.
The tally memory keeps 4.3\,GB of counts next to the model (8.6 or 17.2\,GB in the 2B runs, and the long-context tables up to 12.9\,GB more) and costs about 8\% of the throughput in our implementation. Its training loss is biased, because other windows of a training document were counted before while validation documents never are, so we compare validation losses only. Part of its gain comes from text that occurs in both the training and the validation data, which exact counts exploit better than gradients do (Section~\ref{sec:tally}).
The long-context tables gain only there: 85\% of their gain falls on the 2.2\% of the validation positions that end a span of at least 32 tokens seen in training, and on positions without an overlap of eight tokens they cost 0.004 nats (Section~\ref{sec:long}). At 2B tokens on the Transformer, 82\% of their gain falls on such spans and the rest of the positions lose 0.001, and on GLEAN-256-T all of what four times the buckets add falls on spans of eight tokens or more, while the rest of the positions lose 0.005. On a corpus whose evaluation text does not repeat its training text they would not help, and the data multiples of models with them measure recall of duplicated text as much as language modelling.
On the Transformer, whose attention uses RoPE, the tally memory made extrapolation beyond the training length of 1{,}024 tokens worse: on 64 validation windows of 4{,}096 tokens it gained 0.035--0.049 on the first 1{,}024 positions but lost 0.39--0.72 on positions 2{,}048--4{,}096 (three runs), while GLEAN, whose attention has no positional encoding, gained with it at every length (0.011--0.034).
The spelling embeddings were tested with one byte-level BPE vocabulary on mostly English text, whose features (case, leading spaces, first and last bytes) they use; a vocabulary that normalizes case or segments words differently would give them other features to share.

\section{Formal statements in Lean 4}
\label{app:lean}
Table~\ref{tab:lean} lists the claims and the theorems (directory \texttt{lean/}, namespace \texttt{ArchTheory}).
Most statements are about the exact functions computed by the mechanisms (real arithmetic) and their function classes; \texttt{Tally} and \texttt{Capacity} state the counting and probability facts behind the memories, \texttt{TallySpec} and \texttt{TallyExt} have the deployed update and read of the tally memory as definitions over the integers, and \texttt{Verdicts} scores the predictions of rounds 17 to 26 (this paper reports those of rounds 17 to 20).
The modules whose names begin with \texttt{Cert.P1} were written after the text, during an audit of its mathematical statements, and those whose names begin with \texttt{Cert.NP2} with the occupancy analysis of Appendix~\ref{sec:occupancy}; the root imports all of them.

\begingroup
\footnotesize
\setlength{\LTcapwidth}{\linewidth}
\begin{longtable}{p{0.54\linewidth}p{0.39\linewidth}}
\caption{Claims about the mechanisms and the Lean theorems that prove them (file in parentheses).}
\label{tab:lean}\\
\toprule
claim & theorem (file) \\
\midrule
\endfirsthead
\toprule
claim & theorem (file) \\
\midrule
\endhead
\bottomrule
\endfoot
EAS with zero logits gives the parent's MoE output and lane writes; with zero read logits, write logits that differ between two lanes but are the same for every expert, and a nonzero MoE output, the two lanes receive different updates, which the parent's one update for all lanes cannot & \texttt{eas\_reduces\_at\_init}, \texttt{eas\_write\_at\_init}, \texttt{eas\_separates}, \texttt{eas\_extends} (EAS) \\
Token-level EAS reduces to the parent at initialization, its lane writes are always collinear, and it cannot reproduce EAS's writes & \texttt{token\_reduces}, \texttt{token\_collinear}, \texttt{token\_vs\_assignment} (TokenEAS) \\
RCR with zero tables reads the lane mean; reads before the first MoE layer are unchanged; its weights lie in the simplex and can concentrate on one lane; its read weights can jump where the routing switches, which no fixed-weight read does & \texttt{rcr\_reduces}, \texttt{lmRead\_before\_moe}, \texttt{rcr\_simplex}, \texttt{rcr\_concentrates}, \texttt{rcr\_strict\_extension} (RCR) \\
The static control is a reparametrization of the parent: same function class & \texttt{static\_reparam}, \texttt{static\_rcr\_in\_parent}, \texttt{parent\_in\_static\_rcr} (RCRStatic) \\
Sign updates of two gains can cancel while the sign update of their sum moves it & \texttt{sign\_updates\_cancel} (RCRStatic) \\
Shared-row RCR with zero deviations is the static control, with a zero shared row it is RCR, and it has RCR's function class; the shared row's gradient is the sum of the expert rows' gradients & \texttt{shared\_zero\_is\_static}, \texttt{shared\_zero\_row\_is\_rcr}, \texttt{shared\_is\_rcr}, \texttt{shared\_hasFDerivAt} (RCRShared) \\
PIX is exact at initialization, contains the additive MoE for $k\geq2$, and with 6 experts and top-4 strictly more & \texttt{pix\_exact\_init}, \texttt{additive\_le\_pairwise}, \texttt{bothSelected\_not\_additive}, \texttt{pairwise\_strict} (PIX) \\
CKM is exact at initialization; additive (expert, token) memories span at most $E$ of the $\binom E2$ dimensions of pair functions, which a set key without collisions realizes (proved for four experts); the key does not depend on the experts' order & \texttt{ckm\_exact\_init}, \texttt{additive\_finrank\_le}, \texttt{finrank\_pairs}, \texttt{ckm\_realizes}, \texttt{set\_key\_order\_invariant} (CKM) \\
A routing prior that raises one expert's score and leaves the others unchanged keeps it among the top $k$ (experts tied at the cut-off count as selected) & \texttt{inTopK\_mono}, \texttt{inTopK\_bias} (TopK) \\
MSN with a zero query and row noise that sums to zero over the rows is the parent; a plain bucket returns one row for colliding n-grams; MSN can give them reads as close as wanted to two different rows, which one row cannot; every read lies in the convex hull of the bucket's rows & \texttt{msn\_exact\_init}, \texttt{plain\_collision}, \texttt{msn\_separates}, \texttt{one\_row\_cannot}, \texttt{msnRead\_mem\_convexHull} (NgramSenses) \\
Collision gates with zero logits are the parent; they can drop part of one table's row and keep another's, which the parent's single gate cannot; static gates are a reparametrization; a contextual gate can differ between contexts. Pair and add-on memories with zero projections are the parent; the anchor is a rarest token of the window; pair keys can separate contexts that agree on the last three tokens & \texttt{gated\_exact\_init}, \texttt{gated\_leaves\_parent\_line}, \texttt{static\_reparam}, \texttt{ctx\_gate\_differs}, \texttt{pair\_exact\_init}, \texttt{rarest\_spec}, \texttt{pair\_separates}, \texttt{addon\_exact\_init} (NgramGates) \\
Owner tags with zero gate logits and a zero pattern embedding are the parent; two n-grams of one bucket read one row, and tags can give them different values; an owner has at least its bucket's average count and a non-owner at most half of the bucket's total; in a quadratic model, the stationary point of a row trained by all of a bucket's n-grams lies the others' share of the way from an n-gram's target to theirs, at least halfway for a non-owner, and with owner-only writes it is the owner's target & \texttt{tagged\_exact\_init}, \texttt{tag\_separates}, \texttt{owner\_share\_ge}, \texttt{nonowner\_share\_le\_half}, \texttt{shared\_row\_stationary}, \texttt{shared\_row\_offset} (NgramGates), \texttt{nonowner\_row\_halfway} (Cert.P1NumF) \\
With unit keys and $\beta\in[0,2]$, for every decay in $[0,1]$ the delta-rule state stays within its initial norm plus the $\beta$-weighted sum of the values written, so KDA's decay lower bound is not needed for this bound & \texttt{delta\_column\_bound}, \texttt{diag\_contraction} (DeltaRule) \\
If keys land in independent, uniformly distributed buckets, two keys share a bucket with probability $1/B$ and all $H$ heads with probability $B^{-H}$; a key expects $(N-1)/B$ others in its bucket (frequency mass $(1-p_a)/B$), and the first factor of four in the buckets removes four times as many expected collisions as the second (Lean proves these sums, and the expected number of partners also as an average over all $B^N$ hash functions; the other expectations follow by linearity) & \texttt{diag\_card}, \texttt{collide\_prob}, \texttt{collide\_prob\_heads}, \texttt{expected\_partners}, \texttt{expected\_mass}, \texttt{diminishing\_returns} (Capacity), \texttt{expected\_partners\_uniform} (Cert.P1Hash) \\
An n-gram owns its bucket when none of the $r$ more frequent n-grams shares it, with probability $(1-1/B)^r$ if the n-grams land in independent, uniformly distributed buckets, whichever bucket it has; two independent owner bits, each set with probability $p$, agree with probability $p^2+(1-p)^2$, which is at least $\tfrac12$ & \texttt{own\_count}, \texttt{own\_prob}, \texttt{foreign\_agree} (Capacity), \texttt{bits\_agree\_prob} (Cert.P1Hash) \\
An entry of a one-slot table written at a uniformly random one of $N$ writes into $P$ uniform buckets survives the later writes with mean probability $\tfrac PN(1-(1-1/P)^N)$, the mean of the probabilities $(1-1/P)^k$ of surviving $k$ later writes, which never falls as $P$ grows & \texttt{own\_prob}, \texttt{mean\_survival}, \texttt{mean\_survival\_mono} (Capacity), \texttt{mean\_survival\_prob} (Cert.P1Hash), \texttt{mean\_survival\_prob\_joint} (Cert.P1HashJoint) \\
An entry followed by $F$ later keys in independent uniform buckets keeps its bucket with probability $(1-1/B)^F$, between $e^{-F/(B-1)}$ and $e^{-F/B}$; in a bucket of $K$ slots it stays while fewer than $K$ of the keys land in its bucket, with probability $\sum_{j<K}\binom Fj B^{-j}(1-1/B)^{F-j}$ & \texttt{survive\_one\_slot}, \texttt{survival\_le\_exp}, \texttt{exp\_le\_survival}, \texttt{card\_hits\_eq}, \texttt{survive\_slots\_prob} (Cert.NP2Slots) \\
The predicted recall never falls when the table grows, never exceeds the share of positions whose key was seen and tends to it; the larger table's advantage in survival grows with the number of later keys & \texttt{recall\_mono}, \texttt{recall\_le}, \texttt{tendsto\_recall}, \texttt{survival\_ratio\_mono} (Cert.NP2Occupancy) \\
Head mass of a Zipf law: $H_B/H_V$ between $\log(B+1)/(1+\log V)$ and $(1+\log B)/\log(V+1)$ for exponent one; $\sum_{i\le n} i^{-s}$ between $((n+1)^{1-s}-1)/(1-s)$ and $1+(n^{1-s}-1)/(1-s)$ for $0\le s<1$ & \texttt{zipf1\_head\_mass} (Cert.NP2Zipf), \texttt{zipf\_sum\_lower}, \texttt{zipf\_sum\_upper} (Cert.NP2ZipfPow) \\
The registered go/no-go of the occupancy model and the ratios of Appendix~\ref{sec:occupancy}, on the computed and measured inputs & \texttt{gate\_a}, \texttt{gate\_b}, \texttt{gate\_c}, \texttt{loads}, \texttt{gain\_ratios}, \texttt{gain\_vs\_recall} (Cert.NP2Num) \\
The computed numbers of Appendix~\ref{sec:occupancy}: five hit rates within 3\%, the tally's shares within 5\% (eleven low), 91--98\% new long contexts, the recalled share 0.62, the doubling factors 1.38--1.55, 1.13--1.32 and below 1.05 by load, the predicted hit rates on the 2M validation tokens and the Zipf exponents, on the computed recall and stream statistics & \texttt{hit\_within3}, \texttt{tally\_within5}, \texttt{tally\_low}, \texttt{new\_contexts}, \texttt{recalled\_share}, \texttt{doubling\_high\_c7}, \texttt{doubling\_high\_c15}, \texttt{doubling\_high\_c31}, \texttt{doubling\_mid}, \texttt{doubling\_low}, \texttt{hit\_rates\_2m}, \texttt{zipf\_exponents} (Cert.NP2E0Text) \\
The registered sweep and prediction runs, on the recorded losses: the gains and their order, the seeds' agreement, both shapes within their tolerance and H2's better fit, the a-priori errors, H2 within tolerance and within 0.012 nats at 2B tokens and H1 outside it, the gain per unit of recall, the loads, the gain ratio at 2B and the table's predictions & \texttt{e1\_gains}, \texttt{e1\_order}, \texttt{e1\_seeds}, \texttt{e1\_shape\_h1}, \texttt{e1\_shape\_h2}, \texttt{e1\_rms}, \texttt{e1\_apriori}, \texttt{e2\_gains}, \texttt{e2\_order}, \texttt{e2\_h2\_consistent}, \texttt{e2\_h1\_inconsistent}, \texttt{e2\_within}, \texttt{value\_per\_recall}, \texttt{loads\_e12}, \texttt{ratio\_2b}, \texttt{table\_predictions} (Cert.NP2E12) \\
The share of the two memories' gain on seen text in each of the 17 models with both memories (Table~\ref{tab:bothshares}) and of each part, the per-position ranges and bounds on seen and new text, and the experts' share & \texttt{b7\_table}, \texttt{b7\_table\_parts}, \texttt{b7\_mostly}, \texttt{b7\_range}, \texttt{b7\_cut\_39\_84}, \texttt{b7\_new\_44}, \texttt{b7\_new\_45}, \texttt{b7\_tally\_44\_80}, \texttt{b7\_long\_70}, \texttt{b7\_recall\_98}, \texttt{b7\_experts\_fifth}, \texttt{b7\_M7\_both}, \texttt{b7\_M7\_chain} (Cert.P1B7Shares) \\
Experts whose scores stay below all others are never selected and leave the top-$K$ MoE output unchanged: more experts at constant active compute never shrink the function class; with the deployed router, low enough balancing biases for the new experts give the larger layer the smaller one's function at every input & \texttt{inTopK\_extend\_inl}, \texttt{not\_inTopK\_extend\_inr}, \texttt{moe\_extend} (Capacity), \texttt{extend\_everywhere}, \texttt{extend\_everywhere\_exists} (Cert.P1MoEExtend) \\
Copying gives zero probability to a target absent from the context and cannot lower the loss on it below the parametric predictor's; any function of a state and its routing is a function of the state & \texttt{copy\_absent}, \texttt{nll\_absent}, \texttt{routing\_no\_new\_info} (Capacity) \\
Tally memory: for every replacement policy, a stored pair's guaranteed count (count minus error) never exceeds its number of occurrences, the counts sum to the length of the stream and the smallest is at most $N/K$; a summary run on a reordering of a sub-stream is sound against the whole stream; a positive weight means the pair occurred; the read weights are a sub-probability vector whose mass $G/(G+\lambda)$ grows with the evidence $G$; with $W_v=0$ the model is its parent, and so is the output-mixing control wherever the context has no counts & \texttt{sound\_run}, \texttt{total\_run}, \texttt{exists\_slot\_le\_avg}, \texttt{sound\_of\_perm\_sublist}, \texttt{positive\_weight\_seen}, \texttt{weights\_sum}, \texttt{mass\_lt\_one}, \texttt{mass\_mono}, \texttt{tally\_exact\_init} (Tally), \texttt{mixOut\_empty} (Cert.P1TallyMix) \\
Counting is one-shot and gradient memorization is not: after $n$ occurrences of a context with one successor, if its pair was never evicted and no other pair of its bucket has its fingerprint, the read gives it $n/(n+\lambda)$, whereas logits that move by at most $\eta$ per update have moved by at most $n\eta$, so a softmax over $V$ tokens that started uniform gives any token at most $e^{2n\eta}/V$, less than the read's weight whenever $(n+\lambda)e^{2n\eta}<nV$; for one occurrence, $\lambda=1$ and a vocabulary of at least 50{,}257 tokens this holds whenever $\eta\le5$, and $n$ occurrences of one context with one successor and no other context in its bucket give exactly this read under any replacement policy (proved for the counting one occurrence at a time and for the deployed batched update; that a bucket with at most $K$ distinct pairs evicts none is proved for the counting one occurrence at a time with the minimal-count policy, and for the deployed update only for a bucket with one pair) & \texttt{one\_shot}, \texttt{drift\_le}, \texttt{softmax\_le\_of\_drift}, \texttt{count\_beats\_drift} (Tally), \texttt{guaranteed\_exact\_of\_kept}, \texttt{one\_shot\_of\_kept}, \texttt{run\_replicate}, \texttt{one\_shot\_replicate}, \texttt{exact\_of\_card\_le}, \texttt{kept\_of\_card\_le} (Cert.P1TallyExact), \texttt{count\_beats\_drift\_one}, \texttt{count\_beats\_drift\_gpt2} (Cert.P1Drift), \texttt{guaranteed\_exact\_deployed}, \texttt{one\_shot\_deployed}, \texttt{kept\_single}, \texttt{one\_shot\_single} (Cert.P1XTallyExact) \\
Adam on a row that no other gradient reaches, without bias correction, $\epsilon$ and weight decay ($\beta_1=0.9$, $\beta_2=0.95$): one gradient moves each weight it touches by $r(1-\beta_1)/\big(\sqrt{1-\beta_2}\,(1-\beta_1/\sqrt{\beta_2})\big)$ in total over the following steps, $r$ the learning rate, which is 0.0233--0.0234 at $r=4\times10^{-3}$, and five such moves add up to 0.10--0.12 & \texttt{abs\_adamStep}, \texttt{adam\_isolated\_total}, \texttt{adam\_isolated\_value} (Cert.P1Adam) \\
Space-Saving with the minimal-count policy, counting one pair at a time, keeps every item that makes up more than $1/K$ of the stream (a stored item's count bounds its occurrences from above, an item that is not stored occurs at most as often as every slot's count; the deployed batched update is proved sound and retentive: it keeps every pair that makes up more than $1/K$ of its bucket's stream, proved for micro-batches of fewer than $2^{20}$ occurrences per context length, and the deployed ones have 16{,}384 tokens, 32{,}768 in the runs of the Transformer with the tally memory at 2B tokens); the read weights with the leftover mass $\lambda/(G+\lambda)$ are a Chinese restaurant process's predictive rule, whose leftover mass shrinks strictly as the evidence grows & \texttt{ssinv\_step}, \texttt{retained}, \texttt{weights\_crp} (Tally), \texttt{leftover\_strictAnti} (Cert.P1TallyExact), \texttt{retained\_deployed} (Cert.P1XTallyRetain) \\
The deployed update and read as executable definitions over the integers: after any sequence of micro-batches every guaranteed count the read returns is at most the number of occurrences of its (bucket, fingerprint, successor) key, so a positive one means the key occurred, and empty tables read zero; the array form that generates the test cases equals the specification; under uniform hashing two contexts in one bucket share a fingerprint with probability $1/65{,}521$ & \texttt{bucketUpdate\_sound}, \texttt{run\_sound}, \texttt{readAt\_sound}, \texttt{readAt\_seen}, \texttt{readAt\_empty}, \texttt{runArr\_empty} (TallySpec), \texttt{fingerprint\_collide} (Cert.P1Hash) \\
The verdicts of the predictions of rounds 17 to 26 follow from the recorded losses, and the two predictions of round 20 scored by hand hold on the recorded values & \texttt{verdicts\_eq} (Verdicts), \texttt{p20c6\_held}, \texttt{p20c7\_held} (Cert.P1Verdicts) \\
The latent MoE as deployed: the routing weights are a probability vector over $k$ distinct experts with the largest biased scores; experts whose biased scores stay below the $k$-th never change the output, and, when no two biased scores tie, relabelling the experts does not; when each expert's capacity is at least the number of assignments in the batch, the batch equals the token-wise layer; after quantile balancing at most $\lfloor mk/E\rfloor$ of a batch's $m$ tokens per expert clear the old cutoff; where the biased scores are pairwise distinct, nearby inputs choose the same experts in the same order, and there are finitely many routing decisions & \texttt{weights\_sum\_one}, \texttt{weights\_pos}, \texttt{topk\_nodup}, \texttt{topk\_length}, \texttt{topk\_ge}, \texttt{extend}, \texttt{perm}, \texttt{no\_drop}, \texttt{qb\_quantile} (Spec.MoE), \texttt{route\_locally\_constant}, \texttt{route\_idx\_locally\_constant} (Cert.P1MoERoute), \texttt{route\_idx\_finite} (Cert.P1RouteFinite) \\
Gated DeltaNet and Kimi Delta Attention as deployed: without decay and with $\beta=1$ a unit key reads back the value just written, and orthogonal keys are untouched; KDA with equal channel decays is GDN, and GDN without decay is DeltaNet; the decays lie in $(0,1)$, KDA's in $(e^{g_{\min}},1)$; every state column stays below the $\beta$-weighted sum of the values written; both layers are causal & \texttt{overwrite}, \texttt{orthogonal}, \texttt{kda\_uniform\_eq\_gdn}, \texttt{gdn\_zero\_decay\_eq\_deltanet}, \texttt{gdnGate\_neg}, \texttt{kdaGate\_unbounded\_neg}, \texttt{kdaGate\_bounded\_mem}, \texttt{decay\_mem}, \texttt{state\_bound\_final}, \texttt{gdnLayer\_causal}, \texttt{kdaLayer\_causal} (Spec.Delta) \\
Gated attention, residual lanes and n-gram table as deployed: the attention weights are a probability vector over the past; without positional encoding the output is invariant to permutations of the earlier positions; the layer is causal; the lanes' write gains lie in $(0,2)$; every n-gram index stays in its table & \texttt{weights\_nonneg}, \texttt{weights\_zero}, \texttt{weights\_sum\_one}, \texttt{layer\_perm\_nope}, \texttt{layer\_causal}, \texttt{writeGain\_mem}, \texttt{index\_mem} (Spec.Attention, Residual, Ngram) \\
Lane mixing (Supplement~\ref{sec:lanes}): from the initialization of our mHC runs, with temperature $\tau$, every off-diagonal entry of the Sinkhorn mixing is at most $e^{-2\tau}$; a doubly stochastic mixing can only shrink the spread of the lanes around their mean, whereas a rotation can move equal lanes apart; with one lane every doubly stochastic mixing is the identity; without mixing, a read with weights $h$ takes an output written with gains $g$ with the coefficient $\langle h,g\rangle$ & \texttt{sinkhorn\_tauInit\_off\_le}, \texttt{mix\_spread\_le}, \texttt{rot\_spread\_example}, \texttt{mix\_ds\_one}, \texttt{read\_outer}, \texttt{mixVec\_eye} (Spec.HyperConn) \\
The MoE mechanisms of the search as deployed (EAS, read-only EAS, AAS, token-level EAS, LRP, CKM, PIX) are the plain layer at initialization & \texttt{eas\_init}, \texttt{easRO\_init}, \texttt{aas\_zero}, \texttt{teas\_init}, \texttt{lrp\_zero}, \texttt{ckm\_zero}, \texttt{pix\_zero} (Spec.MechMoE) \\
The lane and n-gram mechanisms as deployed: with zero tables every variant of the routing-conditioned reads (RCR, static, token, token-id and shared-row controls) reads the parent's lane mean, and a shared-row table with a zero shared row is RCR; a model whose reads have fixed nonzero lane weights (the static control) computes what the parent computes with rescaled weights; the n-gram table with every mechanism at initialization (MSN, collision gates, owner tags, pair memory) is the plain table with the mean of each bucket's rows, which with the deployed MSN noise are the parent's rows; an MSN read lies in the convex hull of its bucket's rows; the idf anchor is a rarest token of the window, the most recent on ties & \texttt{rcrRead\_init}, \texttt{rcrWeights\_zero}, \texttt{routeShared\_zero}, \texttt{static\_reparam\_run}, \texttt{mem\_init}, \texttt{senseMean\_noise}, \texttt{msn\_mem\_convexHull}, \texttt{idf\_anchor\_rarest} (Spec.MechMem) \\
GLEAN-T as deployed: with $W_v=0$, or with empty tables, its logits and loss are GLEAN's; the logits at position $t$ depend only on the tokens up to $t$ & \texttt{logits\_exact\_init}, \texttt{logits\_empty\_tables}, \texttt{loss\_exact\_init}, \texttt{logits\_causal} (Spec.Model) \\
GLEAN-T with the long-context tables and spelling embeddings as deployed: with a zero spelling table and either $W_v=0$ or empty long tables, its logits are GLEAN-T's, with $W_v=0$ also GLEAN's; a long-table hit returns a successor that followed the same key; the logits at position $t$ depend only on the tokens up to $t$ & \texttt{logitsF\_exact\_init}, \texttt{logitsF\_exact\_init\_glean}, \texttt{logitsF\_long\_empty}, \texttt{longAt\_sound}, \texttt{logitsF\_causal} (Spec.ModelFull) \\
The dynamic-evaluation head as deployed: its correction is minus the gradient, in an output bias, of the document's past loss weighted by the decays or by the kernel head's attention, so it is a descent direction, also when taken on the final hidden state; it sums to zero over the vocabulary, lies in $(-1,1)$ when averaged, depends on the tokens up to $t$ and restarts at end-of-text; zero gates give the parent, and the kernel head with a zero query is the averaged decayed head & \texttt{pastLoss\_hasDerivAt}, \texttt{pastLossW\_hasDerivAt}, \texttt{pastLoss\_avg\_descent}, \texttt{pastLoss\_hidden\_descent}, \texttt{stepAt\_sum}, \texttt{stepAvg\_abs\_lt\_one}, \texttt{stepAt\_causal}, \texttt{stepAt\_eot}, \texttt{dynBias\_init}, \texttt{kernel\_init} (Spec.Online) \\
The tally's admission and the long-context tables as deployed: admitting every occurrence is the default update; the read stays sound under any admission rule, and every stored pair had an admitted occurrence; the batched last-occurrence write equals writing position by position; a hit returns a successor that followed an occurrence of the same key; the int32 storage gives the key back & \texttt{bucketUpdateAdmit\_true}, \texttt{readAt\_sound\_admit}, \texttt{runAdmit\_admitted}, \texttt{longUpdate\_eq\_last}, \texttt{longRead\_sound}, \texttt{int32\_roundtrip} (TallyExt) \\
The prototype head as deployed: with $\lambda=0$ the logits are the parent's whatever the prototypes, and a class not seen keeps its output vector; the update does not depend on the order of the positions; a class seen once gets that state as its prototype; the head moves a logit by at most $|\lambda_b|\,\|h\|$; the loss's derivative in $\lambda_b$ is $\mathbb E_p[\delta]-\delta_y$ with $\delta_v=\langle h,S_v/\|S_v\|\rangle$ on band $b$ & \texttt{protoLogits\_init}, \texttt{classVec\_unseen}, \texttt{protoUpdate\_perm}, \texttt{proto\_one\_shot}, \texttt{protoLogits\_sub\_le}, \texttt{protoLogits\_lam\_hasDerivAt} (Spec.Proto) \\
The spelling embeddings as deployed: with a zero table the embeddings are the parent's; the correction is the mean of the token's rows, so the logits gain the mean of $\langle C_g,h\rangle$; tokens with the same features get the same correction; adding $\delta$ to the rows of a feature set $S$ moves token $w$ by $\frac{|F_w\cap S|}{|F_w|}\delta$, not at all if it has no feature in $S$; a gradient step through token $v$'s spelled vector moves token $w$ by the fraction $|F_w\cap F_v|/|F_w|$ of what it moves $v$, $10/11$ for the two forms of ``Paris'' & \texttt{spellEmb\_zero}, \texttt{spellVec\_get}, \texttt{spellLogits\_get}, \texttt{spellEmb\_share}, \texttt{spellVec\_shift}, \texttt{spellVec\_shift\_disjoint}, \texttt{spellVec\_shift\_all} (Spec.Spell), \texttt{hasDerivAt\_spellLoss}, \texttt{gradStep\_eq\_shiftRows}, \texttt{gradStep\_transfer}, \texttt{gradStep\_transfer\_paris} (Cert.P1Spell) \\
The in-context match model as deployed: the match lies in the past, has the position's key and is the most recent such position; there is none exactly when no earlier position has the key; match, context and read successor depend on the tokens up to $t$ only; with keys that separate contexts, a read successor followed an earlier occurrence of the same context; its read enters through a projection that starts at zero, so the model starts as its parent, as for the tally memory & \texttt{lastSame\_lt}, \texttt{lastSame\_key}, \texttt{lastSame\_max}, \texttt{lastSame\_none}, \texttt{lastSame\_causal}, \texttt{ctx\_causal}, \texttt{matchSucc\_causal}, \texttt{matchSucc\_sound} (Spec.Match), \texttt{tally\_exact\_init} (Tally) \\
Inserting layers whose output projections are zero keeps the network's function: a sublayer whose output projection is zero and whose output normalization maps 0 to 0 is the identity, and two new layers, four such sublayers, can be inserted anywhere & \texttt{insert\_preserves} (Evolve), \texttt{normProj\_zero}, \texttt{zero\_out\_proj\_block}, \texttt{run\_insert\_ids}, \texttt{grow\_two\_layers} (Cert.P1Grow) \\
\end{longtable}
\endgroup

\paragraph{A second check of the main statements.}
With a set-up borrowed from the Lean formalization of the Riemann hypothesis~\citep{rh2026lean}, a statements file, \texttt{lean/MLTheory/Statements.lean}, restates six results about the memories in its section 17: a batched update of the tally memory, written as counting a reordered sub-stream, stays sound, the read is the predictive rule of a Chinese restaurant process, counting beats bounded gradient drift, facts about collisions in hashed tables, the mean survival of a one-slot table's entries, and copying cannot predict a token absent from the context (\texttt{space\_saving\_batched\_sound}, \texttt{tally\_read\_is\_crp}, \texttt{counting\_beats\_gradient\_drift}, \texttt{hash\_collisions}, \texttt{one\_slot\_table\_survival}, \texttt{copying\_cannot\_predict\_absent}). Its section 21 adds three: Space-Saving's guaranteed count is exact for an item it never evicts, and with no more distinct items than slots it keeps every item with its exact count; the expected number of other keys in a key's bucket and the mean survival of a one-slot table's entries, as averages over all hash functions; and, after one occurrence and with $\lambda=1$, the read gives the successor more weight than a softmax over at least 50{,}257 tokens whose logits lie within 5 of a common value gives any token (\texttt{space\_saving\_exact\_counts}, \texttt{hash\_expectations\_by\_counting}, \texttt{one\_occurrence\_beats\_softmax}). Its sections 3 to 6 restate six results on layers that GLEAN uses (the gated delta rule, the mixture of experts, Space-Saving and residual lanes).
A comparator script checks that each proof has exactly the type of its statement and depends only on the three standard axioms, and that the kernel checker replays every module the proofs import; a second, independent kernel, nanoda, type-checked the proofs with everything they use (60{,}631 declarations), admitted no other axiom, and refused them when \texttt{Classical.choice} was withheld.
A run on 4 December 2026 passed all 128 statements of the file, which also holds results of two companion papers and of earlier work, with no failed check.

\section{Pre-registered predictions}
\label{app:predictions}
Before every round the agent posted quantitative predictions to the project's issue tracker and scored them afterwards without revising them.
Of the 353 predictions of rounds 1 to 20 that could be scored, 204 held, 24 held in part and 125 failed.
Most verdicts were posted on the tracker one by one, and the released ledger of the predictions records where each comes from. P2.3 (posted as untestable, then scored as held after the optimizer was fixed) and P3b.1 were scored only in the project's report, and P10a.2, P10a.3, P13j.1 and P13j.2 come from the tracker's running tallies or the recorded runs. P10j.4 predicted that in at least half of the MoE layers most experts would have $|\tau_e|>0.05$, where $\tau_e$ weights the token-dependent term of AAS (Supplement~\ref{app:mech}). It was counted as failed on the tracker's running tally without a recorded value; recomputed in v9 from the saved checkpoint, it held: in all 11 MoE layers, at least 30 of the 32 experts have $|\tau_e|>0.05$. From round 17 on, some verdicts were never posted and are recorded only in Lean.
In the component search (rounds 1--8), 39 of 67 predictions held, 18 failed, 9 held in part and 1 could not be tested.
In the mechanism and capacity searches (rounds 10a--16l), 96 held, 78 failed and 13 held in part (mostly predictions that hold against the rerun parent but not against its first run, or the reverse); 4 could not be scored, 3 were cancelled with their runs, and the 14 predictions of four conditional rounds lapsed when their condition failed.
Misses on capacity recur; misses on the agent's own mechanisms went both ways.
The agent underestimated capacity (64 experts, the n-gram table on the MoE, eight lanes and the 2B composite all beat their predicted intervals) and the reparametrization effect of the static and token controls, and it overestimated how much the new mechanisms would gain (pair-interaction experts, the routing-keyed memory, the induction head) and how long their gains would last (expert-addressed lanes at 2B tokens) or how much the trained models would still use them (the lexical prior and the keyed memory).

In round 17 (the tally memory), every prediction is also written in Lean as the conditions it stated on the recorded losses (\texttt{Verdicts.lean}): it holds if all its conditions hold, holds in part if some do and fails if none does, and \texttt{verdicts\_eq} checks the verdicts by \texttt{decide}.
Of its 28 predictions, 19 held, 7 failed and 2 held in part.
Writing the conditions down corrected two scores made by hand: the shuffled control (P17b.2) had been scored against the four-seed parent mean, which did not exist when the prediction was posted, instead of the baseline it named (the means of the parent's zero-initialized variants), against which it holds on both seeds; and the output-side control on the Transformer (P17i.3) had been scored as failed on the first of its two conditions alone, but holds in part, since the second holds.
The misses again underestimated capacity: a quarter of the buckets lost more, and four times the buckets and eight slots per bucket gained more, than predicted; the other misses were that two reads did not beat one, that the counts did not replace GLEAN-128's larger n-gram table, and that the gain did not shrink from 0.5B to 2B tokens on GLEAN-128 or from GLEAN-128 to GLEAN-256.

In round 18 every prediction was written into \texttt{Verdicts.lean} as its conditions before its runs ended, and those of rounds 18d to 18i before their runs started.
Of the 32 that could be scored, 22 held and 10 failed.
Seven failed by underestimating the size of a difference: the long-context tables gained more than predicted on both seeds ($-0.031$ and $-0.036$ against intervals that ended at $-0.030$), with six context lengths ($-0.013$ against $-0.012$), on the Transformer at 2B tokens ($-0.099$ against $-0.080$) and with four times the buckets on GLEAN-128-T and GLEAN-256-T at 2B tokens ($-0.071$ and $-0.073$ against $-0.050$), and the unigram-cache control beat the dynamic-evaluation head by more than the interval allowed.
Three failed the other way, with a loss where we had allowed at most $+0.003$ or $+0.004$: the temperature head ($+0.0031$), the prototype head on GLEAN-64-T ($+0.013$) and the long tables' hit flags without their successors ($+0.005$); the four predictions about the unscaled heads are void, as their runs were stopped when they diverged, and two about a combination that was dropped before it started.

In round 19 every prediction was written into \texttt{Verdicts.lean} before its runs started.
Of its 25 predictions, 15 held and 10 failed, six of them by underestimating a gain: the spelling embeddings gained 0.018 on GLEAN-64 and on the Transformer against intervals that ended at 0.010 and 0.012, their permuted control 0.005 against 0.002, the in-context match model 0.0107 on GLEAN-64 against 0.010, the spelling embeddings 0.011 on GLEAN-64-T with the long tables against 0.008, and the match model's hit-flag control 0.0079 against 0.005.
The other four failed the other way: the match model lost 0.0035 on GLEAN-64-T with the long tables, where we had allowed at most $+0.002$; the spelling in the output layer alone gained nothing ($+0.0007$) where we had predicted at least 0.003; the match model's second seed gained 0.0026 against at least 0.004; and both its controls ended within 0.003 of it instead of at least 0.004 above.

In round 20 every prediction was written into \texttt{Verdicts.lean} before its runs started.
Of its 15 predictions, 13 held and 2 failed, both by underestimating a gain: the lowercased forms alone gained 0.0126 and the first and last bytes alone 0.0155, beyond the 0.012 and 0.014 we had allowed. As predicted, no family alone reached all of them together (the affixes fell short by 0.002); on the second seed the permuted control lost 0.0028 against its parent; and the spelling gained 0.0116 on the second seed of GLEAN-64-T with the long tables, 0.0119 on GLEAN-256-T with both memories at 2B tokens and 0.0073 on GLEAN-128-T with both memories, each at 99\% of its parent's throughput.
The two predictions about the run on GLEAN-128-T were scored by hand, outside \texttt{Verdicts.lean}, and their verdicts were checked in Lean afterwards (\texttt{p20c6\_held}, \texttt{p20c7\_held}).
The two further seeds of the Transformer with spelling embeddings come from a later round (22a), whose other predictions belong to other work and are not counted here; the one about these seeds, a gain of at least 0.010 on both, held.

The occupancy model of Appendix~\ref{sec:occupancy} was registered with its go/no-go rule before anything was computed from the stream, together with expectations: hit rates within 10\% (they were within 6.2\%), recall ratios of four times the long tables' buckets of about 1.3--1.6 after 0.5B tokens and 1.7--3 after 2B (1.43 and 2.05), the tally's shares with a 5-token context within 30\% (all twelve shares within 5\%), and gains growing faster than the recall at 2B tokens (2.0--2.5 times, where we had expected several times); the first three held, and \texttt{gate\_a}, \texttt{gate\_b} and \texttt{gate\_c} check the rule's arithmetic.
Its sweep and prediction runs were registered before they started, with two predictors, their tolerances, the primary predictor of each experiment and our expectations.
Both order checks held, and each experiment's primary predictor stayed within its tolerance. As we had expected, H1 missed its tolerance at 268M buckets after 2B tokens, and the 2B gains fell inside the ranges we had written down (0.02--0.03 and 0.11--0.14 nats). But H1, made primary because it fitted the earlier 0.5B runs better, fitted the sweep worse than H2, so our choice of the primary predictor there was wrong.

\end{document}